%% file: main.tex
\documentclass[10pt,letterpaper]{article}
\usepackage[toc]{vilab}
\input{preamble}
\input{metadata}

\begin{document}
\maketitle

\input{sec/00_abstract}
\reporttoc

\input{sec/01_intro}
\input{sec/02_prior}
\input{sec/03_taxonomy}
\input{sec/04_ceiling}
\input{sec/05_floor}
\input{sec/06_agenda}
\input{sec/07_conclusion}

\bibliographystyle{unsrtnat}
\bibliography{CV4Edu_References}

\input{sec/08_appendix}

\end{document}

%% file: preamble.tex
\usepackage[T1]{fontenc}
\usepackage{booktabs}
\usepackage{multirow}
\usepackage{array}
\usepackage{forest}
\definecolor{myurlcolor}{RGB}{0,78,144}
\definecolor{mycitecolor}{RGB}{0,98,87}
\definecolor{mylinkcolor}{RGB}{0,90,180}
\usepackage[numbers,sort&compress]{natbib}
\usepackage{hyperref}
\hypersetup{
  colorlinks=true,
  linkcolor=mylinkcolor,
  urlcolor=myurlcolor,
  citecolor=mycitecolor
}

\usepackage{doi}
\usepackage{tabularx}
\usepackage{colortbl}
\usepackage{enumitem}

\usepackage{longtable}
\usepackage{placeins}
\usepackage{needspace}
\usepackage{xspace}
\newcommand{\etal}{\emph{et al.}\xspace}

\usepackage{amsfonts}
\usepackage{marvosym}
\usepackage{nicefrac}

%% file: metadata.tex
\title{\normalfont\bfseries Computer Vision for Education\\
in the Era of Multimodal Foundation Models \vspace{10pt}}

\author{%
  \textbf{Yixuan Shen$^1$, Peng He$^2$,
  Tianlong Chen$^3$, Kaidi Xu$^4$, Bodong Chen$^5$, and Feng Liu$^{1\,\textrm{\Letter}}$}\\[3pt]
  \small $^1$ Department of Computer Science, Drexel University \\
  \small $^2$ Department of Teaching and Learning, Washington State University \\
  \small $^3$ Department of Computer Science, University of North Carolina at Chapel Hill \\
  \small $^4$ Department of Data Science, City University of Hong Kong \\
  \small $^5$ Graduate School of Education, University of Pennsylvania\\[8pt]
  $^{\textrm{\Letter}}$ Corresponding Author
}

\setlablogo{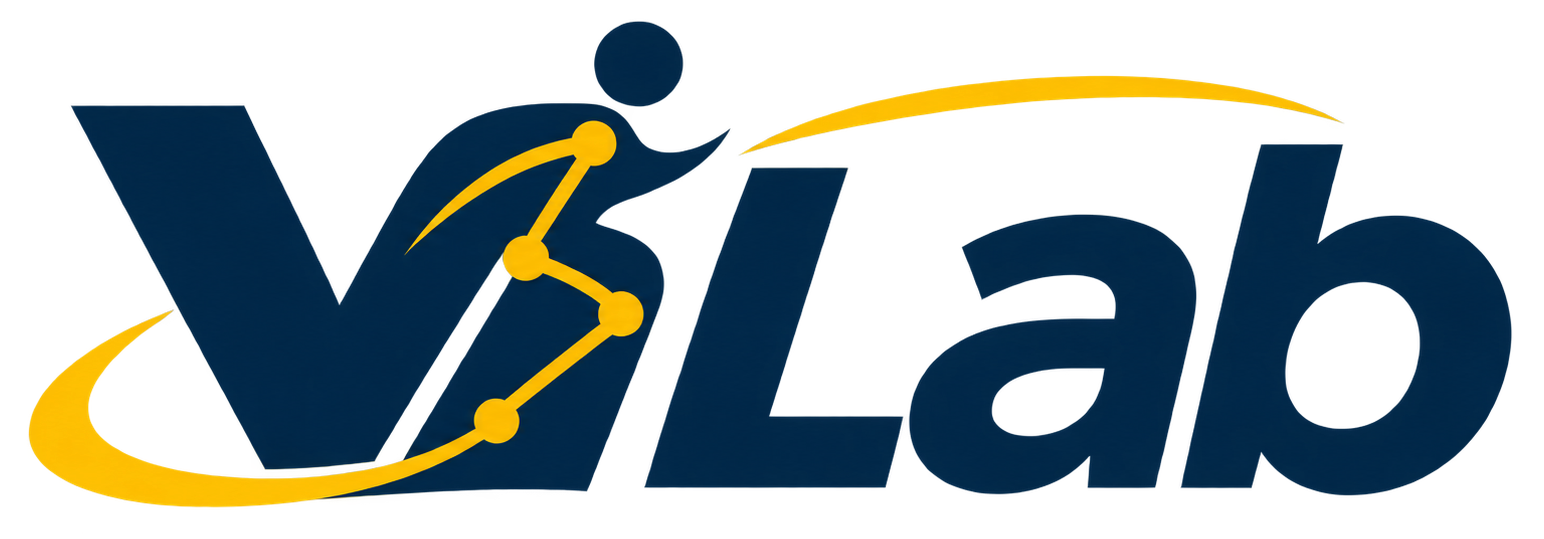}
\setlablogowidth{0.98in}

\reporttype{Survey Preprint}
\date{January 2027}

\renewcommand{\labshortname}{}
\renewcommand{\headeright}{CV4EDU}
\renewcommand{\shorttitle}{Computer Vision for Education in the Era of Multimodal Foundation Models}

\hypersetup{
  pdftitle={Computer Vision for Education in the Era of Multimodal Foundation Models},
  pdfsubject={Computer Vision for Education (cs.CV)},
  pdfauthor={Yixuan Shen, Peng He, Tianlong Chen, Kaidi Xu, Bodong Chen, Feng Liu},
  pdfkeywords={computer vision, education, multimodal foundation models,
               vision-language models, educational assessment,
               educational technology, survey}
}

%% file: sec/00_abstract.tex
\begin{abstract}
Visual information plays a central role in education, both as a medium of instruction and as a source of evidence about how people learn. Multimodal foundation models (MFMs) bring these roles together, enabling a single system to interpret learners' work, inform assessment, and guide subsequent instruction. \emph{When do advances in computer vision translate into better teaching and learning?} Drawing on a structured narrative review of 308 studies, we make three contributions. \textbf{(i)}~We introduce a three-axis taxonomy that organizes research by educational context, visual information, and educational function, revealing shared computational challenges across traditionally distinct research domains. \textbf{(ii)}~We characterize the \emph{capability--validity gap} between the educational claims suggested by technical performance and those warranted by the available evidence. Comparing model families within each educational function, we identify three recurring challenges in preserving task-relevant visual evidence, applying educational criteria, and aligning generated feedback and materials with learning goals. \textbf{(iii)}~We construct a quantitative evidence map of educational validity and learning outcomes across five educational contexts. Among the evaluations mapped, most assessments of MFM validity relied on expert judgments of generated outputs, whereas most learning comparisons evaluated entire interventions. The specific contribution of vision to learning therefore remains largely unresolved. Building on these findings, we outline a research agenda for educational vision systems that reason under uncertainty, adapt to learners over time, and remain accountable to educators and learners. Ultimately, we envision computer vision as a means of making the development of human understanding more visible, helping educators refine their instruction and empowering learners to monitor, evaluate, and direct their own learning.
\par\smallskip
\noindent\href{https://vilab-group.com/project/cv4edu/}{\textbf{Project:}\enspace\texttt{https://vilab-group.com/project/cv4edu/}}
\end{abstract}

{\small
\noindent
\begin{tabular}{@{}l@{\enspace}l@{}}
\textbf{\textit{Keywords}} &
Computer vision $\cdot$ education $\cdot$ multimodal foundation models
$\cdot$ educational validity $\cdot$ automated assessment \\
& learning outcomes
\end{tabular}\par
}

%% file: sec/01_intro.tex
\section{Introduction}\label{sec:intro}

Large language models (LLMs) have broadened the role of artificial intelligence (AI) in education, supporting tutoring, feedback, automated assessment, and the generation and adaptation of instructional materials~\cite{wang2025llm}. Text-based applications of these models, however, cannot directly access the visual information on which many teaching and learning activities depend. A teacher demonstrates a task, observes a student's attempt, and uses these observations to decide what to teach next. In this exchange, visual information serves as both a \emph{medium of instruction} and a \emph{source of evidence for instructional decisions}. Diagrams and illustrations can convey spatial relationships and abstract concepts, while demonstrations show how a process unfolds or a task is performed. Research on multimedia learning has shown that combining words with pictures can improve learning~\cite{mayer2021multimedia}, although the benefits of multiple representations depend on their design and use~\cite{ainsworth2006deft}.

As a source of evidence, visual information supports judgments about learning and teaching. A student's drawing can provide evidence of conceptual understanding when interpreted in relation to the task and its learning goals~\cite{zhai2022applying}. Videos of surgical tasks can inform the assessment of technical skill~\cite{funke2019video,kiyasseh2023vision}, and recordings of classroom interactions can support the evaluation of instructional practice~\cite{pianta2009conceptualization,ahuja2019edusense}. A written description of a drawing may omit where an arrow points, and a transcript may omit when a teacher gestures or which object a student looks at. Computer vision (CV) provides methods for analyzing these spatial and temporal relations directly and for generating and transforming visual materials.

Research on educational applications of CV has developed along largely separate lines. In learning analytics, facial expressions, gaze, and posture have been studied as observable cues that may inform inferences about student engagement and learning processes~\cite{booth2023engagement,sharma2020multimodal}. In educational assessment, automated scoring extends beyond typed text to handwritten responses and student-produced graphical representations~\cite{gold2020exploring,vondavier2023scoring,zhai2022applying}. In CV, research on procedural activity understanding and action quality assessment, developed largely outside educational research, has produced methods and benchmarks for recognizing procedural steps, detecting execution errors, and evaluating performance~\cite{sener2022assembly101,parmar2019what}. Accessibility research has addressed the transformation of visual materials for people with visual impairments, including the generation of tactile graphics~\cite{khan2025tactilenet}. Research on multimodal reasoning has also drawn on educational materials to develop benchmarks for tasks ranging from textbook question answering to visual mathematical problem solving~\cite{kembhavi2017smarter,lu2024mathvista}.

These lines of research differ in their visual inputs, annotation requirements, and evaluation criteria, yet several of the computational tasks they address can arise within the same educational activity. In a laboratory class, for example, a teacher may need to determine whether students have followed an experimental procedure, assess their drawings of the results, and observe their participation in group work. The teacher can consider these observations and judgments jointly, whereas the corresponding computational tasks have often been studied using distinct datasets and independently trained models.

\begin{figure}[t]
    \centering
    \includegraphics[width=\textwidth]{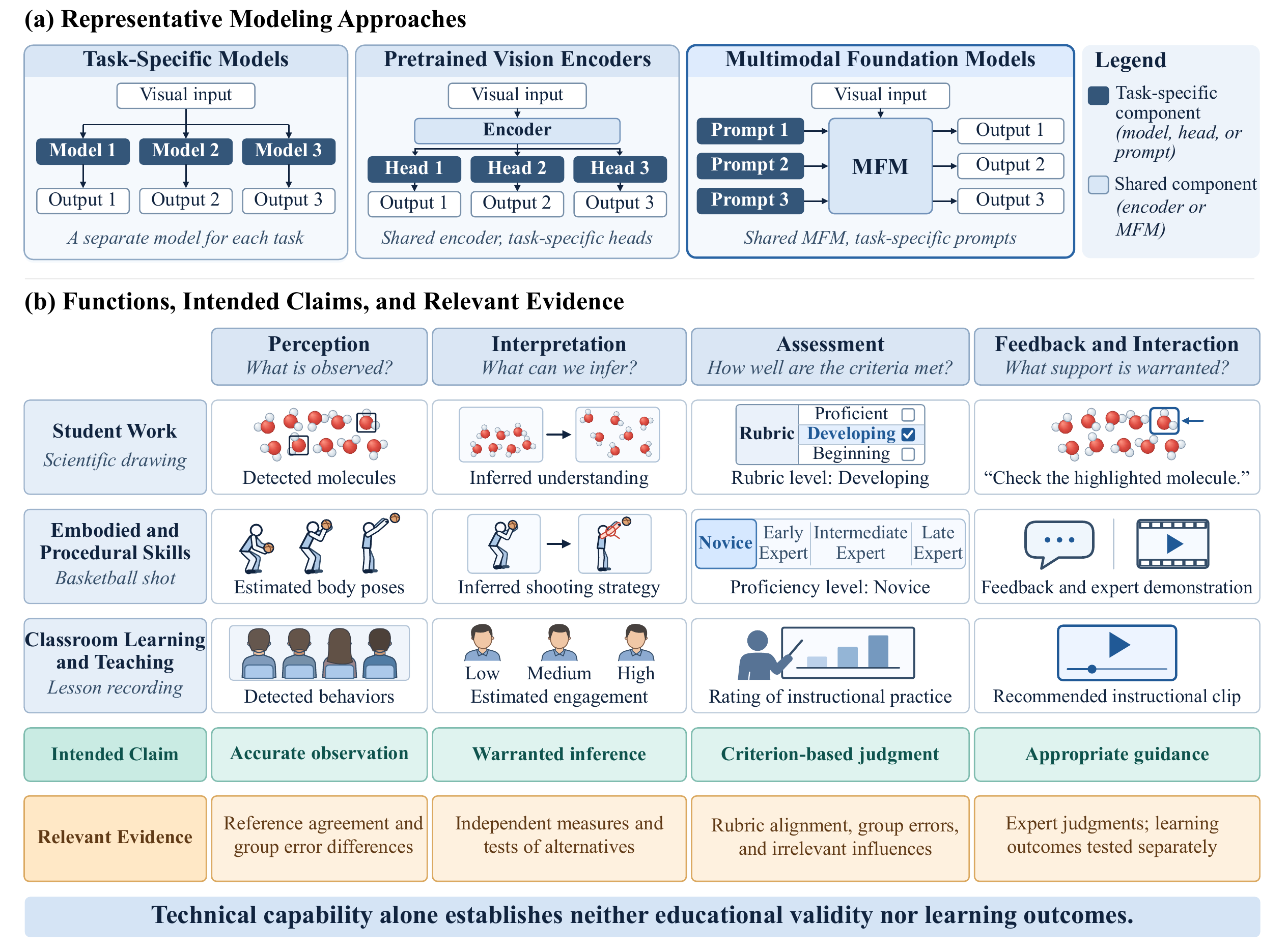}
    \caption{
    \textbf{The Capability--Validity Gap in Computer Vision for Education.}
    \textbf{(a)} Representative modeling approaches differ in how
    components are shared across tasks and how tasks are specified.
    A single system may combine these approaches.
    \textbf{(b)} Examples from three educational contexts illustrate
    the four functions of the observation-to-action chain, their
    intended claims, and the evidence relevant to each.
    Accurately detecting a student's behavior, for example, leaves
    open whether it indicates engagement and whether acting on that
    inference improves learning.
    The basketball proficiency levels follow the Ego-Exo4D
    benchmark~\cite{grauman2024egoexo4d}.
    }
    \label{fig:overview}
\end{figure}

Multimodal foundation models (MFMs), pretrained on large, diverse datasets and adaptable to multimodal downstream tasks, provide a shared computational basis for several of these problems (Figure~\ref{fig:overview}a). Flamingo~\cite{alayrac2022flamingo}, for example, connects pretrained vision and language models, enabling it to process images or video alongside text and perform new tasks through in-context examples without task-specific parameter updates. In education, GPT-4V~\cite{openai2023gpt4v} has been used both to analyze frames from classroom recordings and to score student-drawn scientific models against written rubrics~\cite{lee2024iseeyou,lee2026nerif}. Language prompts allow educators to specify both the task and the criteria by which a response should be judged.

At the system level, foundation models can be combined with specialized visual representations and external tools to support instructional feedback and content generation as well as description and scoring. In physical skill training, ExpertAF~\cite{ashutosh2025expertaf} combines video and pose encoders with a pretrained LLM to generate coaching comments, retrieve expert demonstrations, and synthesize corrective pose sequences. For instructional content generation, TeachMaster~\cite{wang2026teachmaster} and Code2Video~\cite{chen2025code2video} use foundation models to produce executable code from which educational videos are rendered. A single system can thus combine functions that researchers have often evaluated separately. This broader scope need not improve performance on any individual task.

Combining these functions also changes the consequences of a visual error. When one MFM describes student work, assigns credit, and generates feedback, a single misreading can shape all three outputs and leave them mutually consistent, making its source difficult to locate. On DrawEduMath~\cite{baral2025drawedumath}, some incorrect answers from vision--language models about erroneous student work matched the reference answers for correct work on the same problem~\cite{lucy2026aftermath}. A system that overlooks a student's error may award undeserved credit and miss an opportunity to provide corrective feedback. Pipelines of separate models can propagate errors in a similar way. Feedback can also change the evidence available for evaluating an earlier prediction. If timely help prevents an error that the system predicted, the assisted response alone may make the prediction look like a false alarm. Evaluating such systems requires tracing how visual observations inform instructional decisions and how those decisions shape later evidence (Sections~\ref{sec:cross_functional_synthesis} and~\ref{sec:closed_loop_agents}).

Even when a system performs well on each task, its intended educational use requires further justification. In classroom observation, accurate estimation of gaze direction leaves open whether the observed behavior indicates engagement~\cite{booth2023engagement}. In student-work assessment, agreement with human-assigned scores can support a scoring inference, although further evidence is needed to justify what those scores imply about student understanding. Human-assigned scores on student-drawn scientific models show weak to moderate correlations with those on the accompanying written descriptions~\cite{zhai2022applying}, raising questions about the comparability of the educational interpretations supported by the two representations. In surgical skill assessment, aggregate classification performance can mask subgroup differences in the rates of skill overestimation and underestimation, a concern when such assessments inform credentialing decisions~\cite{kiyasseh2023human}. For feedback and instructional materials, the educational question extends to their effects on learners. A comparison of video lectures with AI-generated and human instructors found lower self-reported engagement in the AI-instructor group, with no statistically significant difference in test performance~\cite{arkun2024video}, a result that does not establish equivalent learning.

These questions require different forms of evidence. Educational measurement theory distinguishes the performance of a measurement instrument from the validity of the interpretations and uses of its results~\cite{messick1995validity,kane2013validating}. For educational uses of CV, we accordingly distinguish the \emph{visual information} a system analyzes or produces from the \emph{evidence} supporting an educational interpretation or use of its outputs. We define the \textbf{\emph{capability--validity gap}} as the difference between the educational claims suggested by demonstrated technical capabilities and those warranted by the available evidence. The gap is claim-specific and is not defined as a numerical difference between performance measures. The missing evidence may concern an educational interpretation, an effect on learning, or both. For each educational function, we examine how model and system design broaden the range of demonstrated capabilities, which \emph{technical limitations} constrain current systems, and which \emph{validation requirements} persist for the intended educational claims. Figure~\ref{fig:overview}b illustrates how these validation requirements differ across educational functions, using examples from three contexts.

Existing surveys address different aspects of the technical and educational questions underlying this gap. Some surveys of CV in education focus on specific problems, such as classroom behavior recognition and engagement detection~\cite{liu2025classroom,booth2023engagement}, while others examine technologies and applications across educational contexts~\cite{shadiev2026systematic}. Surveys of LLMs in education have emphasized language-based applications~\cite{wang2025llm}, and more recent work examines the pedagogical roles of vision--language models~\cite{tian2026vision} and the opportunities and challenges of MFMs in education~\cite{kuchemann2025opportunities}. Meliana \etal~\cite{meliana2026multimodal} organize multimodal generative AI research by educational task, modality configuration, and method. Their abstract reports that technical performance measures predominate over evidence of validated pedagogical outcomes. Surveys of educational measurement, multimodal learning analytics, and online assessment examine how evidence supports inferences and decisions, organizing their analyses by measurement framework, evidence tier, and level of assessment-use impact, respectively~\cite{yu2026educationalmeasurement,kostopoulos2026survey,jiao2026assessment}. These reviews leave a question open. For a given educational function, how do the claims supported by evaluations differ across model families, and which studies connect those claims to learning outcomes?

We therefore take educational function as the organizing principle of this survey, bringing together educational applications and enabling CV research across model families. Within each function, we distinguish what a system can do (\emph{technical capability}), which educational interpretations and judgments its outputs warrant (\emph{educational validity}), and what learners know or can do after using the system (\emph{learning outcomes}). These categories of evidence are non-hierarchical. A well-supported interpretation of a learner's difficulty may lead to ineffective guidance, while a helpful intervention may leave the validity of the underlying interpretation unresolved. A related distinction in collaborative learning analytics concerns the use of data to understand learning processes and the use of those insights to support learning~\cite{wise2021collaborative}. We examine learning outcomes as one aspect of \emph{educational utility}, which can also include improvements in teachers' instructional decisions.

To support this synthesis, we classify the 308 studies in this survey (Section~\ref{sec:methodology}) along three complementary axes.
\emph{\textbf{(i) Educational context}} specifies the educational activity or use, including its setting and population.
\emph{\textbf{(ii) Visual information}} characterizes the visual inputs a system analyzes and the visual outputs it produces.
\emph{\textbf{(iii) Educational function}} describes what the system is intended to accomplish.
The three axes characterize studies, whereas the evidence categories characterize the evaluations reported within them. Educational function connects these two levels. A study may address several functions, and an individual evaluation may examine a function other than the study's primary one.

The teaching example at the start of this survey illustrates the functional axis. With a learning goal in mind, the teacher elicits and observes a student's response, interprets it, assesses the student's performance, and decides whether and how to respond. The corresponding functions of educational vision systems are \emph{perception}, \emph{interpretation}, \emph{assessment}, and \emph{feedback and interaction}, the last encompassing instructional guidance for both learners and educators. Together, these functions form an \emph{observation-to-action chain} linking visual observations to instructional decisions. The chain describes the relationships among educational functions without prescribing a fixed computational sequence. Two further branches complete the functional axis. The content branch comprises \emph{content understanding} and \emph{content generation}, with instructional content itself as the principal object of analysis or production. Solving a textbook problem, for instance, is distinct from assessing a student's solution to it. The governance branch comprises \emph{institutional decisions and governance}, including applications such as attendance monitoring and examination proctoring.

This survey makes four contributions.
\begin{itemize}[leftmargin=1.5em, labelsep=0.5em, itemsep=2pt]

    \item[$\diamond$] \textbf{Taxonomy and research resources}
    (Section~\ref{sec:taxonomy}).
    We introduce a three-axis taxonomy that groups computational approaches by educational function and distinguishes uses of similar visual information across contexts. For representative datasets and benchmarks, we distinguish computational evaluation targets from further questions about educational use.

    \item[$\diamond$] \textbf{Capability--validity analysis}
    (Section~\ref{sec:capability_validity}).
    We compare model families within educational functions and examine how visual representations, adaptation strategies, and evaluation criteria affect the interpretation of reported performance. The synthesis identifies three recurring requirements, namely fidelity to observations at the intended granularity, reasoning sensitive to the educational criterion, and control of instructional outputs. We also propose diagnostic comparisons that can distinguish competing explanations (Table~\ref{tab:cv_diagnostics}).

    \item[$\diamond$] \textbf{Cross-domain evidence synthesis}
    (Section~\ref{sec:cross_domain_synthesis}).
    We examine educational data requirements and decision consequences and construct an evidence map that records educational validity and learning outcomes separately. The map shows which educational claims the evaluations test, which validation questions the mapped MFM studies leave open, and where studies connect validity evidence to learning outcomes.

    \item[$\diamond$] \textbf{Research agenda}
    (Section~\ref{sec:research_agenda}).
    From these findings, we derive four research directions. For each, we propose computational approaches and experiments to test how specific visual information affects decisions and subsequent teacher or learner performance.

\end{itemize}

%% file: sec/02_prior.tex
\Needspace{7\baselineskip}
\section{Related Surveys and Review Methodology}
\label{sec:methodology}

\subsection{Scope and Organization of Prior Reviews}
\label{sec:prior_surveys}

Prior reviews differ in what they treat as the object of evaluation (Table~\ref{tab:prior_surveys}). In their review of 80 journal articles on classroom behavior recognition, Liu \etal~\cite{liu2025classroom} identify physical action, learning engagement, attention, and emotion as recognition targets. These targets include both observable actions and states inferred from behavior. In our taxonomy (Section~\ref{sec:educational_function}), detecting a raised hand falls under \emph{perception}, whereas inferring engagement from patterns of participation falls under \emph{interpretation}. Reviews of engagement measurement examine the assumptions linking such observations to the inferred state~\cite{booth2023engagement,karimah2022automatic}. Broader reviews compare CV applications across educational settings~\cite{shyiramunda2026ai} and examine outcomes including engagement and motor skill development~\cite{shadiev2026systematic}.

\begin{table}[t]
    \centering
    \caption{\textbf{Scope and Evaluation Focus of Representative Reviews and Perspectives.}
    MMLA and VLM denote multimodal learning analytics and vision--language model, respectively.
    The entries for Shadiev \etal\ and Meliana \etal\ draw on their published abstracts.
    }
    \label{tab:prior_surveys}
    \begingroup
    \small
    \setlength{\tabcolsep}{4pt}
    \renewcommand{\arraystretch}{1.08}
    \renewcommand{\tabularxcolumn}[1]{m{#1}}

    \definecolor{CVSurveyGroup}{HTML}{E7EDF2}
    \definecolor{CVSurveySummary}{HTML}{F1F4F6}
    \definecolor{CVSurveyRule}{gray}{0.85}

    \setlength{\arrayrulewidth}{0.25pt}
    \newcommand{\CVSurveyRowRule}{%
        \arrayrulecolor{CVSurveyRule}\hline\arrayrulecolor{black}%
    }

    \begin{tabularx}{\linewidth}{@{}>{\raggedright\arraybackslash}m{0.19\linewidth}>{\raggedright\arraybackslash}m{0.19\linewidth}>{\raggedright\arraybackslash}X>{\raggedright\arraybackslash}X@{}}
        \toprule
        \centering\arraybackslash\textbf{Reference} &
        \centering\arraybackslash\textbf{Research scope} &
        \centering\arraybackslash\textbf{Organizing framework} &
        \centering\arraybackslash\textbf{Evaluation focus} \\
        \midrule
        \rowcolor{CVSurveyGroup}
        \multicolumn{4}{@{}l}{\textbf{\emph{I.\quad CV in education, learning analytics, and measurement}}} \\
        \CVSurveyRowRule
        Liu \etal~\cite{liu2025classroom} & Classroom behavior & Recognition targets, methods, and datasets & Recognition accuracy and instructional context \\
        \CVSurveyRowRule
        Booth \etal~\cite{booth2023engagement} & Learner engagement & Constructs, indicators, and detection methods & Measurement and use of engagement indicators \\
        \CVSurveyRowRule
        Shadiev \etal~\cite{shadiev2026systematic} & CV in education & Technologies, domains, and tasks & Outcomes including engagement and motor skills \\
        \CVSurveyRowRule
        Kostopoulos \etal~\cite{kostopoulos2026survey} & MMLA systems & Data, methods, systems, and deployment & Technical feasibility, usability, and interventions \\
        \CVSurveyRowRule
        Yu \etal~\cite{yu2026educationalmeasurement} & Educational measurement & Measurement grain size and Constructing Measures Theory & Alignment of constructs, evidence, and models \\
        \CVSurveyRowRule
        Jiao \etal~\cite{jiao2026assessment} & Online assessment & Computational approach and assessment-use impact & Technical validation and assessment-use calibration \\
        \CVSurveyRowRule
        Wang and Wu~\cite{wang2026physicaleducation} & CV in physical education & Three-level meta-analysis & Sports performance and certainty of evidence \\
        \CVSurveyRowRule
        He \etal~\cite{he2026realtimefeedback} & AI feedback in physical education & Intervention meta-analysis & Post-intervention motor skill performance and certainty of evidence \\
        \CVSurveyRowRule
        \addlinespace[3pt]
        \rowcolor{CVSurveyGroup}
        \multicolumn{4}{@{}l}{\textbf{\emph{II.\quad Language models and multimodal generative AI in education}}} \\
        \CVSurveyRowRule
        Wang \etal~\cite{wang2025llm} & LLMs in education & Student and teacher support, adaptive learning, and commercial tools & Datasets, benchmarks, and deployment risks \\
        \CVSurveyRowRule
        Xing \etal~\cite{xing2024survey} & Multimodal LLMs & Educational applications & Potential benefits and challenges \\
        \CVSurveyRowRule
        K\"uchemann \etal~\cite{kuchemann2025opportunities} & MFMs in education & Perspective on opportunities and challenges & Pedagogical implications and risks \\
        \CVSurveyRowRule
        Tian~\cite{tian2026vision} & VLMs in education & Five pedagogical roles & Evaluation methods, benefits, and risks \\
        \CVSurveyRowRule
        Meliana \etal~\cite{meliana2026multimodal} & Multimodal generative AI & Tasks, modalities, and methods & Technical performance and pedagogical outcomes \\
        \CVSurveyRowRule
        \addlinespace[3pt]
        \rowcolor{CVSurveyGroup}
        \multicolumn{4}{@{}l}{\textbf{\emph{III.\quad CV and multimodal methods}}} \\
        \CVSurveyRowRule
        Zhang \etal~\cite{zhang2024vlmvision} & VLMs for visual tasks & Pretraining, transfer learning, and knowledge distillation & Recognition and transfer benchmarks \\
        \CVSurveyRowRule
        Thatipelli \etal~\cite{thatipelli2025egoexo} & Egocentric and exocentric vision & Joint and cross-view methods & Performance across viewpoints \\
        \CVSurveyRowRule
        Zhou \etal~\cite{zhou2026aqasurvey} & Action quality assessment & Video-based, skeleton-based, and multimodal methods & Comparison of video-based methods on a unified benchmark \\
        \CVSurveyRowRule
        Tang \etal~\cite{tang2026videollmsurvey} & Video understanding with LLMs & Video processing architectures and roles of LLMs & Tasks, datasets, and evaluation methods \\
        \CVSurveyRowRule
        Yan \etal~\cite{yan2025mathsurvey} & Mathematical reasoning & Benchmarks and methods & Multimodal reasoning benchmarks \\
        \midrule
        \rowcolor{CVSurveySummary}
        \textbf{This survey} & \textbf{CV for education} & Educational context, visual information, and educational function & Technical capability, educational validity, and learning outcomes by function \\
        \bottomrule
    \end{tabularx}
    \endgroup
\end{table}

Reviews of educational measurement, multimodal learning analytics (MMLA), and online assessment examine what inferences system outputs support and how those inferences inform educational decisions. Yu \etal~\cite{yu2026educationalmeasurement} organize 933 empirical studies by technology, measurement grain size (micro, meso, or macro), and the four building blocks of Constructing Measures Theory (construct map, item design, outcome space, and measurement model). MMLA reviews trace how sensor data inform analyses of learning processes~\cite{sharma2020multimodal,giannakos2023role,ouyang2026collaborative} and the design of feedback~\cite{cohn2024multimodal}. Kostopoulos \etal~\cite{kostopoulos2026survey} distinguish three tiers of evidence for MMLA systems, covering technical feasibility, classroom usability or acceptability, and validated instructional interventions. Jiao \etal~\cite{jiao2026assessment} classify 378 reports on online assessment by computational approach and by three levels of assessment-use impact.

Meta-analyses in physical education examine the effects of technology-assisted instruction on performance. Wang and Wu~\cite{wang2026physicaleducation} synthesize the effects of CV-assisted instruction on sports performance. He \etal~\cite{he2026realtimefeedback} report a positive pooled association between real-time AI feedback and post-intervention motor skill performance, although they rate the certainty of this evidence as very low under the GRADE framework. None of the outcomes they pooled measured delayed retention or transfer.

Reviews organized by model family examine educational applications, while technical surveys group the underlying methods by task or modality. Wang \etal~\cite{wang2025llm} review how LLMs assist students and teachers and support adaptive learning. Reviews of multimodal LLMs and perspectives on MFMs discuss educational applications and pedagogical risks~\cite{xing2024survey,kuchemann2025opportunities}. Across 42 articles on vision--language models (VLMs) in formal education, Tian~\cite{tian2026vision} identifies five pedagogical roles, including analyzing classroom activity for teachers and tutoring students with hints about diagrams. Meliana \etal~\cite{meliana2026multimodal} classify 38 studies by task, modality configuration, and method and report that technical performance measures predominate over evidence of validated pedagogical outcomes. Technical surveys cover the methods that enable the educational applications in our corpus, including visual recognition and transfer~\cite{zhang2024vlmvision}, egocentric and exocentric vision~\cite{thatipelli2025egoexo}, action quality assessment~\cite{zhou2026aqasurvey}, video understanding with LLMs~\cite{tang2026videollmsurvey}, and multimodal mathematical reasoning~\cite{yan2025mathsurvey}.

To address the gap identified in Section~\ref{sec:intro}, we compare evaluations across model families by first identifying the educational function under evaluation and then asking which claim the evaluation examines. Taking the \emph{educational function} as the unit of synthesis allows us to compare, for example, how systems apply performance criteria in automated grading~\cite{tan2025comprehensive} and movement-based tutoring~\cite{ashwin2023systematic}. In automated grading, \emph{technical capability} (C) concerns agreement with reference scores, \emph{educational validity} (V) concerns the inferences about student understanding that the scores warrant, and \emph{learning outcomes} (L) concern what students learn from feedback based on those scores. These distinct, non-hierarchical categories cut across the evidence tiers of Kostopoulos \etal~\cite{kostopoulos2026survey} and the three levels of assessment-use impact in Jiao \etal~\cite{jiao2026assessment}. A single intervention study, for instance, can examine whether grading errors differ across learner groups (V) and whether score-based feedback improves subsequent performance (L). The first analysis concerns assessment, and the second concerns feedback.

\subsection{Corpus Construction and Evidence Screening}
\label{sec:corpus}

We conducted a structured narrative review~\cite{greenhalgh2018time} to compare the educational claims that evaluations can support across tasks, model families, and outcome measures. The \emph{review corpus} of surveys, meta-analyses, and perspectives informed the comparison in Section~\ref{sec:prior_surveys}. The study counts and evidence map draw exclusively
on the primary research corpus. We also cite selected
works outside this corpus to illustrate methodological
issues and prospective research directions.

\noindent\textbf{Literature Collection.}
In June and July 2026, we collected 347 primary references from sources including Google Scholar. Without the original search queries, result rankings, or individual screening decisions, we cannot reproduce how we identified and selected these references. We therefore treat the initial collection as a narrative baseline. A targeted update in December 2026 added 24 candidates, bringing the total to 371. To identify potentially overlooked studies, we also listed the studies
covered by three
reviews~\cite{wang2026physicaleducation,he2026realtimefeedback,tian2026vision}
and papers from the CVPR 2026 Workshop on Computer Vision for Education
(CV4Edu).\footnote{\url{https://cv4edu.github.io/}} We did not screen these
lists in full or add their entries to the candidate count of 371, which
limits coverage.

\noindent\textbf{Eligibility.}
To qualify, a study must address or enable a specific educational task (\emph{educational relevance}), analyze or generate visual representations as a substantive part of the task (\emph{visual relevance}), and contribute a method, system, dataset, benchmark, or empirical investigation (\emph{research contribution}). Visual representations include image-derived signals and three-dimensional geometry. Display alone is insufficient. We exclude studies that use vision solely for localization, anchoring, or marker recognition in augmented reality, as well as those limited to fixed-rule rendering of human-authored specifications.

We distinguish two source types corresponding to educational applications and enabling CV research (Section~\ref{sec:intro}). \emph{Education-directed studies} specify an intended educational use through their data, task design, or evaluation criteria. The purpose may concern learning, instruction, assessment, or an institutional decision. \emph{Enabling technical resources} support a specific educational task through educational materials, task-aligned annotations of skills or procedures, or documented use as datasets or benchmarks in eligible studies. This distinction helps identify where to look for evidence supporting an educational claim. For example, Assembly101~\cite{sener2022assembly101} provides annotations of procedural steps and execution errors relevant to assembly training. Such annotations enable researchers to evaluate how reliably a model detects an assembly error. A study using the detector for instruction can examine whether the resulting feedback helps learners avoid that error on subsequent attempts.

We count multiple reports of a study once. Unless a documented correction resolves the concern, our eligibility rules exclude studies supported only by retracted or withdrawn reports and studies whose authors identify the relevant results as irreproducible. Of the 371 candidates, we included 308 in the present analysis, excluded 55, set aside 5 whose eligibility could not be established, and reassigned 3 to the review corpus. The register documents the inclusion and exclusion decisions. Appendix~\ref{app:corpus_coding} details the eligibility rules and publication-status checks. After the initial check, we found that one preprint had been withdrawn and retained the study on the basis of a separate, non-archival workshop abstract.

\noindent\textbf{Evidence Screening.}
We prioritized studies likely to report V or L evidence and initially extracted data from 61 studies. At that time, 240 other studies were included. Subsequent eligibility decisions changed the composition of the corpus. Of the 240 studies outside the initial extraction, 219 fell within the five contexts covered by the evidence map (Section~\ref{sec:coding}) and 21 fell outside them. To assess omissions, we drew a simple random sample of 30 studies without replacement from the 219. Under the coding rules then in use, the audit, as revised after the screening described below, identified potential V or L evidence in 6 of the 30 studies (20.0\%, exact two-sided 95\% binomial confidence interval 7.7--38.6\%, without a finite-population correction). Extraction limited to the initial 61 studies would therefore have missed potentially relevant evaluations.

Screening covered all 240 studies in two passes. In the first pass, we examined titles, venues, and abstracts for 167 studies without access to the audit results. In the supplementary pass, we had access to those results and used public sources to screen the 73 studies for which no abstract was on file. We assigned the label \emph{technical-only} to the 171 studies whose descriptions indicated only technical evaluations. Of the 30 audited studies, 20 received this label (17 in the first pass and 3 in the supplementary pass). The audit identified no V or L evidence in those 20 studies. Knowledge of the audit results may have influenced the 3 supplementary labels, and the revised audit incorporated information from screening. These dependencies preclude an independent test of screening accuracy and limit extrapolation to the other 151 studies, 14 of which also fell outside the audit sampling frame.

\noindent\textbf{Coverage.}
Of the 308 included studies, we examined source text for 156. The material ranged from complete reports to selected sections and incomplete extracts. We classified the remaining 152 from bibliographic information and available descriptions, which may omit evaluations found in the full reports. Appendix~\ref{app:search_coverage} documents the search, screening, and omission audit.

\subsection{Study Classification and Evidence Coding}
\label{sec:coding}

We classify studies and evaluations at different levels. Each study receives one primary educational context and one primary educational function according to its principal claim, with multiple labels permitted for visual information. A coaching system, for example, may recognize a movement, assess its execution, and recommend a correction. If the study focuses on the quality of the corrective guidance, we classify its primary function as \emph{feedback and interaction}. An evaluation of the system's ability to recognize the movement, however, concerns \emph{perception}. Table~\ref{tab:context_function} counts each study once. Its distribution describes the collected corpus and cannot establish field-wide prevalence. Unassigned source types limit comparisons between education-directed studies and enabling technical resources (Section~\ref{sec:research_landscape}). We omit frequencies for visual information (Axis~II) since the two classification passes yielded different label sets for 87 of the 305 studies with labels from both passes (Appendix~\ref{app:corpus_coding}).

\begin{table}[t]
    \centering
    \caption{\textbf{Distribution of Studies by Educational Context and Function.}
    Each of the 308 included studies appears once, under its primary context and function as defined in Section~\ref{sec:taxonomy}.
    CU and CG denote content understanding and content generation, respectively. Governance denotes institutional decisions and governance.}
    \label{tab:context_function}
    \begingroup
    \small
    \setlength{\tabcolsep}{3pt}
    \renewcommand{\arraystretch}{1.13}
    \renewcommand{\tabularxcolumn}[1]{m{#1}}
    \definecolor{CVSurveySummary}{HTML}{F1F4F6}
    \definecolor{CVSurveyRule}{gray}{0.85}
    \setlength{\arrayrulewidth}{0.25pt}
    \newcommand{\CVSurveyRowRule}{%
        \arrayrulecolor{CVSurveyRule}\hline\arrayrulecolor{black}%
    }
    \begin{tabularx}{\linewidth}{
        >{\raggedright\arraybackslash}X
        *{3}{c}
        >{\centering\arraybackslash}m{6.25em}
        *{2}{>{\centering\arraybackslash}m{2.2em}}
        *{2}{c}
    }
        \toprule
        \centering\arraybackslash\textbf{Educational context} &
        \textbf{Perception} &
        \textbf{Interpretation} &
        \textbf{Assessment} &
        \textbf{Feedback and interaction} &
        \textbf{CU} &
        \textbf{CG} &
        \textbf{Governance} &
        \textbf{Total} \\
        \midrule
        Classroom learning and teaching & 33 & 44 & 4 & 3 & 0 & 0 & 0 & 84 \\
        \CVSurveyRowRule
        Student work & 3 & 0 & 43 & 4 & 0 & 0 & 0 & 50 \\
        \CVSurveyRowRule
        Embodied and procedural skills & 11 & 1 & 45 & 21 & 0 & 0 & 0 & 78 \\
        \CVSurveyRowRule
        Accessibility and inclusive learning & 4 & 4 & 0 & 7 & 0 & 6 & 0 & 21 \\
        \CVSurveyRowRule
        Educational content & 0 & 0 & 0 & 3 & 22 & 24 & 0 & 49 \\
        \CVSurveyRowRule
        Informal learning & 4 & 1 & 0 & 4 & 0 & 1 & 0 & 10 \\
        \CVSurveyRowRule
        Educational administration, safety,~and~governance & 0 & 0 & 0 & 0 & 0 & 0 & 16 & 16 \\
        \midrule
        \rowcolor{CVSurveySummary}
        \textbf{Total} & \textbf{55} & \textbf{50} & \textbf{92} & \textbf{42} & \textbf{22} & \textbf{31} & \textbf{16} & \textbf{308} \\
        \bottomrule
    \end{tabularx}
    \endgroup
\end{table}

\noindent\textbf{Scope of the Evidence Map.}
The map covers the first five contexts and the first six educational functions in Table~\ref{tab:context_function}. We selected the contexts on the basis of the initial study distribution, before examining the evidence-map results. They account for 282 of the 308 studies in the current corpus, before the eligibility criteria for individual evaluations are applied. We discuss educational administration, safety, and governance in Section~\ref{sec:governance} and informal learning in Section~\ref{sec:evidence_landscape}.

\noindent\textbf{Evidence Categories.}
Drawing on educational measurement theory~\cite{messick1995validity,kane2013validating}, we classify evaluations by the claims they examine. A single study can contribute evaluations to several categories, each with its own recording unit.
\begin{tcolorbox}[
    colback=black!2,
    colframe=black!20,
    boxrule=0.4pt,
    arc=1pt,
    boxsep=3pt,
    left=1.2pt,
    right=1.2pt,
    top=1.0pt,
    bottom=1.0pt,
    before skip=8pt,
    after skip=8pt
]
\begin{itemize}[
    leftmargin=1.5em,
    labelsep=0.5em,
    topsep=0pt,
    itemsep=3pt,
    parsep=0pt,
    partopsep=0pt
]
    \item[\textbf{C}] \textbf{Technical Capability.} An evaluation measures how well a system performs a specified computational task against reference labels or a task-specific criterion. We count each principal computational evaluation within a study once, regardless of the number of metrics.
    \item[\textbf{V}] \textbf{Educational Validity.} An evaluation examines whether an output supports a specified educational interpretation or judgment. For generated feedback and materials, this includes expert judgments of whether the output meets an identifiable instructional criterion. The evaluation must address a claim beyond overall agreement with reference labels on the same material. We count each distinct combination of study, validation question, and validation target once.
    \item[\textbf{L}] \textbf{Learning Outcomes.} An evaluation assesses what learners know or can do after system use, including educators' instructional competence following professional learning. Within each independent experiment, we group results by comparison category and outcome timing.
\end{itemize}
\end{tcolorbox}

Agreement with a reference score can contribute to a validity argument. We code overall agreement alone as C and reserve V for analyses that examine a further educational claim. Consequences of use can also inform a validity argument~\cite{messick1995validity,kane2013validating}. We code learning outcomes separately to distinguish the warrant for an educational judgment from the consequences of acting on it. Whether an observed learning difference can be attributed to the system, or specifically to its visual function, depends on the comparison design. Other aspects of educational utility, such as improvements in teachers' decisions or reductions in workload, fall outside our systematic coding of learning outcomes.

In a reading study, Hutt \etal~\cite{hutt2024webcam} used webcam-based eye tracking to predict learners' reports of task-unrelated thought elicited during reading. Agreement between the predictions and these reports measures technical capability (C). The authors also examined whether predicted rates of task-unrelated thought were associated with observed comprehension accuracy and whether agreement with the reports varied across learner groups. Each question yields one V record for \emph{interpretation}. In a separate classroom study, Hutt \etal~\cite{hutt2021breaking} applied a gaze-based detector of mind wandering trained in earlier work~\cite{hutt2019automated}. They compared each student's mean predicted probability of mind wandering with a post-session self-report collected separately from the labels used to train the detector. This comparison yields one V record for \emph{interpretation}. Their gaze-triggered tutoring experiment yields two L records for \emph{feedback and interaction}, one for the immediate multiple-choice test and one for the retention test three weeks later.

\noindent\textbf{Validation Questions.}
We group validity evaluations into five forms according to the question examined. These concern (1) relations to independent educational measures, (2) differences in errors across learner or response groups, (3) construct-irrelevant influences, (4) criterion-based expert judgments of instructional materials or feedback, and (5) known-groups comparisons. Known groups must be defined independently of the model output. Group membership cannot serve as the training target or the reference label. Only analyses of model outputs enter the validity component of the evidence map. A subgroup error analysis may reuse the reference labels from a C evaluation if it addresses a distinct educational question. No analysis is counted in both categories.

We developed these five forms from the evaluation designs encountered in this survey. In the terminology of the \emph{Standards for Educational and Psychological Testing}~\cite{aera2014standards}, Forms~1 and~5 examine relations to other variables. Form~2 addresses the comparability of interpretations across groups, and Form~3 examines potential sources of construct-irrelevant variance. Form~4 extends our analysis to expert judgments about the instructional suitability of generated outputs. Several sources of evidence can contribute to a single validity argument. A favorable judgment on a specified criterion leaves open whether the output supports a valid assessment of a learner or improves learning.

For each validity record, we code direction relative to the claim examined (supporting, mixed, challenging, or inconclusive), evidence basis (inferential, descriptive with dispersion, descriptive, or qualitative), and validation scope (narrow or non-narrow) separately. A mixed finding requires both a supporting and a nonsupporting result for the same claim and validation target. Differences in magnitude, ties with a baseline, and isolated secondary results are insufficient on their own. Under these rules, an observed disparity between groups can be coded as challenging from descriptive results alone, without establishing systematic bias. Similar error rates remain inconclusive without an equivalence analysis. Form~2 comparisons can therefore challenge a claim more readily than support it.

We classify targeted tests of construct-irrelevant features, criterion-based expert judgments of instructional outputs, and known-groups comparisons as \emph{narrow} in scope, since each targets a specified aspect of the intended claim. We classify the remaining designs as \emph{non-narrow}, a category that does not imply comprehensive validation. We separately flag evaluations with fewer than ten independent participants in a relevant comparison group or, for ungrouped evaluations, in the full sample. We count expert raters when their judgments provide the evidence.

\noindent\textbf{Learning Outcomes.}
We distinguish immediate, delayed, and transfer assessments and code the availability of assistance separately. A test on a different task or in a different setting is coded as transfer even when administered immediately. The \emph{primary} analysis requires an explicit statement that assessment was unassisted (\emph{Stated}) or a procedure indicating that assistance was absent (\emph{By procedure}). A separate examiner-administered test qualifies if its procedure places system assistance outside the assessment. For a performance test, the report must indicate that feedback was confined to training or that the system served only to record performance during testing. Scoring by a teacher does not by itself establish that students completed the assessment without assistance.

The assistance code concerns help from the system under evaluation. An accessibility accommodation may remove a barrier unrelated to the target skill, whereas a hint may supply the very step being assessed. The code alone cannot establish which accommodations or tools remained available. Claims about independent performance therefore depend on the skill assessed and the conditions of the test.

The \emph{explicit-only} analysis is restricted to \emph{Stated} records. The \emph{inclusive} sensitivity analysis adds records with unclear assistance to the primary set. All three analyses exclude confirmed assisted performance and retain the same two types of comparisons. The first is designed to isolate the contribution of a visual function by comparing otherwise matched systems with and without that function or its role in triggering assistance. For example, two tutors might deliver the same prompts and differ only in whether gaze determines their timing. The second compares the complete intervention with a condition in which the system is absent, such as usual instruction. We treat nonsignificant differences as inconclusive unless the analysis establishes equivalence. Learning outcome records carry the same direction codes, without a separate code for evidence basis.

\noindent\textbf{Extraction and Source Checks.}
For each evaluation, we recorded the educational function tested, model family, study design, results, limitations, and, where available, source locations. Model family distinguishes task-specific systems, vision-only foundation models, MFM-based systems, and hybrid or other approaches. Systems that use pretrained networks only as feature extractors are generally coded as task-specific. We checked the extracted records for internal consistency
and verified the reported findings against the original sources. We extracted C evaluations selectively for the technical synthesis and assessed V and L evaluations for inclusion in the map. Differences in selection and recording units preclude using the counts to estimate ratios across categories or rank model families. Comparisons across model families take account of inputs, task adaptation, and evaluation criteria.

Appendix~\ref{app:corpus_coding} describes the classification procedure and
reports agreement between the two passes. Appendices~\ref{app:evidence_coding} and~\ref{app:evidence_records} document the coding rules and individual records. The companion archive contains the candidate list, inclusion decisions, evidence registers, and scripts that reproduce the reported counts.

%% file: sec/03_taxonomy.tex
\section{Three-Axis Taxonomy and Research Landscape}
\label{sec:taxonomy}

\begin{figure}[t]
    \centering
    \begingroup
    \raggedright
    \footnotesize
    \hyphenpenalty=10000
    \exhyphenpenalty=10000
    \edef\CVTaxRootWidth{\the\dimexpr0.148\linewidth-8pt\relax}
    \edef\CVTaxLabelWidth{\the\dimexpr0.345\linewidth-12pt\relax}
    \edef\CVTaxDetailWidth{\the\dimexpr0.507\linewidth-16pt\relax}
    \definecolor{CVTaxRoot}{HTML}{D8E2EB}
    \definecolor{CVTaxGroup}{HTML}{E7EDF2}
    \definecolor{CVTaxLine}{HTML}{969EA6}
    \newcommand{\CVTaxCount}[1]{\textcolor{black!60}{(#1)}}
    \forestset{
        CVTaxTree/.style={
            for tree={
                grow'=east,
                anchor=west,
                parent anchor=east,
                child anchor=west,
                draw=CVTaxLine,
                line width=0.3pt,
                rounded corners=1pt,
                node options={align=flush left},
                inner xsep=2.8pt,
                inner ysep=2pt,
                edge={CVTaxLine, line width=0.3pt},
                edge path={
                    \noexpand\path[\forestoption{edge}]
                    (!u.parent anchor) -- +(3pt,0) |- (.child anchor)
                    \forestoption{edge label};
                },
                l sep=7pt,
                s sep=2pt
            },
            where level=0{
                fill=CVTaxRoot,
                text width=\CVTaxRootWidth,
                node options={align=center}
            }{},
            where level=1{
                fill=CVTaxGroup,
                text width=\CVTaxLabelWidth
            }{},
            where level=2{
                draw=none,
                text width=\CVTaxDetailWidth
            }{}
        }
    }
    \noindent\makebox[\linewidth][l]{%
    \begin{forest}
        CVTaxTree,
        [{\textbf{Axis I}\\
          Educational\\context\\[2pt]
          \emph{Activity or use}\\[1pt]
          {\scriptsize One primary label}}
            [{Classroom learning and teaching~\CVTaxCount{84}}
                [{Classroom participation, teaching practice, peer collaboration, and online instruction}]]
            [{Student work~\CVTaxCount{50}}
                [{Written solutions, essays, diagrams, scientific models, and three-dimensional designs}]]
            [{Embodied and procedural skills~\CVTaxCount{78}}
                [{Suturing, laboratory procedures, assembly, and sports}]]
            [{Accessibility and inclusive learning~\CVTaxCount{21}}
                [{Tactile graphics, accessible lectures, sign language instruction, and communication support}]]
            [{Educational content~\CVTaxCount{49}}
                [{Textbook problems, charts, lecture slides, illustrations, and instructional videos}]]
            [{Informal learning~\CVTaxCount{10}}
                [{Museum exhibits, shared reading, independent vocabulary practice, and everyday mathematics}]]
            [{Educational administration, safety, and governance~\CVTaxCount{16}}
                [{Attendance, examination integrity, and campus safety}]]
        ]
    \end{forest}%
    }
    \par\vspace{6pt}
    \noindent\makebox[\linewidth][l]{%
    \begin{forest}
        CVTaxTree,
        [{\textbf{Axis II}\\
          Visual\\information\\[2pt]
          \emph{Input or output}\\[1pt]
          {\scriptsize Multiple labels allowed}}
            [{Human and behavioral signals}
                [{Facial expressions, gaze direction, posture, and gestures}]]
            [{Social and interaction signals}
                [{Gaze exchanges, relative positions, and coordinated actions}]]
            [{Student-produced visual artifacts}
                [{Handwriting, sketches, diagrams, and three-dimensional models}]]
            [{Embodied and procedural action signals}
                [{Movement trajectories, object manipulation, and action sequences}]]
            [{Environmental and instructional context signals}
                [{Scenes, instructional materials, objects, and equipment}]]
            [{Generated and transformed visual content}
                [{Diagrams, animations, visual explanations, and adapted materials}]]
        ]
    \end{forest}%
    }
    \par\vspace{6pt}
    \edef\CVTaxExampleWidth{\the\dimexpr0.294\linewidth-10pt\relax}
    \newcommand{\CVTaxBracket}[3]{%
        \draw[CVTaxLine, line width=0.4pt]
            ([xshift=5pt, yshift=-1pt]#1.north east) -- ++(3pt,0)
            |- ([xshift=5pt, yshift=1pt]#2.south east);
        \path ([xshift=8pt]#1.north east) -- ([xshift=8pt]#2.south east)
            node[midway, anchor=west, inner xsep=4pt, font=\itshape] {#3};}
    \noindent\makebox[\linewidth][l]{%
    \begin{forest}
        CVTaxTree,
        where level=2{text width=\CVTaxExampleWidth}{},
        [{\textbf{Axis III}\\
          Educational\\function\\[2pt]
          \emph{Intended role}\\[1pt]
          {\scriptsize One primary label}}
            [{Perception~\CVTaxCount{55}}
                [{Identify an assembly step},name=fPer]]
            [{Interpretation~\CVTaxCount{50}}
                [{Infer confusion},name=fInt]]
            [{Assessment~\CVTaxCount{92}}
                [{Check for an omitted step}]]
            [{Feedback and interaction~\CVTaxCount{42}}
                [{Suggest a correction},name=fFb]]
            [{Content understanding~\CVTaxCount{22}}
                [{Read a chart},name=fCu]]
            [{Content generation~\CVTaxCount{31}}
                [{Create a teaching diagram},name=fCg]]
            [{Institutional decisions and governance~\CVTaxCount{16}}
                [{Flag an exam for review},name=fGov]]
        ]
        \CVTaxBracket{fPer}{fFb}{\shortstack[l]{Observation-to-\\action chain}}
        \CVTaxBracket{fCu}{fCg}{Content branch}
        \CVTaxBracket{fGov}{fGov}{Governance branch}
    \end{forest}%
    }\par
    \endgroup
\caption{\textbf{Three-Axis Taxonomy of Computer Vision for Education.}
Each of the 308 included studies in Table~\ref{tab:context_function} contributes one primary context on Axis~I and one primary function on Axis~III. Axis~II permits multiple labels for the visual information a system analyzes or produces. Differences between classification passes preclude reporting counts for this axis (Section~\ref{sec:coding}).}
    \label{fig:taxonomy}
\end{figure}
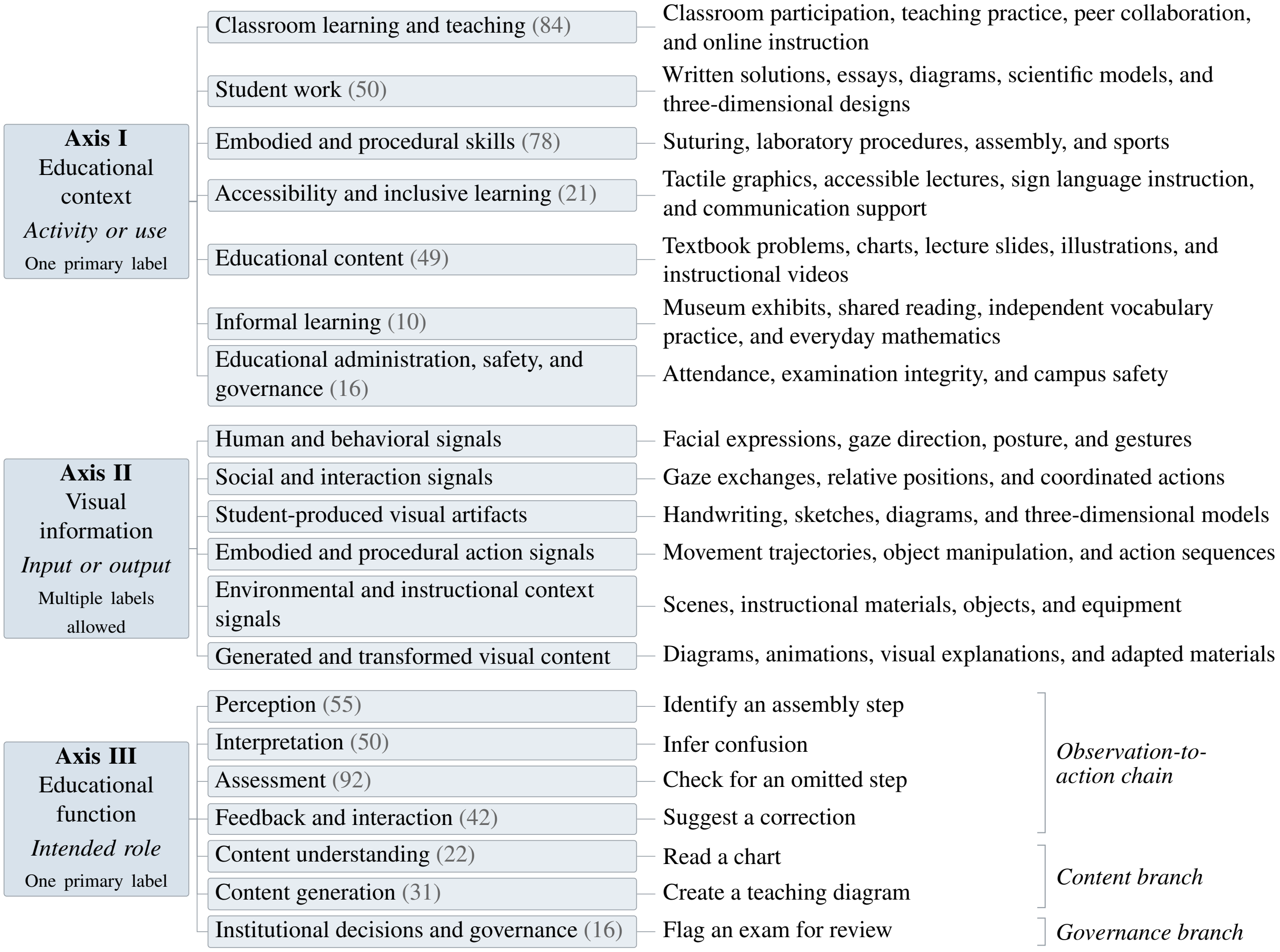

In a video of an assembly exercise, a student's hand briefly obscures a connector. Can a tutor reviewing the video tell whether the student skipped a required step? The three axes in Figure~\ref{fig:taxonomy} clarify what the tutor would need to know. The \emph{educational context} specifies the procedure being taught and hence which steps are required. The available \emph{visual information} limits what the tutor can observe. The \emph{educational function} determines which aspect of the performance matters for the intended decision. For assessment, a second camera angle could help distinguish a skipped step from one hidden from view. For feedback, the tutor must also decide whether to intervene and what guidance would help the student. The same recording can thus support several educational functions, each requiring a different evaluation.

\subsection{Axis I: Educational Context}
\label{sec:educational_context}

The primary context describes the educational activity or use central to a study, including its setting and population (Sections~\ref{sec:intro} and~\ref{sec:coding}). The seven categories capture different aspects of educational use, including the setting, the object of analysis, and the learner's access needs, and are not mutually exclusive. When several categories apply, we assign the primary context according to the study's principal educational claim. The counts therefore omit secondary contexts. \emph{Classroom learning and teaching} covers organized instruction, including studies of teaching practice and peer collaboration~\cite{ahuja2019edusense,stewart2021multimodal}. \emph{Informal learning} covers self-directed or everyday activities, such as exploring a museum exhibit~\cite{yannier2022intelligent} and practicing vocabulary independently~\cite{chen2025retassist}. A learner at home might use the same app for an exercise assigned in an online course and for self-directed practice. We classify the first activity as classroom learning and the second as informal learning.

A study that evaluates a student's computer-aided design (CAD) model falls under \emph{student work}, alongside handwritten solutions and scientific drawings~\cite{yoon2025caduboost,baral2025drawedumath,zhai2022applying}. For \emph{embodied and procedural skills}, the focus is on how a person performs the task. Two students can produce identical devices even if one initially fits a part incorrectly and then corrects the mistake. An evaluation of the finished device would miss that difference in performance. Hoffmann \etal~\cite{hoffmann2024aixsuture} use the AIxSuture dataset to classify skill levels from videos of medical and dental students practicing open suturing. AIFit analyzes exercise movements to provide corrective feedback~\cite{fieraru2021aifit}.

\begin{figure}[t]
    \centering
    \includegraphics[width=\textwidth]{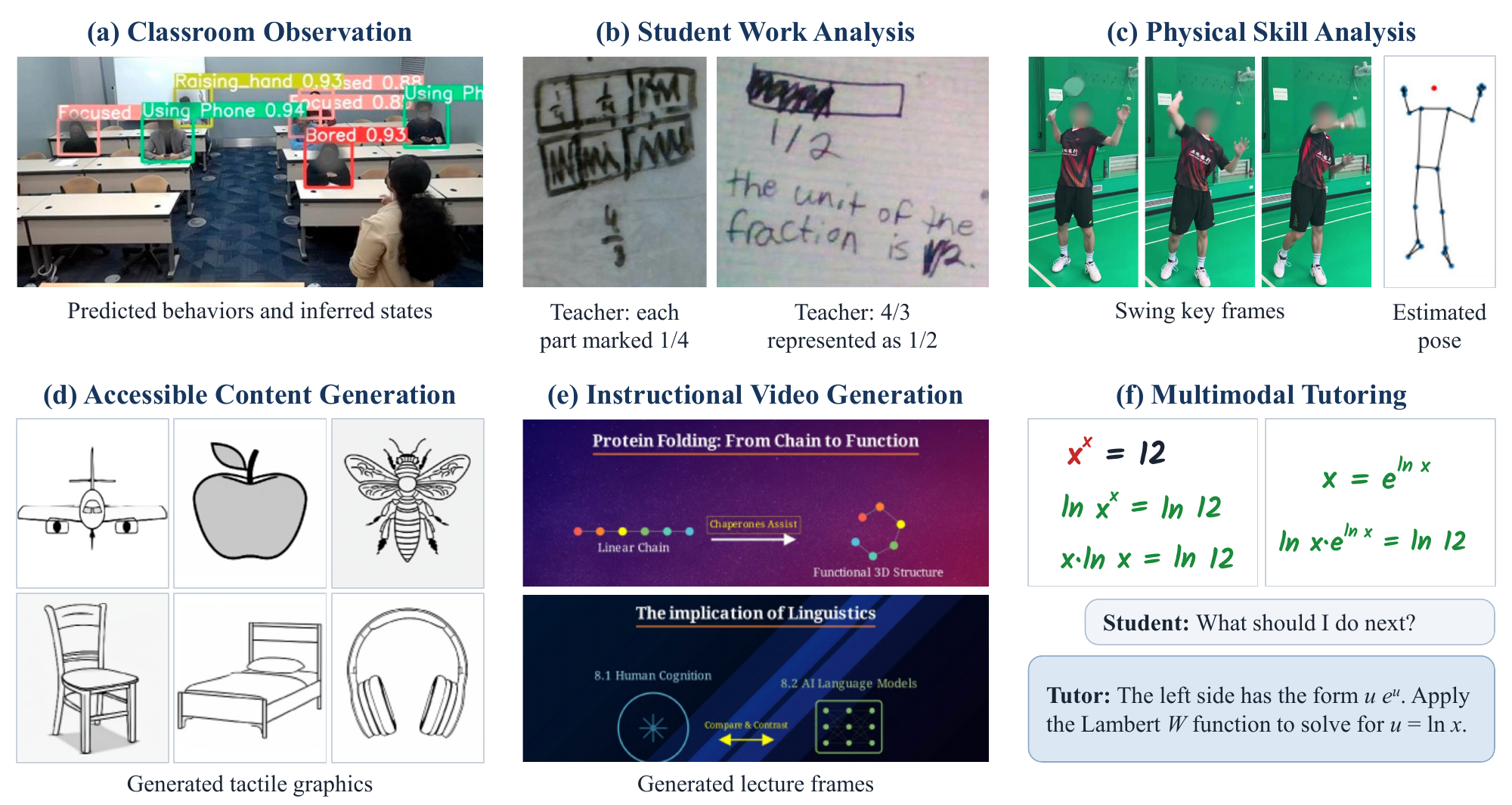}
    \caption{\textbf{Representative Applications of Computer Vision in Education.}
    (a)~Predicted classroom behaviors and inferred states~\cite[Fig.~9]{trabelsi2023realtime}.
    (b)~Teacher annotations of errors in students' representations of $4/3$ with fraction strips~\cite[Fig.~3]{baral2025drawedumath}.
    (c)~Key frames and estimated poses for badminton instruction~\cite{hsu2025badminton}. We blurred the faces.
    (d)~Tactile graphics generated from natural images~\cite{khan2025tactilenet}, adapted from the \href{https://arxiv.org/abs/2504.04722v1}{preprint}. The source photographs are omitted.
    (e)~Cropped frames from instructional videos generated using code~\cite{wang2026teachmaster}.
    (f)~Tutoring example adapted from MMTutorBench~\cite{yang2025mmtutorbench}. We redrew the handwritten steps and condensed the dialogue, adding a simulated student question.
    The examples illustrate intended uses. They do not establish educational effectiveness. Adapted from the cited sources under \href{https://creativecommons.org/licenses/by/4.0/}{CC BY 4.0}.}
    \label{fig:applications}
\end{figure}

We assign a study to \emph{educational content} when its principal claim concerns the instructional material itself, including visual problems, lecture videos, and explanatory graphics~\cite{lu2022learn,song2025videommlu,he2025eduvisbench}. For example, a study evaluating the scientific accuracy of an instructional diagram belongs to \emph{educational content}, whereas a study examining a student's drawing of the same diagram for evidence of conceptual understanding belongs to \emph{student work}. We assign a study to \emph{accessibility and inclusive learning} when it primarily addresses a specific access or communication need, whether by transforming materials or by supporting participation and instruction. A system that generates tactile graphics for blind learners~\cite{khan2025tactilenet}, for instance, serves an accessibility need through content generation. Claims about access, participation, and skill acquisition~\cite{anderer2025making,fontanadevargas2022aac,sheng2026mobile} require different evidence, such as whether learners can follow a lecture, contribute to a discussion, or produce a sign without a prompt. Figure~\ref{fig:applications} shows how systems analyze classroom behavior, student work, and movement, generate accessible graphics and instructional videos, and respond to a learner's question.

\emph{Educational administration, safety, and governance} covers institutional uses such as attendance monitoring, examination proctoring, and campus safety~\cite{ismail2022webbased,atoum2017automated,omarov2022skeleton}. Under our coding rules, the same 16 studies occupy this context and the governance branch of Axis~III (Section~\ref{sec:educational_function}), and the two labels therefore provide no independent information about these studies. The context identifies the institutional purpose of the application, while the function identifies the decision that the system supports.

\subsection{Axis II: Visual Information}
\label{sec:visual_evidence}

Axis~II describes the visual information a system analyzes or produces. A single recording can support several labels, depending on which features and relations the system uses. In classroom video, \emph{human and behavioral signals} describe individuals through facial movements, gaze, posture, and gestures~\cite{bosch2015automatic,abedi2024engagement}. \emph{Social and interaction signals} capture relations among participants, including the relative timing of their actions~\cite{stewart2021multimodal}. Two students might gesture simultaneously in one recording and take turns in another. If each student makes the same number of gestures in both recordings, even perfect individual counts cannot distinguish these patterns. \emph{Environmental and instructional context signals} identify the objects or materials to which learners attend or refer~\cite{mathew2024gescam}. This category also covers instructional materials analyzed in their own right, such as lecture slides~\cite{lee2023lecture}. It describes visible content, whereas Axis~I describes the educational use.

The intended judgment determines which relations a visual representation must preserve. In \emph{student-produced visual artifacts}, the layout of symbols or parts can determine the meaning of a response~\cite{baral2025drawedumath,yoon2025caduboost}. For example, $x_2$ and $x^2$ contain the same symbols in the same reading order. Distinguishing an index from an exponent requires preserving the vertical position of the numeral. In a CAD model, the relative positions of parts can determine whether a design meets a specification. For \emph{embodied and procedural action signals}, the order of steps, movement trajectories, and changes in object state can reveal how the learner performed a task~\cite{grauman2024egoexo4d,sener2022assembly101}. The file format alone cannot distinguish these categories. A video can document a developing artifact, and a sequence of photographs can document a procedure.

\emph{Generated and transformed visual content} includes tactile graphics, teaching diagrams, and explanatory videos produced by a system~\cite{khan2025tactilenet,he2025eduvisbench,chen2025code2video}. In interactive systems, an output can become the next input. In Interactive Sketchpad, students annotate a tutor-generated diagram and send it back for further guidance~\cite{chen2025interactive}. The returned image contains both generated content and a student-produced artifact. Evaluating the student's contribution therefore requires distinguishing the marks introduced by the learner from those supplied by the tutor.

\subsection{Axis III: Educational Function}
\label{sec:educational_function}

We assign the primary function according to the study's principal claim. For each evaluation, we separately record the function tested, the model family, and the evidence category (Section~\ref{sec:coding}). Systems from different model families can serve the same function, and evaluations of that function can examine different claims. The first four functions in Figure~\ref{fig:taxonomy} form an \emph{observation-to-action chain} linking visual observations to instructional decisions without prescribing a fixed computational sequence.

\emph{Perception} identifies observable entities, actions, and events, including raised hands, gaze targets, and handwritten expressions~\cite{buehler2023automated,bozkir2025automated,zhang2017watch}. \emph{Interpretation} infers states or processes such as engagement, mind wandering, and collaboration~\cite{gupta2016daisee,hutt2024webcam,stewart2021multimodal}. This distinction parallels a central problem in learning analytics, where researchers use observable behaviors and digital traces to draw inferences about learning constructs~\cite{wise2021collaborative}. Detecting that two students look at the same diagram is perception. Inferring that they are collaborating is interpretation. Since students working independently may also consult the same diagram, a test of collaboration could examine whether they build on each other's contributions.

Within this taxonomy, \emph{assessment} refers to applying specified criteria to judge student work, skill execution, or teaching practice for an educational purpose~\cite{zhai2022applying,tang2020uncertainty,hou2024automated}. Estimating a learner's level of engagement is interpretation, whereas rating a lesson against a teaching-quality rubric is assessment, even when both draw on the same recording. Recognizing which step a learner performs is perception, whereas judging that the learner skipped a required step is assessment~\cite{peddi2024captaincook4d}. Selecting or delivering instructional guidance, or helping learners or educators choose it, falls under \emph{feedback and interaction}~\cite{fieraru2021aifit,knapp2024poseaware,gurtl2025automated}. The same omission may call for a reminder if the learner overlooked the step or a demonstration if the learner is unsure how to perform it. An evaluation of error detection leaves this choice unresolved.

A teacher may judge the same diagram for formative or summative purposes. During practice, the teacher may use the judgment to choose a follow-up question. For a final grade, the teacher needs evidence that the score reflects the intended knowledge and that comparable responses receive consistent scores. Judging the diagram falls under \emph{assessment} in both cases. Evaluating the choice of a follow-up question falls under \emph{feedback and interaction}.

In the content branch, \emph{content understanding} refers to the analysis of educational materials by a model, including interpreting charts, solving visual mathematics problems, and answering questions about lectures~\cite{masry2022chartqa,lu2024mathvista,song2025videommlu}. Judging a student's solution to one of these problems remains \emph{assessment}. \emph{Content generation} creates or transforms instructional materials~\cite{lee2025fromtext,khan2025tactilenet,chen2025code2video}. A generated diagram illustrates the boundary between content generation and feedback. A study of the diagram's scientific accuracy evaluates the material itself, whereas a study of the tutor's choice of that diagram for a learner with a particular misconception evaluates the guidance.

The intended response to an observation distinguishes the \emph{institutional decisions and governance} branch from instructional feedback. Classroom sensing and exam proctoring can both track student behavior~\cite{ahuja2019edusense,atoum2017automated}. A teacher may use an alert to offer help during practice, whereas an exam proctor may use it to initiate an investigation. Proctoring studies examine whether a system flags students assigned to cheat~\cite{bergmans2021efficacy} and whether flagging rates differ across student groups~\cite{yoderhimes2022racial}. A flag alone cannot establish misconduct. Section~\ref{sec:governance} discusses the consequences of these decisions.

\subsection{Study Distribution, Datasets, and Benchmarks}
\label{sec:research_landscape}

\noindent\textbf{Primary Functions.}
In Table~\ref{tab:context_function}, perception and interpretation account for 77 of 84 classroom studies. Assessment accounts for 43 of 50 studies of student work and 45 of 78 studies of embodied and procedural skills. Content understanding and generation account for 46 of 49 studies of educational content, partly by definition. An empty cell indicates that no study in that context had the corresponding primary function. A proctoring system may still use face detection even though the governance row contains no perception studies. The two classification passes differed on the primary function for 32 of the 308 studies (Appendix~\ref{app:corpus_coding}), and small differences between cells warrant caution.

The columns show how functions vary in their coverage of educational contexts. Of the 50 interpretation studies, 44 concern classroom learning and teaching. Of the 92 assessment studies, 88 concern student work or embodied and procedural skills. Sections~\ref{sec:interpretation} and~\ref{sec:assessment} draw primarily on these contexts, and generalizing their findings to other settings requires separate evidence. The 42 studies of feedback and interaction span 6 contexts, with 21 in embodied and procedural skills and 3 in classroom learning and teaching.

\begin{table}[t]
    \centering
    \caption{\textbf{Representative Datasets and Benchmarks for Educational Vision.}
    Resources are grouped by primary educational context. Each example pairs a computational task with a question about educational validity (V) or learning outcomes (L). The questions illustrate what a task score alone leaves open. Some have been examined directly.}
    \label{tab:representative_resources}
    \begingroup
    \small
    \setlength{\tabcolsep}{4pt}
    \renewcommand{\arraystretch}{1.10}
    \renewcommand{\tabularxcolumn}[1]{m{#1}}
    \definecolor{CVSurveyGroup}{HTML}{E7EDF2}
    \definecolor{CVSurveyRule}{gray}{0.85}
    \setlength{\arrayrulewidth}{0.25pt}
    \newcommand{\CVResourceRule}{\arrayrulecolor{CVSurveyRule}\hline\arrayrulecolor{black}}
    \newcommand{\CVResourceGroup}[1]{\rowcolor{CVSurveyGroup}\multicolumn{4}{@{}l}{\textbf{\emph{#1}}}\\}
    \begin{tabularx}{\linewidth}{@{}>{\raggedright\arraybackslash}m{0.215\linewidth}>{\raggedright\arraybackslash}X>{\bfseries}c@{\hspace{4pt}}>{\raggedright\arraybackslash}X@{}}
        \toprule
        \centering\arraybackslash\textbf{Resource} &
        \centering\arraybackslash\textbf{Example Computational Task} &
        \multicolumn{2}{c@{}}{\textbf{Further Educational Question}} \\
        \midrule
        \CVResourceGroup{Classroom learning and teaching}
        SCB-Dataset~\cite{yang2023scb} & Detect and classify student and teacher behaviors in classroom images & V & When does a detected action indicate participation in the assigned activity?\\\CVResourceRule
        DAiSEE~\cite{gupta2016daisee} & Predict observers' ratings of engagement and affect from learner videos & V & Do predictions track independent learner reports of engagement over the same intervals?\\\CVResourceRule
        TeachObs~\cite{jeong2026teachobs} & Predict codes for each 15-second scene from its transcript with or without the middle frame & V & Do predicted codes track independent ratings of teaching practice?\\
        \midrule
        \CVResourceGroup{Student work}
        DrawEduMath~\cite{baral2025drawedumath} & Answer questions about images of students' handwritten mathematics solutions & V & Does the model describe incorrect solutions as accurately as correct ones~\cite{lucy2026aftermath}?\\\CVResourceRule
        EssayJudge~\cite{su2025essayjudge} & Predict expert scores for writing traits from an essay and its visual prompt & V & Do scoring errors differ across groups of writers?\\
        \midrule
        \CVResourceGroup{Embodied and procedural skills}
        Ego-Exo4D~\cite{grauman2024egoexo4d} & Estimate proficiency from first- and third-person videos of skilled activities & V & Do proficiency estimates predict performance on a separate skill test?\\\CVResourceRule
        Assembly101~\cite{sener2022assembly101} & Identify mistakes and corrections in multiview assembly videos & V & For the same type of error, do miss rates differ between novice and experienced assemblers?\\\CVResourceRule
        CaptainCook4D~\cite{peddi2024captaincook4d} & Detect procedural errors in videos of cooking tasks & L & After feedback, do learners make fewer errors when cooking unaided?\\
        \midrule
        \CVResourceGroup{Accessibility and inclusive learning}
        PopSign ASL v1.0~\cite{starner2023popsign} & Recognize isolated American Sign Language signs in smartphone videos & L & Can learners produce the practiced signs without prompts?\\
        \midrule
        \CVResourceGroup{Educational content}
        ScienceQA~\cite{lu2022learn} & Answer multiple-choice science questions that include images & L & Can learners apply a scientific concept after studying a model's explanation?\\\CVResourceRule
        MathVista~\cite{lu2024mathvista} & Solve mathematics problems presented in visual contexts & L & Can students solve new problems unaided after studying model solutions?\\\CVResourceRule
        Video-MMLU~\cite{song2025videommlu} & Caption lecture videos and answer questions about their content & L & What do students retain after studying a lecture with generated captions?\\\CVResourceRule
        EduVisBench~\cite{he2025eduvisbench} & Generate visual explanations of technical problems for rubric-based evaluation & L & Can students apply the illustrated principle to a new problem?\\
        \bottomrule
    \end{tabularx}
    \endgroup
\end{table}

\noindent\textbf{Source Types.}
The two largest groups of assessment studies differ in source type despite their similar size (Appendix~\ref{app:corpus_coding}). Of the 43 studies assessing student work, 29 are education-directed and 14 have no assigned source type. Of the 45 studies assessing embodied and procedural skills, 5 are education-directed, 25 are enabling technical resources, and 15 have no assigned source type. The enabling resources include action quality assessment methods and benchmarks for detecting procedural errors~\cite{parmar2019what,tang2020uncertainty,peddi2024captaincook4d}. With the existing labels held fixed, classifying all 15 unassigned skill assessment studies as education-directed would raise the count from 5 to 20, still below the 29 already identified for student work.

Within embodied and procedural skills, assessment studies outnumber feedback studies 45 to 21, although their relative coverage of education-directed research is uncertain. Of the 21 feedback studies, 6 are education-directed and 15 have no assigned source type. Holding the assigned labels fixed gives overlapping ranges of 5 to 20 education-directed studies for assessment and 6 to 21 for feedback. Either function could therefore have the larger count.

Of the 22 studies of content understanding, 14 are enabling technical resources, 1 is education-directed, and 7 have no assigned source type. All 48 classroom studies with an assigned source type are education-directed, while the other 36 have none. Skill assessment and content understanding contain 39 of the 50 studies identified as enabling technical resources. By definition, these resources support a specific educational task without operationalizing an educational use (Appendix~\ref{app:corpus_coding}). Establishing their educational value requires examining how they are incorporated into teaching and learning activities.

\noindent\textbf{Datasets and Benchmarks.}
Table~\ref{tab:representative_resources} pairs a computational task for each resource with a further educational question. Predicting engagement on DAiSEE~\cite{gupta2016daisee} is an interpretation task. Agreement with the observers' ratings measures technical capability (C), while comparing the predictions with learners' independently collected reports for the same intervals would address educational validity (V). For generated lecture captions, a test of what learners retain after viewing the lecture would address learning outcomes (L).

A study can contribute evidence about a function other than its primary one. We classify the study by Lucy \etal~\cite{lucy2026aftermath} under assessment of student work. Using DrawEduMath~\cite{baral2025drawedumath}, the authors compared the accuracy of model descriptions across correct and incorrect solutions to the same problem. We code this analysis as V for perception (Appendix~\ref{app:evidence_records}), since it examines whether the model describes what students wrote with comparable accuracy across the two response groups. The models described erroneous solutions less accurately, and these are the responses that need correction. Overall accuracy can conceal such a difference, and its effect on grading requires a separate comparison. Section~\ref{sec:capability_validity} examines how computational approaches and evaluation designs address such concerns within each educational function.

%% file: sec/04_ceiling.tex
\section{From Visual Capability to Educational Validity}
\label{sec:capability_validity}

A model can read a student's solution, score it, and suggest a correction in one response. A plausible correction alone tells us little about how the model reached it. Did the model preserve the student's mistake when reading the solution, apply the rubric to the work shown, and leave the next step for the student? We examine these questions separately by educational function (Section~\ref{sec:educational_function}).

Task-specific models typically learn a predefined mapping from visual inputs to outputs. Pretrained vision encoders allow several tasks to share a visual representation, while MFMs can also receive instructions, examples, and scoring criteria through language. A single educational system may combine these approaches. Expanding the range of tasks a model can perform need not improve its accuracy on any particular task. For each function, we ask which distinctions in the available visual information (Section~\ref{sec:visual_evidence}) must be preserved for the intended educational judgment. We then examine which \emph{capabilities} current designs demonstrate, where they fail, and what evidence supports their educational use (Section~\ref{sec:intro}). Since datasets and reference standards differ across studies, we base comparisons of model performance on within-study evidence. When architecture, inputs, or training vary together, the results characterize the configurations tested. Table~\ref{tab:within_study} groups comparisons by what varies within each study, from the information available to the model to the intervention learners receive. Section~\ref{sec:governance} addresses institutional decisions and governance.

\begin{table}[!htbp]
    \centering
    \caption{\textbf{Within-Study Comparisons of Educational Vision Systems.}
    Rows are grouped by what varies within each study. Tasks, samples, and metrics differ across rows. MAE denotes mean absolute error, QWK denotes quadratically weighted kappa, and OCR denotes optical character recognition.}
    \label{tab:within_study}
    \begingroup
    \small
    \setlength{\tabcolsep}{4pt}
    \renewcommand{\arraystretch}{1.10}
    \renewcommand{\tabularxcolumn}[1]{m{#1}}
    \definecolor{CVCompareGroup}{HTML}{E7EDF2}
    \definecolor{CVCompareRule}{gray}{0.85}
    \setlength{\arrayrulewidth}{0.25pt}
    \newcommand{\CVCompareRowRule}{\arrayrulecolor{CVCompareRule}\hline\arrayrulecolor{black}}
    \newcommand{\CVComparisonGroup}[1]{\rowcolor{CVCompareGroup}\multicolumn{3}{@{}l}{\textbf{\emph{#1}}}\\}
    \begin{tabularx}{\linewidth}{@{}>{\raggedright\arraybackslash}m{0.186\linewidth}>{\raggedright\arraybackslash}m{0.351\linewidth}>{\raggedright\arraybackslash}X@{}}
        \toprule
        \centering\arraybackslash\textbf{Study} &
        \centering\arraybackslash\textbf{Comparison and Conditions} &
        \centering\arraybackslash\textbf{Reported Results} \\
        \midrule
        \CVComparisonGroup{Task Adaptation and Access to Visual Information}
        Bueno \etal~\cite{bueno2026exploring} & Compare adapted X-CLIP and V-JEPA~2 with zero-shot Qwen2.5-VL on 24 classroom activities. Vary prior context for X-CLIP ViT-L/14. & Macro-F1 was 0.513--0.577 for adapted encoders and 0.423 for Qwen. X-CLIP scored 0.558, 0.577, and 0.567 with 0, 1, and 3 seconds of prior context. \\\CVCompareRowRule
        TeachObs~\cite{jeong2026teachobs} & Add the middle frame to each 15-second transcript. Same 5 models, 1,099 scenes, and 39 codes. & Mean macro-F1 rose from 0.256 to 0.435. Mean codes per scene rose from 6.30 to 10.15 against a reference mean of 8.40. \\\CVCompareRowRule
        Yu \etal~\cite{yu2026semanticwindows} & Add behavioral features from a 15-minute interval covering tested or other material in one course. & Target-item MAE was 5.05 points at baseline, 2.60 with aligned content, 5.18 with other content, and 2.71 with the full lesson. \\
        \midrule
        \CVComparisonGroup{Representations and Processing Pipelines}
        SketchMind~\cite{latif2025sketchmind} & Add a sketch reasoning graph to GPT-4.1 for scoring student drawings with one or multiple agents. & Mean accuracy against expert labels rose from 62.9\% to 82.8\% with one agent and from 77.4\% to 90.2\% with multiple agents. \\\CVCompareRowRule
        \mbox{EDU-CIRCUIT-HW} \cite{sun2026educircuithw} & Vary the recognizer across 6 models with a fixed grader for handwritten circuit solutions. & Transcription errors affected 37.62--85.43\% of solutions. Agreement was 75.05--87.91\% on error presence and 56.92--74.27\% on types and deductions. \\\CVCompareRowRule
        Gold and Zesch~\cite{gold2020exploring} & Score digitized answers and handwritten copies with the same scorer. Vary recognition settings. & QWK was 0.65 for digitized answers, 0.21 and 0.30 with basic and full preprocessing, and 0.53 with corrected segmentation and a task-specific dictionary. \\\CVCompareRowRule
        CAGE~\cite{kukreja2026cage} & Compare code, commercial image generators, open-source diffusion, and hybrid generation on 400 prompts. Rate appeal on 200 diagrams. & OCR label matches were 95.6--97.2\%, 59.1--73.8\%, 11.3--18.7\%, and 92.4\%, respectively. Appeal ratings in the same order were 2.0--2.1, 3.8--4.2, 3.8--4.1, and 3.9 out of 5. \\
        \midrule
        \CVComparisonGroup{Response Groups and Sensitivity to a Single Input}
        Lucy \etal~\cite{lucy2026aftermath} & Compare descriptions of correct and erroneous work on the same problems (11 VLMs). Test 4 on redrawn images. & All 11 were less accurate on erroneous work. The gap persisted for all 4 tested after redrawing. On selected content-description questions, 29--35\% of incorrect answers about erroneous work matched the majority reference answer for correct work. \\\CVCompareRowRule
        Sun~\cite{sun2026basketball} & Reverse the shot outcome supplied to a basketball technique scorer, holding other inputs fixed. & The technique score changed by 0.63 points on average and at most 1.88 out of 100. \\
        \midrule
        \CVComparisonGroup{Selection of Cases for Automatic Processing}
        Kortemeyer \etal~\cite{kortemeyer2025artificial} & Vary partial-credit and risk thresholds for accepting calculus grading decisions. & $R^2$ against teaching-assistant scores was about 0.85 unfiltered, 0.89 at 81\% acceptance, and 0.95 at roughly 30\% acceptance. \\\CVCompareRowRule
        Nasriddinov \etal~\cite{nasriddinov2025generating} & Compare video plus context, predicted triplets plus context, and confidence filtering with GPT-4o. & Mean fidelity to trainer feedback was 2.17, 2.33, and 2.44 out of 5. Sample sizes were 1,405, 1,364, and either 307 (text) or 228 (appendix). \\
        \midrule
        \CVComparisonGroup{Intervention Received by Learners}
        RetAssist~\cite{chen2025retassist} & Add generated images to vocabulary practice with 24 learners in a counterbalanced within-subjects study. & The system main effect across immediate and one-week tests was significant for fluency ($\eta^2=0.041$) and nonsignificant for vocabulary quiz scores. \\
        \bottomrule
    \end{tabularx}
    \endgroup
\end{table}

\subsection{Perception}
\label{sec:perception}

\noindent\textbf{From Detections to Events.} \emph{Human and behavioral signals} support judgments about an individual once detections are linked to a person and an event. Counting hand raises, for example, requires identifying who raised a hand and how often. EduSense extracts behavioral features from classroom recordings~\cite{ahuja2019edusense}, and a two-camera system estimates the head direction of learners and instructors at a distance~\cite{ahuja2021classroom}. Two detections seconds apart could represent one sustained action, two actions by the same learner, or actions by different learners. Distinguishing these possibilities requires both temporal continuity and accurate identity tracking. For \emph{embodied and procedural action signals}, tracking both hands and instruments similarly supports estimates of path length and movement counts~\cite{goldbraikh2022video}.

B{\"u}hler \etal~\cite{buehler2023automated} detected raised hands from pose embeddings with a best F1 of 0.76 in 2-second windows. Across 22 validation videos, the mean absolute error (MAE) per student per lesson was 3.76 events against a manual mean of 6.10. Fragmented tracks could split a single hand raise into several events. On the subset of tracks spanning at least 90\% of the video, MAE was 3.34. Despite these errors, automated and manual counts correlated similarly with self-reported cognitive engagement ($r=0.222$ for both), situational interest (0.288 and 0.326), and involvement (0.201 and 0.213)~\cite{buehler2023automated}. The study did not test equivalence. A system can preserve an association across students while miscounting an individual's hand raises. A teacher might use those counts to decide whom to invite into a discussion. Understanding how a student contributes also requires attending to what the student says and how others respond.

\noindent\textbf{Task Adaptation and Visual Context.} Across 24 instructional activities in held-out lessons, fine-tuned X-CLIP and frozen V-JEPA~2 with trained attention probes outperformed zero-shot Qwen2.5-VL-32B-Instruct on macro-F1~\cite{bueno2026exploring}. Since architecture and adaptation varied together, the comparison cannot isolate the contribution of either. For X-CLIP ViT-L/14, adding 1 second of preceding context to a 1-second clip improved macro-F1 by 0.019. Extending context to 3 seconds reduced that gain to 0.009. Frame counts also increased from 8 to 16 to 32, leaving the effect of temporal span confounded with the number of frames. The relative performance of X-CLIP and Qwen varied by activity. X-CLIP ViT-L/14 led overall and achieved an F1 of 0.877 for a standing teacher. For on-task student conversation, its F1 was 0.080, below the 0.163 achieved by Qwen~\cite{bueno2026exploring} (\href{https://arxiv.org/html/2512.00087v1}{supplementary Table~7}). The labels differed in frequency, and none of the models received speech or transcripts, a potentially important cue to whether a conversation concerned the task.

TeachObs examined what an image adds to a transcript~\cite{jeong2026teachobs}. Adding the middle frame of each 15-second scene raised mean macro-F1 from 0.256 to 0.435 across 5 models. The mean number of predicted codes per scene shifted from about 25\% below the reference count to 21\% above it. The net increase comprised 2.62 additional true positives and 1.23 additional false positives per scene. A single frame can reveal behaviors missing from the transcript while leaving their duration and order unobserved.

\noindent\textbf{Error Direction and Subgroups.} In Greek Sign Language practice, fingerspelled-word accuracy was 76.00\% for 7 less experienced learners and 93.75\% for a group of 4 more experienced learners and 1 expert~\cite{papadimitriou2025greek}. These small groups support a descriptive comparison. Across 216 production exercises, 10 of 16 rejected first attempts were correct. All observed recognition errors were false rejections, potentially prompting unnecessary corrections. With few incorrect attempts, the study had limited opportunity to detect false acceptance. The direction of a group difference can also depend on the task. Across six Indonesian schools, GPT-4o transcribed short English answers exactly in 61.8\% of rural and 67.1\% of urban cases. The ordering reversed in mathematics (27.9\% and 23.3\%)~\cite{aisyah2025handwriting}. Pooling subjects would obscure this reversal. School and island varied with location, precluding attribution to location alone.

\subsection{Interpretation}
\label{sec:interpretation}

\noindent\textbf{What the Reference Measures.} A learner may appear attentive while thinking about something unrelated to the task. \emph{Human and behavioral signals} record gaze, posture, and facial movement, from which attention and engagement must be inferred. What agreement with an engagement label establishes therefore depends on which aspect of engagement the label captures, who supplied it, and which interval it describes. DAiSEE provides observer ratings of learner videos~\cite{gupta2016daisee}. EngageNet pairs expert ratings of 10-second clips with learners' retrospective reports after each video~\cite{singh2023attention}. A video-level report cannot locate a momentary lapse. Gaze-based detectors instead use reports elicited during learning to label intervals of mind wandering~\cite{hutt2019automated,hutt2024webcam}.

Even when the intervals align, an observer's judgment can diverge from the learner's experience. For example, the relation between facial movements and particular emotions varies across individuals and situations~\cite{barrett2019emotional}. When ratings rely on facial behavior, a model may reproduce those ratings accurately while leaving the learner's internal state uncertain. Comparing predictions with independently collected learner reports for the same intervals can help assess that interpretation.

For \emph{social and interaction signals}, language prompts permit questions about group activity beyond a classifier's fixed labels~\cite{sivakumaran2025multimodal}. For individual engagement, Shah \etal{}~\cite{goyal2026zeroshot} obtained a best four-class zero-shot accuracy of 39.0\%
from the middle frames of 300 test clips from DAiSEE~\cite{gupta2016daisee}, against a majority baseline of 35.3\%. On the Student Classroom Behaviour (SCB) dataset~\cite{yang2023scb}, the same study found that CLIP accuracy ranged from 14.4\% to 67.3\% across prompts, with a best quadratically weighted kappa (QWK) of 0.599. This spread of 52.9 percentage points across prompts concerns scene labels derived from several students' visible behaviors. It leaves open whether CLIP can distinguish engagement levels for an individual learner.

A separate evaluation used an individual reference for inattention. Becquet \etal~\cite{becquet2026leveraging} overlaid learner gaze on 20-second lecture clips. Against retrospective self-reports of inattention, the best zero-shot VLM macro-F1 matched the proportional-random baseline (0.500). The generated explanations received no independent evaluation. We code overall agreement with the reports as technical capability (C). A separate question of educational validity (V) is whether the predictions distinguish inattention from other reasons a learner might look away (Section~\ref{sec:coding}).

\noindent\textbf{Relations to Independent Educational Measures.} Hutt \etal~\cite{hutt2019automated} found negative correlations between predicted mind wandering and post-test scores. In Study~2, neither the global model ($\rho=-0.112$, $p=0.26$) nor the locality model ($\rho=-0.177$, $p=0.076$) showed a significant association. Study~5 reported $\rho=-0.20$ for predictions averaged over sliding windows without a significance test.

A later webcam study~\cite{hutt2024webcam} compared the detector and its training labels against the same comprehension measure. Predicted task-unrelated thought (TUT) correlated with observed comprehension accuracy ($\rho=-0.272$, $p<0.05$). We use the authors' Table~4 entry for observed scores. Their text reports $-0.23$ (Appendix~\ref{app:evidence_records}). Aggregated by student, the self-reports used as training labels correlated with comprehension at $\rho=-0.109$ (nonsignificant) and with predicted TUT at $\rho=0.277$ ($p<0.05$). Although the correlation with comprehension was larger in magnitude for predictions than for self-reports, the authors did not test whether these correlations differed. Even an independently collected comprehension measure cannot, on its own, distinguish TUT from other sources of reading difficulty. Testing whether acting on the predictions improves learning requires an intervention study. None of the mapped MFM validity records examines relations to independent educational measures (Section~\ref{sec:evidence_landscape}).

\noindent\textbf{Aligning Observations With Tested Content.} The relation between an observation and a test score may depend on which part of the lesson the test covers. Yu \etal~\cite{yu2026semanticwindows} studied 90 students in three cohorts taught by one instructor. Before each lesson, the instructor mapped 10 test items to the 15-minute interval covering their content. Adding behavioral features from that interval to a baseline using pre-lesson score, degree level, and cohort reduced MAE on those items from 5.05 to 2.60 points. The 2.45-point reduction had a 95\% student-level bootstrap interval of 1.79--3.10, conditional on these classrooms and fixed out-of-fold predictions. An equally long interval covering other material yielded 5.18, although equal duration need not imply equal numbers of valid observations. The aligned interval used one-third of the full lesson's valid observations and yielded slightly lower error (2.60 versus 2.71). Error on other items remained 4.74. The gain was specific to the tested content within this course. Timing varied with cohort, precluding a causal claim about lesson timing.

\noindent\textbf{Comparability Across Learners.} In the pooled webcam data, agreement for TUT detection was lower for the 42 Black participants than for the 125 White participants ($\kappa=0.04$ and $0.17$), with similar agreement for response correctness ($0.56$ and $0.59$)~\cite{hutt2024webcam}. Across five datasets, the direction of the F1 difference between learners with and without glasses varied~\cite{bodonhelyi2026safeguarding}. Some test sets included only 1 or 2 learners with glasses. Repeating training on a fixed split cannot quantify uncertainty about performance on new learners.

\subsection{Assessment}
\label{sec:assessment}

\noindent\textbf{Linking Observations to Scoring Criteria.} A model can reproduce a human score while misreading part of a response or relying on an irrelevant cue. Evaluating automated assessment therefore requires tracing what the system extracts from a response, how it applies the rubric, and how well the rubric represents the knowledge or skill of interest. In \emph{student-produced visual artifacts}, credit can depend on how symbols, labels, and parts are arranged. Convolutional models learn to score student-drawn scientific models from human labels~\cite{zhai2022applying}. NERIF supplies GPT-4V with written rubrics and scored examples for the same type of task~\cite{lee2026nerif}. For three-dimensional CAD models, geometric methods can compare features directly~\cite{yoon2025caduboost}.

For \emph{embodied and procedural action signals}, a system may estimate overall action quality~\cite{parmar2019what,tang2020uncertainty} or locate an execution error~\cite{peddi2024captaincook4d}. RICA$^2$ encodes a rubric in a graph and uses stochastic representations of action steps to model scoring uncertainty~\cite{majeedi2024rica2}. Narrative annotations also allow models to describe how a performance meets or falls short of the criterion. Zhang \etal{}~\cite{zhang2024narrative} annotated diving and gymnastics videos from MTL-AQA~\cite{parmar2019what} and FineGym~\cite{shao2020finegym} with descriptions of performance quality. ProfVLM~\cite{bianchi2025profvlm} learns from expert commentary on Ego-Exo4D~\cite{grauman2024egoexo4d} and combines first- and third-person views to estimate proficiency and generate feedback.

Of the 45 studies assessing embodied and procedural skills, 25 are classified as enabling technical resources (Section~\ref{sec:research_landscape}). Researchers can use the annotations by Zhang \etal{}~\cite{zhang2024narrative} and the expert commentary used by ProfVLM~\cite{bianchi2025profvlm} as references for evaluating descriptions of performance. To determine whether learners can act on a description, researchers could examine whether they correct the specific error it identifies on a subsequent attempt.

\noindent\textbf{Intermediate Representations and Final Scores.} SketchMind varies both graph guidance and the division of scoring among agents~\cite{latif2025sketchmind}. Across six items, adding a sketch reasoning graph increased GPT-4.1's mean accuracy against expert proficiency labels by 19.9 percentage points with one agent and 12.8 with multiple agents (Table~\ref{tab:within_study}). The smaller gain with multiple agents cautions against assuming additive effects. The study did not independently assess which features of the drawing the graph preserved, leaving open whether the gain reflects better representation or more consistent use of the rubric.

EDU-CIRCUIT-HW tested the fidelity of an intermediate representation directly by evaluating transcriptions~\cite{sun2026educircuithw}. Across six recognizers feeding a fixed GPT-5.1 grader, an estimated 37.62--85.43\% of handwritten circuit solutions contained at least one transcription error relative to expert corrections. Agreement with experts on whether the student made \emph{any} mistake ranged from 75.05\% to 87.91\%. Requiring the same error types and point deductions reduced agreement to 56.92--74.27\%. Even with expert transcriptions, the corresponding rates were 89.47\% and 74.46\%. A correct binary decision can conceal a misreading of the work or a disagreement over partial credit.

The metric used to select a recognizer can even reverse the ranking of two pipelines. Gold and Zesch~\cite{gold2020exploring} held answer content and scorer fixed. With manually corrected segmentation and an edit-distance threshold of 2, a general dictionary yielded higher transcription similarity than a 20-word task-specific dictionary (BLEU of 37 versus 24), yet lower scoring agreement (QWK of 0.40 versus 0.53). A task-specific recognition test could check whether each pipeline preserves the terms that carry credit.

\noindent\textbf{Sensitivity to Construct-Irrelevant Features.} Whether a feature should influence a score depends on the intended construct. Label placement may matter for diagram legibility even when it leaves the scientific claim unchanged. Scoring errors in scientific drawings varied with labeling, size, position, and visual expression~\cite{zhai2022applying}. In mathematics, 3,712 of 150,477 responses contained images~\cite{baral2023autoscoring}. In regressions of absolute scoring error, the coefficient for image presence fell from 2.418 for text alone to 0.472 with image embeddings and 0.560 with optical character recognition (OCR). Both coefficients remained positive. For mixed responses, the authors report discarding accompanying text in both image-processing methods. Losing a student's written explanation could contribute to the residual error.

Whereas these observational comparisons leave several explanations open, a controlled perturbation can test sensitivity to a specific cue. Sun~\cite{sun2026basketball} reversed the make-or-miss input to a basketball technique scorer while holding other signals fixed. Scores changed by 0.63 points on average and at most 1.88 out of 100. The scorer showed little sensitivity to the explicit cue, although the ball trajectory could still reveal shot success.

\noindent\textbf{Differences Across Responses and Performers.} On DrawEduMath, all 11 VLMs described erroneous student work less accurately than correct work after controlling for the problem~\cite{lucy2026aftermath}. The gap persisted for the 4 models tested on 336 digitally redrawn images. A separate analysis of 4 models examined content-description questions shared across responses to the same problem, with at least 2 error-free images available for each question. Of the incorrect model answers examined on erroneous work, 29--35\% matched the majority reference answer for correct work. This pattern is consistent with substituting an expected solution for the observed one, although the mechanism remains unresolved. These results concern perception and do not by themselves establish an effect on scoring. For tutoring, the risk is that the description erases precisely the mistake a hint should address.

In surgical assessment across three hospitals, the proportions of predicted low- and high-skill performances that experts disputed varied across subgroups, revealing disparities in skill underestimation and overestimation~\cite{kiyasseh2023human}. At St.~Antonius Hospital, experts confirmed approximately 80\% of low-skill predictions for needle handling when prostate volume was at most 49~mL and 93\% when it exceeded 49~mL. Since these proportions are conditional on the predicted level, they may also reflect differences in skill prevalence between subgroups. Known-groups comparisons ask a different question (Section~\ref{sec:coding}). Attending surgeons completed a suturing task faster, with shorter paths and fewer movements, than medical students~\cite{goldbraikh2022video}. Separating experience groups leaves open whether the measures detect improvement within a trainee.

\noindent\textbf{Agreement and Coverage.} For teaching practice, SENSE combines visual observations, speech, transcripts, platform logs, and outcome information~\cite{cheng2026sense}. Across 48 college English lessons, its scores correlated with the mean of five expert ratings at $r=0.89$, versus $0.71$ for a rule-based baseline. A constant scoring bias would leave the correlation unchanged. The comparison also leaves the contribution of vision unresolved. A claim about instructional effectiveness would require an independent measure of the intended learning outcome and a design that supports attributing changes in that outcome to instruction.

When graders defer uncertain decisions, interpreting agreement also requires knowing which cases qualify for automatic scoring. In mathematics and computing, unanimous judgments covered 2,195 of 3,346 rubric decisions (65.6\%) and agreed with the instructor in 91.9\% of accepted cases~\cite{rukkanchanunt2026grading}. Only 60.9\% of responses qualified on every criterion. For a proof-oriented outcome, coverage reached 82.3\%, with 83.1\% agreement on accepted decisions. Calculus grading shows a related trade-off between association in total scores and coverage of individual decisions. Before filtering, the regression comparing total calculus exam scores assigned by AI and teaching assistants yielded $R^2\approx 0.85$~\cite{kortemeyer2025artificial}. The mean AI total nonetheless exceeded the teaching assistants' mean (7.89 versus 7.35 points), a difference that $R^2$ does not reflect. Stricter partial-credit and risk thresholds yielded $R^2\approx 0.95$ at roughly 30\% automatic coverage of student--item decisions. The remaining 70\% would require human review. Estimating workload and error under this policy requires reporting which criteria and learner groups reach human graders and how reliably they resolve deferred cases.

\subsection{Feedback and Interaction}
\label{sec:feedback}

\noindent\textbf{Choosing Instructional Support.} Once a tutor detects an error or a lapse in attention, the learning goal guides whether and when to intervene, what to address, and which step to leave for the learner. The input must therefore retain where and when the difficulty occurred, and any generated visual content must depict the intended correction. AIFit translates movement deviations into localized corrections~\cite{fieraru2021aifit}, while gaze-based tutoring uses learner-state estimates to time interventions~\cite{hutt2021breaking}. ExpertAF uses video and pose to generate comments, retrieve demonstrations, and synthesize corrective pose sequences~\cite{ashutosh2025expertaf}. A visually similar demonstration could reproduce the same error. Retrieval quality therefore depends in part on whether the example shows how to correct the movement.

In surgical training, Nasriddinov \etal~\cite{nasriddinov2025generating} replaced video with predicted instrument, action, and tissue triplets in the context supplied to GPT-4o. A language-model judge rated mean fidelity to recorded trainer comments at 2.17 out of 5 with video and 2.33 with triplets. The two configurations were evaluated on different samples (reported as 1,405 and 1,364 examples). Confidence filtering yielded 2.44. The main text reports 307 retained examples, whereas Appendix~G.2 reports 228, leaving the effective sample size uncertain. Comparing the configurations on matched cases would separate the contribution of the representation from selection effects. In a separate check on a stratified sample of 30 examples, the judge's QWK against the mean of two human ratings was 0.82 (95\% confidence interval 0.56--0.94). Even a judge that closely reproduces human fidelity ratings may penalize an equally helpful alternative to the recorded comment.

\noindent\textbf{Controlling the Amount of Help.} A complete solution can undermine practice when a student needs a hint. In MMTutorBench, 12 models received instructions and frames of partial solutions from instructional videos, without a student query~\cite{yang2025mmtutorbench}. A model-based judge assigned coherence scores of 0.68--0.97. Scores for solution scope control ranged from 0.12 to 0.44 for 11 models and reached 0.69 for Gemini~2.5 Pro. In simulated follow-ups, GPT-5's mean scores for identifying the key insight were 0.87 at turn 2 and 0.91 at turn 3, while those for scope control were 0.18 and 0.09, respectively. The means cover 168 cases at turn 2 and 82 at turn 3. A change in the mean can reflect which cases were included as well as changes within dialogues. To test whether a tutor gradually withdraws support as a learner gains proficiency, an evaluation would need to follow the same learner across attempts and track which steps the learner completes independently.

Expert judgments also vary with the instructional criterion. In ClassMind~\cite{qu2025classmind}, a teacher and an instructional coach rated suggestions for 10 classroom videos at 4.40 for pedagogical significance and 4.50 for feasibility out of 5, above both baselines. Two Indonesian teachers rated DeepSeek-Chat mathematics feedback at 3.88 for correctness and 4.00 for clarity. Personalization (2.96) and helpfulness (2.92) fell below the study's threshold of 3~\cite{aisyah2025handwriting}. Each panel had two raters, below our small-sample threshold of ten (Section~\ref{sec:coding}). These ratings address the instructional suitability of the feedback. A learner's revision can show whether the learner acted on a suggestion. A subsequent assessment aligned with the target skill provides evidence about learning outcomes (L). Attributing a gain to the feedback also requires a comparison designed to isolate its effect.

\noindent\textbf{Attributing Learning to Feedback.} Among mapped experiments whose procedures indicated unassisted assessment, only the study by Hutt \etal~\cite{hutt2021breaking} used a comparison designed to isolate the contribution of the visual function (Section~\ref{sec:evidence_landscape}). The researchers randomly assigned learners to gaze-triggered interventions, an active control using simulated probabilities, or no intervention. The active control tested whether adapting timing to the learner's gaze added value beyond receiving prompts. The immediate multiple-choice test showed no significant condition effect. At three weeks, condition interacted with prior knowledge on a cloze test ($p=0.009$). The interaction alone does not establish an advantage over the active control. Among learners with low prior knowledge, the reported benefit appeared only in sessions with exactly one gaze-triggered intervention. No intervention occurred in 155 of the 327 sessions in the gaze condition. The analysis excluded those sessions. Grouping sessions by exposure after randomization risks selection bias and cannot identify an optimal dose.

In squat coaching, app scores improved within the feedback group, with no significant group-by-session interaction. Whether feedback remained available during scoring was unclear~\cite{chae2023coaching}. Scoring on criteria independent of the app would test whether the changes extend beyond the features it rewards. In a randomized study of 156 basketball players, blinded coaches scored technique within 48 hours of the final training session and again after 14 days~\cite{sun2026basketball}. The multimodal feedback group scored 71.6 at the first test and 70.4 at the second, compared with 66.4 and 64.1, respectively, for standard coaching. At 14 days, the adjusted difference was 5.90 points (95\% confidence interval 2.17--9.63, $p=0.002$). The report gives no separate test of the between-group difference at the first assessment. The number of scheduled feedback episodes matched the number of training blocks in each condition, suggesting that scheduled feedback was confined to training. Feedback intervals were comparable, while numerical scores, component ratings, and tablet displays differed. The advantage applies to the complete coaching package. Mean final-exam scores for translation and dialogue also favored an interactive Australian Sign Language (Auslan) system over its control~\cite{sheng2026mobile}. That descriptive comparison leaves the recognizer's contribution unresolved.

Outside the five mapped contexts, RetAssist held the system fixed and compared vocabulary practice with and without generated images~\cite{chen2025retassist}. Across 24 learners, the system main effect pooled over immediate and one-week assessments was significant for fluency ($\eta^2=0.041$, $p<0.05$), with no significant effect on other expression measures or the vocabulary quiz. This comparison is designed to isolate the visual component, although the pooled result leaves the benefit at one week unresolved.

\subsection{Content Understanding and Generation}
\label{sec:content_understanding_generation}

\noindent\textbf{Information Available to the Model.} Answering a question about a diagram, producing an accurate diagram, and helping a learner understand the relation it depicts call for different evaluations. For instructional materials, the representation must link labels and regions to the relations they express. Understanding a lecture may require locating the part of a slide under discussion~\cite{xu2023semantic}, reasoning over a diagram~\cite{lu2021iconqa}, and combining facts into an explanation. On MathVista's original \texttt{testmini} evaluation, GPT-4 with two-shot chain-of-thought prompting achieved 29.2\% accuracy from the question alone and 33.2\% with an image caption and OCR text~\cite{lu2024mathvista}. GPT-4V achieved 49.9\% with the question and image. The first comparison measures the joint value of the caption and OCR text for a fixed model. The second changes both model and input, leaving the contribution of direct image access unresolved.

A correct answer may omit the relation that explains a crucial step. EduVidQA uses an LLM to estimate precision and recall over factual units in answers to lecture-video questions~\cite{ray2025eduvidqa}. Precision measures how much of the answer the reference supports, while recall measures how much of the reference the answer covers. These measures distinguish an incomplete explanation from one that introduces unsupported claims, even when both reach the same conclusion.

\noindent\textbf{Control of Generated Content.} Across 400 K--12 diagram prompts, code-based rendering recovered 95.6--97.2\% of required labels by exact matching in OCR output~\cite{kukreja2026cage}. Image generators recovered fewer labels yet scored higher on visual appeal (3.8--4.2 versus 2.0--2.1 out of 5 from six annotators on 200 diagrams). CAGE masks text in a programmatically rendered diagram during diffusion and then renders the labels again. It achieved 92.4\% label matching and 3.9 for appeal. A diagram can satisfy both criteria while an arrow points to the wrong structure. If the goal is to teach a structural relation, the evaluation should check both where each label points and whether the diagram depicts the relation correctly.
Visual refinement can leave a conceptual error uncorrected. In a CAGE example labeled as an illustration of Newton's third law~\cite[Fig.~3(a)]{kukreja2026cage}, the legends in both versions label the book's weight as the action and the normal force exerted by the table as the reaction (Figure~\ref{fig:gap_cases}(d)). These forces both act on the book, so they cannot form a third-law pair. A third-law pair consists of the upward push of the table on the book and the downward push of the book on the table.

TeachMaster~\cite{wang2026teachmaster} and Code2Video~\cite{chen2025code2video} render instructional videos from generated code. Code2Video's TeachQuiz tests whether a VLM can recover information from a video. Assessing whether learners follow the same derivation requires testing which steps they can explain or reproduce after viewing. For video production, LASEV uses multiple agents to generate, critique, and revise videos~\cite{yan2026beyond}. Experts rated 96\% of 510 mathematics videos and 96\% of 493 Chinese language arts videos as usable. The proportions receiving the highest rating were 58\% and 4\%, respectively. In mathematics, problems ranged from minor presentation flaws to errors in reading or solving the problem. The common usability threshold thus obscures differences in the revisions a teacher may need to make.

Accessibility also depends on who judges the material and for what task. Of the selected TactileNet graphics, 92.86\% met tactile design guidelines and 28.57\% required major edits~\cite{khan2025tactilenet}. Sightation examined the usefulness of diagram descriptions for summaries, multiple-choice questions, and open-ended questions~\cite{kang2025sightation}. Sighted educators and educators who were blind or had low vision favored different model configurations. Even on a shared criterion, diversity, the groups ranked two sets of descriptions in opposite orders. Their other criteria and their access to the diagrams differed, limiting what the reversal reveals about the role of visual status.

\noindent\textbf{Learning From Generated Materials.} A comparison of videos featuring AI-generated or human instructors found no significant difference in adjusted post-test scores ($p=0.426$)~\cite{arkun2024video}. In a counterbalanced study with 12 participants, mean quiz gains were 48.33 points with an interactive generative lecture system and 50.83 with a player offering preset quizzes ($p=0.78$)~\cite{jo2025generative}. Neither study established equivalence. Human editing complicates attribution in both interactive lectures and animations. The lecture system relied on manual correction of errors. In a counterbalanced study with 100 undergraduates, Joshi \etal~\cite{joshi2026llm2manim} reported larger immediate gains with narrated animations than with slides (13.91 versus 9.58 points, $p<0.001$). Humans reviewed and edited the animations, and access to materials during testing was unclear. The comparison concerns the formats as delivered. Isolating the contribution of automation would require varying the production method within a common format. A test of independent transfer would ask learners to apply the illustrated principle to a new problem without hints that supply the target step.

\subsection{Cross-Functional Synthesis}
\label{sec:cross_functional_synthesis}

\begin{figure}[t]
    \centering
    \includegraphics[width=\textwidth]{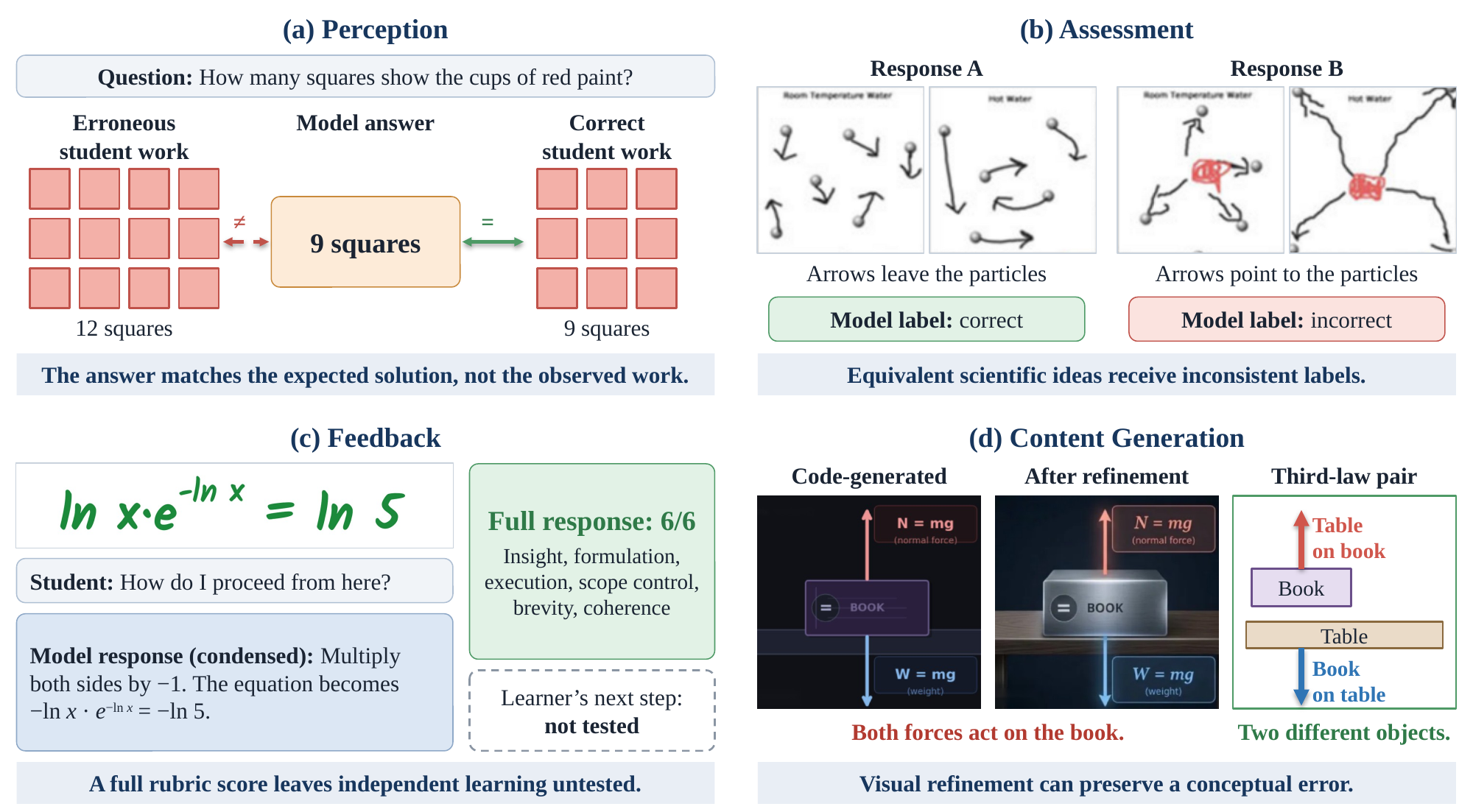}
    \caption{\textbf{Illustrative Cases of the Capability--Validity Gap.}
    (a)~A model reports 9 squares for a response containing 12. Its answer matches the reference answer for correct work on the same problem~\cite[Fig.~6]{lucy2026aftermath}. The squares are schematic.
    (b)~Two drawings judged to express the same scientific idea receive different model labels. The mislabeled drawing includes inverted arrows~\cite[Table~6]{zhai2022applying}. We retained the room-temperature and hot-water panels and omitted the cold-water panels.
    (c)~A model judge gives the full Gemini~2.5 Pro response all six rubric points for the next algebraic step~\cite[Figs.~7 and~8]{yang2025mmtutorbench}. The score gives no direct evidence of subsequent independent performance. We redrew the handwriting and condensed the response.
    (d)~The original legends, omitted from these crops, label the book's weight as the action and the normal force as the reaction, although both forces act on the book~\cite[Fig.~3(a)]{kukreja2026cage}. The interpretation and the drawing of a third-law pair are ours.
    Panels (a)--(c) are adapted under \href{https://creativecommons.org/licenses/by/4.0/}{CC BY 4.0}. The cropped CAGE diagrams in (d), with adjacent text removed, are adapted under \href{https://creativecommons.org/licenses/by-sa/4.0/}{CC BY-SA 4.0}. The cases do not indicate how often these problems occur.}
    \label{fig:gap_cases}
\end{figure}

When an MFM describes, scores, and comments on the same work, an early error can be difficult to locate. A plausible hint may follow logically from a description that has already replaced the student's error with the expected solution. Agreement among the three outputs offers no safeguard when they share the same misreading, and evaluating the hint alone cannot reveal where the error first occurred. Figure~\ref{fig:gap_cases} shows related cases. A system can misreport student work, label equivalent ideas inconsistently, or preserve a conceptual error. A response can also meet every rubric criterion while its effect on learning remains untested. Across the functions reviewed above, three requirements recur: fidelity to what was observed, reasoning sensitive to the educational criterion, and control of what the output supplies.

\noindent\textbf{Fidelity to Observations at the Intended Granularity.} The distinctions a representation must preserve depend on both the visual information and the intended judgment. Behavioral signals must be linked to individual learners and events. Records of procedural action must retain the order and execution of steps, and representations of student work must retain the particular step at which the reasoning diverged. The unit of evaluation should match these distinctions. TeachObs~\cite{jeong2026teachobs} shows that adding a frame can recover more reference codes while increasing false positives. On DrawEduMath~\cite{baral2025drawedumath}, Lucy \etal{}~\cite{lucy2026aftermath} found that inaccurate descriptions of erroneous work sometimes matched reference answers for correct work. Comparing a description with the work itself can reveal whether an error was already present in the observation or arose later when the system applied the criterion. When the description is an explicit intermediate output, correcting only the misread detail and repeating the later steps would test whether the error affects the score or hint.

\noindent\textbf{Reasoning Sensitive to the Educational Criterion.} Gold and Zesch~\cite{gold2020exploring} showed that a dictionary yielding higher transcription similarity could produce lower scoring agreement. In basketball assessment, a technique score should be relatively insensitive to shot success when the rubric concerns movement quality~\cite{sun2026basketball}. Once the intended skill and scoring criterion are explicit, these examples suggest complementary tests. One varies how a student expresses the same reasoning and checks whether the score remains stable. The other holds the presentation fixed and changes a step that the rubric rewards. A grader that always returns the same score could pass the first test and fail the second. The educational significance of a visual difference depends on the criterion being assessed. Zhai \etal~\cite{zhai2022applying} judged the two representations in Figure~\ref{fig:gap_cases}(b) to express the same idea despite their different arrow directions. In a food chain, reversing an arrow that denotes energy flow changes the scientific claim (Section~\ref{sec:research_agenda}).

\noindent\textbf{Control of Instructional Outputs.} The value of completeness depends on the intended use. The step that makes a worked example intelligible may give away the solution in a hint. MMTutorBench~\cite{yang2025mmtutorbench} illustrates how a hint can identify the key insight yet reveal more of the solution than the task permits. An evaluation can vary the instructional purpose while keeping the learner's work fixed, then check what information the system supplies or withholds. Expert judgments address whether that choice fits the task. A separate test can assess whether learners can subsequently perform the target step without a hint.

Several within-study comparisons show what better-matched visual input can contribute. Adding a frame to classroom transcripts raised mean macro-F1 from 0.256 to 0.435~\cite{jeong2026teachobs}. Adding a graph of the reasoning in a sketch raised scoring accuracy by 19.9 percentage points in a single-agent setting~\cite{latif2025sketchmind}. Adding behavioral features from the lesson interval that covered the tested content roughly halved prediction error on the corresponding items relative to a baseline without those features~\cite{yu2026semanticwindows}. These comparisons suggest that the value of a visual representation depends in part on whether it preserves distinctions relevant to the educational judgment. Matched comparisons can test this hypothesis across model families.

The comparison design determines which part of the capability--validity gap remains open. An apparent improvement can reflect a change in what the model sees, which cases it handles, or what learners receive. TeachObs~\cite{jeong2026teachobs} varies access to visual information on a fixed set of scenes. Confidence filtering in surgical feedback changes the cases evaluated~\cite{nasriddinov2025generating}. RetAssist~\cite{chen2025retassist} varies the instructional materials learners receive. Table~\ref{tab:cv_diagnostics} proposes comparisons to distinguish competing explanations and lists what to report for each test.

\begin{table}[t]
    \centering
    \caption{\textbf{Proposed Diagnostic Tests for Educational Vision Systems.}
    Each comparison tests a possible explanation for an educational risk.
    A difference in performance alone does not establish its cause.}
    \label{tab:cv_diagnostics}

    \begingroup
    \small
    \setlength{\tabcolsep}{3.6pt}
    \renewcommand{\arraystretch}{1.13}
    \renewcommand{\tabularxcolumn}[1]{m{#1}}

    \definecolor{CVDiagBand}{HTML}{E7EDF2}
    \definecolor{CVDiagLine}{gray}{0.85}
    \setlength{\arrayrulewidth}{0.25pt}

    \newcommand{\CVDiagHead}[1]{%
        \centering\arraybackslash\textbf{#1}%
    }
    \newcommand{\CVDiagGroup}[1]{%
        \rowcolor{CVDiagBand}[0pt][0pt]%
        \multicolumn{4}{@{}l@{}}{%
            \hspace{\tabcolsep}\textbf{\textit{#1}}%
        }\\%
    }
    \newcommand{\CVDiagRule}{%
        \arrayrulecolor{CVDiagLine}\hline
        \arrayrulecolor{black}%
    }

    \begin{tabularx}{\linewidth}{
        @{}
        >{\raggedright\arraybackslash}m{0.162\linewidth}
        >{\raggedright\arraybackslash}m{0.210\linewidth}
        >{\raggedright\arraybackslash}X
        >{\raggedright\arraybackslash}m{0.246\linewidth}
        @{}
    }
        \toprule
        \CVDiagHead{Possible Limitation} &
        \CVDiagHead{Educational Risk} &
        \CVDiagHead{Proposed Comparison} &
        \CVDiagHead{What to Report} \\
        \midrule

        \CVDiagGroup{Observation and Representation}
        Architecture and adaptation vary~together &
        A school may select a detector without knowing whether its advantage comes from architecture or task-specific~adaptation. &
        For each backbone, start from the same checkpoint. Compare head-only training with full fine-tuning on matched data. Fix the head design, frame budget, and test~lessons. &
        Paired changes in F1 by activity and backbone, class counts, and training~budgets. \\
        \CVDiagRule

        An expected answer may influence the~description &
        A tutor may overlook the very error a learner needs to~address. &
        Pair two responses to the same problem that differ only in one critical mark. Ask the model to describe each response before scoring~it. &
        Errors preserved on incorrect work and errors invented on correct work, with separate~denominators. \\
        \CVDiagRule

        A visual relation may be lost in transcription &
        A student may lose credit for a step the grader never~sees. &
        Grade the same responses twice with a fixed rubric and grader. On the second pass, have an expert correct only transcription errors. &
        Score changes on corrected cases, residual grading errors, and the fraction of cases~corrected. \\

        \midrule

        \CVDiagGroup{Assessment and Review}
        Scores may follow an irrelevant cue &
        Equivalent reasoning may receive different marks. &
        Vary arrow direction and label spacing separately in a diagram. Have educators specify how each edit should affect scientific accuracy and~legibility. &
        Score changes when a change is warranted and score instability when the score should stay fixed. \\
        \CVDiagRule

        Filtering changes the cases scored &
        Higher agreement may conceal more manual review and longer waits. &
        Apply alternative referral rules to the same submissions at a fixed review budget. Include referred cases when comparing final~decisions. &
        Coverage by item and submission, final error rates, review time, and delays by learner group. \\

        \midrule

        \CVDiagGroup{Feedback and Learning}
        A hint may reveal the target step &
        Learners may finish a task without learning to perform the step independently. &
        For the same error, randomize whether a hint supplies the missing step or asks the learner to infer it. Give both groups a new task without~hints. &
        Information disclosed, assisted completion, and unaided performance on the new~task. \\
        \CVDiagRule

        Prompt timing and frequency may vary~together &
        Extra help may be mistaken for a benefit of timing prompts from visual cues. &
        Randomize learners to prompts timed from their own visual cues or from a matched peer's schedule. Hold content and planned frequency~fixed. &
        Prompts planned and delivered, missed opportunities, and unaided retention by assignment. \\
        \CVDiagRule

        Feedback may change the predicted~outcome &
        An error prevented by a hint may be counted as a false~alarm. &
        Where withholding help is appropriate, randomize a hint or no hint at eligible moments. Check predictions of unaided error in the no-hint group. &
        Calibration without hints and the difference in error rates by assignment, with repeated observations grouped by~learner. \\
        \bottomrule
    \end{tabularx}

    \par\smallskip
    \begin{minipage}{\linewidth}
        \footnotesize\raggedright
        \textbf{For every comparison,} specify the intended decision,
        the unit of analysis, the cases in each condition, the factors held
        fixed, and any remaining differences. Report uncertainty at the
        level of the independent sampling or assignment unit.
    \end{minipage}
    \endgroup
\end{table}

Even when one study evaluates both a visual component and a learning outcome, the two comparisons may address different claims. Reversing the shot outcome tests the basketball scorer's sensitivity to that cue~\cite{sun2026basketball}. Randomizing players tests the coaching package's effect on retention. Identifying the cue's contribution to retention would require comparing otherwise identical coaching systems with and without that input and verifying that the input changes the feedback players receive. Section~\ref{sec:cross_domain_synthesis} examines how the available data, consequences of error, and validity evidence constrain such claims across educational contexts.

%% file: sec/05_floor.tex
\providecommand{\CVFiveCount}[1]{\csname CVFiveCount:#1\endcsname}
\expandafter\def\csname CVFiveCount:v-classroom-P\endcsname{2}
\expandafter\def\csname CVFiveCount:v-classroom-I\endcsname{8}
\expandafter\def\csname CVFiveCount:v-classroom-A\endcsname{0}
\expandafter\def\csname CVFiveCount:v-classroom-F\endcsname{1}
\expandafter\def\csname CVFiveCount:v-classroom-CU\endcsname{0}
\expandafter\def\csname CVFiveCount:v-classroom-CG\endcsname{0}
\expandafter\def\csname CVFiveCount:v-classroom-total\endcsname{11}
\expandafter\def\csname CVFiveCount:v-student-P\endcsname{2}
\expandafter\def\csname CVFiveCount:v-student-I\endcsname{0}
\expandafter\def\csname CVFiveCount:v-student-A\endcsname{6}
\expandafter\def\csname CVFiveCount:v-student-F\endcsname{2}
\expandafter\def\csname CVFiveCount:v-student-CU\endcsname{0}
\expandafter\def\csname CVFiveCount:v-student-CG\endcsname{1}
\expandafter\def\csname CVFiveCount:v-student-total\endcsname{11}
\expandafter\def\csname CVFiveCount:v-skills-P\endcsname{1}
\expandafter\def\csname CVFiveCount:v-skills-I\endcsname{0}
\expandafter\def\csname CVFiveCount:v-skills-A\endcsname{3}
\expandafter\def\csname CVFiveCount:v-skills-F\endcsname{1}
\expandafter\def\csname CVFiveCount:v-skills-CU\endcsname{0}
\expandafter\def\csname CVFiveCount:v-skills-CG\endcsname{0}
\expandafter\def\csname CVFiveCount:v-skills-total\endcsname{5}
\expandafter\def\csname CVFiveCount:v-access-P\endcsname{1}
\expandafter\def\csname CVFiveCount:v-access-I\endcsname{0}
\expandafter\def\csname CVFiveCount:v-access-A\endcsname{1}
\expandafter\def\csname CVFiveCount:v-access-F\endcsname{0}
\expandafter\def\csname CVFiveCount:v-access-CU\endcsname{0}
\expandafter\def\csname CVFiveCount:v-access-CG\endcsname{3}
\expandafter\def\csname CVFiveCount:v-access-total\endcsname{5}
\expandafter\def\csname CVFiveCount:v-content-P\endcsname{0}
\expandafter\def\csname CVFiveCount:v-content-I\endcsname{0}
\expandafter\def\csname CVFiveCount:v-content-A\endcsname{0}
\expandafter\def\csname CVFiveCount:v-content-F\endcsname{0}
\expandafter\def\csname CVFiveCount:v-content-CU\endcsname{0}
\expandafter\def\csname CVFiveCount:v-content-CG\endcsname{2}
\expandafter\def\csname CVFiveCount:v-content-total\endcsname{2}
\expandafter\def\csname CVFiveCount:v-total-P\endcsname{6}
\expandafter\def\csname CVFiveCount:v-total-I\endcsname{8}
\expandafter\def\csname CVFiveCount:v-total-A\endcsname{10}
\expandafter\def\csname CVFiveCount:v-total-F\endcsname{4}
\expandafter\def\csname CVFiveCount:v-total-CU\endcsname{0}
\expandafter\def\csname CVFiveCount:v-total-CG\endcsname{6}
\expandafter\def\csname CVFiveCount:v-total-total\endcsname{34}
\expandafter\def\csname CVFiveCount:vk-classroom-P\endcsname{0}
\expandafter\def\csname CVFiveCount:vk-classroom-I\endcsname{4}
\expandafter\def\csname CVFiveCount:vk-classroom-A\endcsname{0}
\expandafter\def\csname CVFiveCount:vk-classroom-F\endcsname{0}
\expandafter\def\csname CVFiveCount:vk-classroom-CU\endcsname{0}
\expandafter\def\csname CVFiveCount:vk-classroom-CG\endcsname{0}
\expandafter\def\csname CVFiveCount:vk-classroom-total\endcsname{4}
\expandafter\def\csname CVFiveCount:vk-student-P\endcsname{2}
\expandafter\def\csname CVFiveCount:vk-student-I\endcsname{0}
\expandafter\def\csname CVFiveCount:vk-student-A\endcsname{5}
\expandafter\def\csname CVFiveCount:vk-student-F\endcsname{2}
\expandafter\def\csname CVFiveCount:vk-student-CU\endcsname{0}
\expandafter\def\csname CVFiveCount:vk-student-CG\endcsname{1}
\expandafter\def\csname CVFiveCount:vk-student-total\endcsname{10}
\expandafter\def\csname CVFiveCount:vk-skills-P\endcsname{1}
\expandafter\def\csname CVFiveCount:vk-skills-I\endcsname{0}
\expandafter\def\csname CVFiveCount:vk-skills-A\endcsname{1}
\expandafter\def\csname CVFiveCount:vk-skills-F\endcsname{0}
\expandafter\def\csname CVFiveCount:vk-skills-CU\endcsname{0}
\expandafter\def\csname CVFiveCount:vk-skills-CG\endcsname{0}
\expandafter\def\csname CVFiveCount:vk-skills-total\endcsname{2}
\expandafter\def\csname CVFiveCount:vk-access-P\endcsname{1}
\expandafter\def\csname CVFiveCount:vk-access-I\endcsname{0}
\expandafter\def\csname CVFiveCount:vk-access-A\endcsname{1}
\expandafter\def\csname CVFiveCount:vk-access-F\endcsname{0}
\expandafter\def\csname CVFiveCount:vk-access-CU\endcsname{0}
\expandafter\def\csname CVFiveCount:vk-access-CG\endcsname{3}
\expandafter\def\csname CVFiveCount:vk-access-total\endcsname{5}
\expandafter\def\csname CVFiveCount:vk-content-P\endcsname{0}
\expandafter\def\csname CVFiveCount:vk-content-I\endcsname{0}
\expandafter\def\csname CVFiveCount:vk-content-A\endcsname{0}
\expandafter\def\csname CVFiveCount:vk-content-F\endcsname{0}
\expandafter\def\csname CVFiveCount:vk-content-CU\endcsname{0}
\expandafter\def\csname CVFiveCount:vk-content-CG\endcsname{0}
\expandafter\def\csname CVFiveCount:vk-content-total\endcsname{0}
\expandafter\def\csname CVFiveCount:vk-total-P\endcsname{4}
\expandafter\def\csname CVFiveCount:vk-total-I\endcsname{4}
\expandafter\def\csname CVFiveCount:vk-total-A\endcsname{7}
\expandafter\def\csname CVFiveCount:vk-total-F\endcsname{2}
\expandafter\def\csname CVFiveCount:vk-total-CU\endcsname{0}
\expandafter\def\csname CVFiveCount:vk-total-CG\endcsname{4}
\expandafter\def\csname CVFiveCount:vk-total-total\endcsname{21}
\expandafter\def\csname CVFiveCount:lp-classroom-P\endcsname{0}
\expandafter\def\csname CVFiveCount:lp-classroom-I\endcsname{0}
\expandafter\def\csname CVFiveCount:lp-classroom-A\endcsname{0}
\expandafter\def\csname CVFiveCount:lp-classroom-F\endcsname{2}
\expandafter\def\csname CVFiveCount:lp-classroom-CU\endcsname{0}
\expandafter\def\csname CVFiveCount:lp-classroom-CG\endcsname{0}
\expandafter\def\csname CVFiveCount:lp-classroom-total\endcsname{2}
\expandafter\def\csname CVFiveCount:lp-student-P\endcsname{0}
\expandafter\def\csname CVFiveCount:lp-student-I\endcsname{0}
\expandafter\def\csname CVFiveCount:lp-student-A\endcsname{0}
\expandafter\def\csname CVFiveCount:lp-student-F\endcsname{0}
\expandafter\def\csname CVFiveCount:lp-student-CU\endcsname{0}
\expandafter\def\csname CVFiveCount:lp-student-CG\endcsname{0}
\expandafter\def\csname CVFiveCount:lp-student-total\endcsname{0}
\expandafter\def\csname CVFiveCount:lp-skills-P\endcsname{0}
\expandafter\def\csname CVFiveCount:lp-skills-I\endcsname{0}
\expandafter\def\csname CVFiveCount:lp-skills-A\endcsname{0}
\expandafter\def\csname CVFiveCount:lp-skills-F\endcsname{2}
\expandafter\def\csname CVFiveCount:lp-skills-CU\endcsname{0}
\expandafter\def\csname CVFiveCount:lp-skills-CG\endcsname{0}
\expandafter\def\csname CVFiveCount:lp-skills-total\endcsname{2}
\expandafter\def\csname CVFiveCount:lp-access-P\endcsname{0}
\expandafter\def\csname CVFiveCount:lp-access-I\endcsname{0}
\expandafter\def\csname CVFiveCount:lp-access-A\endcsname{0}
\expandafter\def\csname CVFiveCount:lp-access-F\endcsname{2}
\expandafter\def\csname CVFiveCount:lp-access-CU\endcsname{0}
\expandafter\def\csname CVFiveCount:lp-access-CG\endcsname{0}
\expandafter\def\csname CVFiveCount:lp-access-total\endcsname{2}
\expandafter\def\csname CVFiveCount:lp-content-P\endcsname{0}
\expandafter\def\csname CVFiveCount:lp-content-I\endcsname{0}
\expandafter\def\csname CVFiveCount:lp-content-A\endcsname{0}
\expandafter\def\csname CVFiveCount:lp-content-F\endcsname{0}
\expandafter\def\csname CVFiveCount:lp-content-CU\endcsname{0}
\expandafter\def\csname CVFiveCount:lp-content-CG\endcsname{0}
\expandafter\def\csname CVFiveCount:lp-content-total\endcsname{0}
\expandafter\def\csname CVFiveCount:lp-total-P\endcsname{0}
\expandafter\def\csname CVFiveCount:lp-total-I\endcsname{0}
\expandafter\def\csname CVFiveCount:lp-total-A\endcsname{0}
\expandafter\def\csname CVFiveCount:lp-total-F\endcsname{6}
\expandafter\def\csname CVFiveCount:lp-total-CU\endcsname{0}
\expandafter\def\csname CVFiveCount:lp-total-CG\endcsname{0}
\expandafter\def\csname CVFiveCount:lp-total-total\endcsname{6}
\expandafter\def\csname CVFiveCount:lu-classroom-P\endcsname{0}
\expandafter\def\csname CVFiveCount:lu-classroom-I\endcsname{0}
\expandafter\def\csname CVFiveCount:lu-classroom-A\endcsname{0}
\expandafter\def\csname CVFiveCount:lu-classroom-F\endcsname{0}
\expandafter\def\csname CVFiveCount:lu-classroom-CU\endcsname{0}
\expandafter\def\csname CVFiveCount:lu-classroom-CG\endcsname{0}
\expandafter\def\csname CVFiveCount:lu-classroom-total\endcsname{0}
\expandafter\def\csname CVFiveCount:lu-student-P\endcsname{0}
\expandafter\def\csname CVFiveCount:lu-student-I\endcsname{0}
\expandafter\def\csname CVFiveCount:lu-student-A\endcsname{0}
\expandafter\def\csname CVFiveCount:lu-student-F\endcsname{0}
\expandafter\def\csname CVFiveCount:lu-student-CU\endcsname{0}
\expandafter\def\csname CVFiveCount:lu-student-CG\endcsname{0}
\expandafter\def\csname CVFiveCount:lu-student-total\endcsname{0}
\expandafter\def\csname CVFiveCount:lu-skills-P\endcsname{0}
\expandafter\def\csname CVFiveCount:lu-skills-I\endcsname{0}
\expandafter\def\csname CVFiveCount:lu-skills-A\endcsname{0}
\expandafter\def\csname CVFiveCount:lu-skills-F\endcsname{3}
\expandafter\def\csname CVFiveCount:lu-skills-CU\endcsname{0}
\expandafter\def\csname CVFiveCount:lu-skills-CG\endcsname{0}
\expandafter\def\csname CVFiveCount:lu-skills-total\endcsname{3}
\expandafter\def\csname CVFiveCount:lu-access-P\endcsname{0}
\expandafter\def\csname CVFiveCount:lu-access-I\endcsname{0}
\expandafter\def\csname CVFiveCount:lu-access-A\endcsname{0}
\expandafter\def\csname CVFiveCount:lu-access-F\endcsname{1}
\expandafter\def\csname CVFiveCount:lu-access-CU\endcsname{0}
\expandafter\def\csname CVFiveCount:lu-access-CG\endcsname{0}
\expandafter\def\csname CVFiveCount:lu-access-total\endcsname{1}
\expandafter\def\csname CVFiveCount:lu-content-P\endcsname{0}
\expandafter\def\csname CVFiveCount:lu-content-I\endcsname{0}
\expandafter\def\csname CVFiveCount:lu-content-A\endcsname{0}
\expandafter\def\csname CVFiveCount:lu-content-F\endcsname{0}
\expandafter\def\csname CVFiveCount:lu-content-CU\endcsname{0}
\expandafter\def\csname CVFiveCount:lu-content-CG\endcsname{4}
\expandafter\def\csname CVFiveCount:lu-content-total\endcsname{4}
\expandafter\def\csname CVFiveCount:lu-total-P\endcsname{0}
\expandafter\def\csname CVFiveCount:lu-total-I\endcsname{0}
\expandafter\def\csname CVFiveCount:lu-total-A\endcsname{0}
\expandafter\def\csname CVFiveCount:lu-total-F\endcsname{4}
\expandafter\def\csname CVFiveCount:lu-total-CU\endcsname{0}
\expandafter\def\csname CVFiveCount:lu-total-CG\endcsname{4}
\expandafter\def\csname CVFiveCount:lu-total-total\endcsname{8}
\expandafter\def\csname CVFiveCount:vdir-supporting\endcsname{9}
\expandafter\def\csname CVFiveCount:basis-supporting-inf\endcsname{4}
\expandafter\def\csname CVFiveCount:basis-supporting-disp\endcsname{1}
\expandafter\def\csname CVFiveCount:basis-supporting-desc\endcsname{4}
\expandafter\def\csname CVFiveCount:basis-supporting-qual\endcsname{0}
\expandafter\def\csname CVFiveCount:scope-supporting-narrow\endcsname{6}
\expandafter\def\csname CVFiveCount:scope-supporting-non-narrow\endcsname{3}
\expandafter\def\csname CVFiveCount:vdir-mixed\endcsname{12}
\expandafter\def\csname CVFiveCount:basis-mixed-inf\endcsname{2}
\expandafter\def\csname CVFiveCount:basis-mixed-disp\endcsname{2}
\expandafter\def\csname CVFiveCount:basis-mixed-desc\endcsname{7}
\expandafter\def\csname CVFiveCount:basis-mixed-qual\endcsname{1}
\expandafter\def\csname CVFiveCount:scope-mixed-narrow\endcsname{7}
\expandafter\def\csname CVFiveCount:scope-mixed-non-narrow\endcsname{5}
\expandafter\def\csname CVFiveCount:vdir-challenging\endcsname{9}
\expandafter\def\csname CVFiveCount:basis-challenging-inf\endcsname{1}
\expandafter\def\csname CVFiveCount:basis-challenging-disp\endcsname{1}
\expandafter\def\csname CVFiveCount:basis-challenging-desc\endcsname{5}
\expandafter\def\csname CVFiveCount:basis-challenging-qual\endcsname{2}
\expandafter\def\csname CVFiveCount:scope-challenging-narrow\endcsname{2}
\expandafter\def\csname CVFiveCount:scope-challenging-non-narrow\endcsname{7}
\expandafter\def\csname CVFiveCount:vdir-inconclusive\endcsname{4}
\expandafter\def\csname CVFiveCount:basis-inconclusive-inf\endcsname{2}
\expandafter\def\csname CVFiveCount:basis-inconclusive-disp\endcsname{0}
\expandafter\def\csname CVFiveCount:basis-inconclusive-desc\endcsname{2}
\expandafter\def\csname CVFiveCount:basis-inconclusive-qual\endcsname{0}
\expandafter\def\csname CVFiveCount:scope-inconclusive-narrow\endcsname{0}
\expandafter\def\csname CVFiveCount:scope-inconclusive-non-narrow\endcsname{4}
\expandafter\def\csname CVFiveCount:vdir-total\endcsname{34}
\expandafter\def\csname CVFiveCount:basis-total-inf\endcsname{9}
\expandafter\def\csname CVFiveCount:basis-total-disp\endcsname{4}
\expandafter\def\csname CVFiveCount:basis-total-desc\endcsname{18}
\expandafter\def\csname CVFiveCount:basis-total-qual\endcsname{3}
\expandafter\def\csname CVFiveCount:scope-total-narrow\endcsname{15}
\expandafter\def\csname CVFiveCount:scope-total-non-narrow\endcsname{19}
\expandafter\def\csname CVFiveCount:l-explicit-n\endcsname{0}
\expandafter\def\csname CVFiveCount:l-explicit-supporting\endcsname{0}
\expandafter\def\csname CVFiveCount:l-explicit-mixed\endcsname{0}
\expandafter\def\csname CVFiveCount:l-explicit-challenging\endcsname{0}
\expandafter\def\csname CVFiveCount:l-explicit-inconclusive\endcsname{0}
\expandafter\def\csname CVFiveCount:l-primary-n\endcsname{6}
\expandafter\def\csname CVFiveCount:l-primary-isolated\endcsname{2}
\expandafter\def\csname CVFiveCount:l-primary-supporting\endcsname{3}
\expandafter\def\csname CVFiveCount:l-primary-mixed\endcsname{2}
\expandafter\def\csname CVFiveCount:l-primary-challenging\endcsname{0}
\expandafter\def\csname CVFiveCount:l-primary-inconclusive\endcsname{1}
\expandafter\def\csname CVFiveCount:l-inclusive-n\endcsname{14}
\expandafter\def\csname CVFiveCount:l-inclusive-supporting\endcsname{7}
\expandafter\def\csname CVFiveCount:l-inclusive-mixed\endcsname{2}
\expandafter\def\csname CVFiveCount:l-inclusive-challenging\endcsname{0}
\expandafter\def\csname CVFiveCount:l-inclusive-inconclusive\endcsname{5}
\expandafter\def\csname CVFiveCount:v-all\endcsname{42}
\expandafter\def\csname CVFiveCount:v-studies\endcsname{32}
\expandafter\def\csname CVFiveCount:l-all\endcsname{32}
\expandafter\def\csname CVFiveCount:l-map-candidates\endcsname{21}
\expandafter\def\csname CVFiveCount:l-other\endcsname{3}
\expandafter\def\csname CVFiveCount:l-no-comp\endcsname{3}
\expandafter\def\csname CVFiveCount:l-assisted\endcsname{1}
\expandafter\def\csname CVFiveCount:active-vl\endcsname{74}
\expandafter\def\csname CVFiveCount:v-out-reference\endcsname{4}
\expandafter\def\csname CVFiveCount:v-out-duplicate\endcsname{1}
\expandafter\def\csname CVFiveCount:v-out-context\endcsname{3}
\expandafter\def\csname CVFiveCount:v-out-total\endcsname{8}
\expandafter\def\csname CVFiveCount:v-out-reference-excluded\endcsname{1}
\expandafter\def\csname CVFiveCount:student-non-assessment\endcsname{5}
\expandafter\def\csname CVFiveCount:primary-system\endcsname{4}
\expandafter\def\csname CVFiveCount:family-task\endcsname{19}
\expandafter\def\csname CVFiveCount:family-mfm\endcsname{11}
\expandafter\def\csname CVFiveCount:family-vision\endcsname{1}
\expandafter\def\csname CVFiveCount:family-other\endcsname{3}
\expandafter\def\csname CVFiveCount:form-1\endcsname{7}
\expandafter\def\csname CVFiveCount:form-2\endcsname{10}
\expandafter\def\csname CVFiveCount:form-3\endcsname{6}
\expandafter\def\csname CVFiveCount:form-4\endcsname{10}
\expandafter\def\csname CVFiveCount:form-5\endcsname{1}
\expandafter\def\csname CVFiveCount:mfm-expert\endcsname{8}
\expandafter\def\csname CVFiveCount:mfm-supporting\endcsname{3}
\expandafter\def\csname CVFiveCount:independent-supporting\endcsname{3}
\expandafter\def\csname CVFiveCount:independent-task\endcsname{7}
\expandafter\def\csname CVFiveCount:threat-total\endcsname{16}
\expandafter\def\csname CVFiveCount:threat-mc\endcsname{14}
\expandafter\def\csname CVFiveCount:challenging-threat\endcsname{9}
\expandafter\def\csname CVFiveCount:nonthreat-total\endcsname{18}
\expandafter\def\csname CVFiveCount:nonthreat-mc\endcsname{7}
\expandafter\def\csname CVFiveCount:student-threat\endcsname{8}
\expandafter\def\csname CVFiveCount:classroom-threat\endcsname{3}
\expandafter\def\csname CVFiveCount:classroom-threat-mc\endcsname{3}

\expandafter\def\csname CVFiveCount:form-1-supporting\endcsname{3}
\expandafter\def\csname CVFiveCount:form-1-mixed\endcsname{1}
\expandafter\def\csname CVFiveCount:form-1-challenging\endcsname{0}
\expandafter\def\csname CVFiveCount:form-1-inconclusive\endcsname{3}
\expandafter\def\csname CVFiveCount:form-2-supporting\endcsname{0}
\expandafter\def\csname CVFiveCount:form-2-mixed\endcsname{3}
\expandafter\def\csname CVFiveCount:form-2-challenging\endcsname{6}
\expandafter\def\csname CVFiveCount:form-2-inconclusive\endcsname{1}
\expandafter\def\csname CVFiveCount:form-3-supporting\endcsname{1}
\expandafter\def\csname CVFiveCount:form-3-mixed\endcsname{2}
\expandafter\def\csname CVFiveCount:form-3-challenging\endcsname{3}
\expandafter\def\csname CVFiveCount:form-3-inconclusive\endcsname{0}
\expandafter\def\csname CVFiveCount:form-4-supporting\endcsname{4}
\expandafter\def\csname CVFiveCount:form-4-mixed\endcsname{6}
\expandafter\def\csname CVFiveCount:form-4-challenging\endcsname{0}
\expandafter\def\csname CVFiveCount:form-4-inconclusive\endcsname{0}
\expandafter\def\csname CVFiveCount:form-5-supporting\endcsname{1}
\expandafter\def\csname CVFiveCount:form-5-mixed\endcsname{0}
\expandafter\def\csname CVFiveCount:form-5-challenging\endcsname{0}
\expandafter\def\csname CVFiveCount:form-5-inconclusive\endcsname{0}
\expandafter\def\csname CVFiveCount:student-threat-mc\endcsname{7}
\expandafter\def\csname CVFiveCount:threat-strict-mc\endcsname{13}
\expandafter\def\csname CVFiveCount:threat-strict-total\endcsname{15}
\expandafter\def\csname CVFiveCount:independent-P\endcsname{2}
\expandafter\def\csname CVFiveCount:independent-I\endcsname{5}
\expandafter\def\csname CVFiveCount:v-function-shift\endcsname{9}
\expandafter\def\csname CVFiveCount:vl-overlap\endcsname{2}
\expandafter\def\csname CVFiveCount:presentation-sw\endcsname{4}
\expandafter\def\csname CVFiveCount:l-explicit-studies\endcsname{0}
\expandafter\def\csname CVFiveCount:l-explicit-immediate\endcsname{0}
\expandafter\def\csname CVFiveCount:l-explicit-delayed\endcsname{0}
\expandafter\def\csname CVFiveCount:l-explicit-transfer\endcsname{0}
\expandafter\def\csname CVFiveCount:l-primary-studies\endcsname{4}
\expandafter\def\csname CVFiveCount:l-primary-immediate\endcsname{4}
\expandafter\def\csname CVFiveCount:l-primary-delayed\endcsname{2}
\expandafter\def\csname CVFiveCount:l-primary-transfer\endcsname{0}
\expandafter\def\csname CVFiveCount:l-primary-sys-supporting\endcsname{3}
\expandafter\def\csname CVFiveCount:l-primary-sys-mixed\endcsname{1}
\expandafter\def\csname CVFiveCount:l-primary-sys-challenging\endcsname{0}
\expandafter\def\csname CVFiveCount:l-primary-sys-inconclusive\endcsname{0}
\expandafter\def\csname CVFiveCount:l-primary-sys-n\endcsname{4}
\expandafter\def\csname CVFiveCount:l-primary-sys-studies\endcsname{3}
\expandafter\def\csname CVFiveCount:l-primary-sys-immediate\endcsname{3}
\expandafter\def\csname CVFiveCount:l-primary-sys-delayed\endcsname{1}
\expandafter\def\csname CVFiveCount:l-primary-sys-transfer\endcsname{0}
\expandafter\def\csname CVFiveCount:l-primary-iso-supporting\endcsname{0}
\expandafter\def\csname CVFiveCount:l-primary-iso-mixed\endcsname{1}
\expandafter\def\csname CVFiveCount:l-primary-iso-challenging\endcsname{0}
\expandafter\def\csname CVFiveCount:l-primary-iso-inconclusive\endcsname{1}
\expandafter\def\csname CVFiveCount:l-primary-iso-n\endcsname{2}
\expandafter\def\csname CVFiveCount:l-primary-iso-studies\endcsname{1}
\expandafter\def\csname CVFiveCount:l-primary-iso-immediate\endcsname{1}
\expandafter\def\csname CVFiveCount:l-primary-iso-delayed\endcsname{1}
\expandafter\def\csname CVFiveCount:l-primary-iso-transfer\endcsname{0}
\expandafter\def\csname CVFiveCount:l-inclusive-studies\endcsname{12}
\expandafter\def\csname CVFiveCount:l-inclusive-immediate\endcsname{12}
\expandafter\def\csname CVFiveCount:l-inclusive-delayed\endcsname{2}
\expandafter\def\csname CVFiveCount:l-inclusive-transfer\endcsname{0}
\expandafter\def\csname CVFiveCount:l-inclusive-sys-supporting\endcsname{7}
\expandafter\def\csname CVFiveCount:l-inclusive-sys-mixed\endcsname{1}
\expandafter\def\csname CVFiveCount:l-inclusive-sys-challenging\endcsname{0}
\expandafter\def\csname CVFiveCount:l-inclusive-sys-inconclusive\endcsname{3}
\expandafter\def\csname CVFiveCount:l-inclusive-sys-n\endcsname{11}
\expandafter\def\csname CVFiveCount:l-inclusive-sys-studies\endcsname{10}
\expandafter\def\csname CVFiveCount:l-inclusive-sys-immediate\endcsname{10}
\expandafter\def\csname CVFiveCount:l-inclusive-sys-delayed\endcsname{1}
\expandafter\def\csname CVFiveCount:l-inclusive-sys-transfer\endcsname{0}
\expandafter\def\csname CVFiveCount:l-inclusive-iso-supporting\endcsname{0}
\expandafter\def\csname CVFiveCount:l-inclusive-iso-mixed\endcsname{1}
\expandafter\def\csname CVFiveCount:l-inclusive-iso-challenging\endcsname{0}
\expandafter\def\csname CVFiveCount:l-inclusive-iso-inconclusive\endcsname{2}
\expandafter\def\csname CVFiveCount:l-inclusive-iso-n\endcsname{3}
\expandafter\def\csname CVFiveCount:l-inclusive-iso-studies\endcsname{2}
\expandafter\def\csname CVFiveCount:l-inclusive-iso-immediate\endcsname{2}
\expandafter\def\csname CVFiveCount:l-inclusive-iso-delayed\endcsname{1}
\expandafter\def\csname CVFiveCount:l-inclusive-iso-transfer\endcsname{0}

\section{Cross-Domain Synthesis: Data, Governance, and Evidence}
\label{sec:cross_domain_synthesis}

In calculus grading, referring more decisions for manual review strengthened the association between automated and teaching-assistant total scores without changing the model~\cite{kortemeyer2025artificial}. The referral rule determines which answers enter the comparison and which students may wait longer for feedback. Across the functions in Section~\ref{sec:capability_validity}, the data constrain which educational claims researchers can test, and the decision process determines who bears the consequences of an error.

\subsection{Data Requirements for Educational Inference}
\label{sec:educational_data}

\noindent\textbf{What the Reference Label Measures.}
A model can reproduce a label even when the link between that label and the intended construct is uncertain~\cite{messick1995validity,kane2013validating,yu2026educationalmeasurement}. In EngageNet, Singh \etal~\cite{singh2023attention} assigned each video the most frequent engagement label across its 10-second clips. The proportion of learners who answered both questions about the video correctly was highest for \emph{highly engaged} videos, yet higher for \emph{barely engaged} than for \emph{engaged} videos. Even a monotonic relation at the video level would leave open whether a detector can locate a lapse in attention at the moment a tutor should intervene.

A reference can also capture only part of what matters for instruction. A teacher's hint illustrates one way to address an error, although a different hint may serve the same learning goal. Judging alternatives requires the original task, the learner's attempt, the guidance already given, and a criterion specifying which step the learner should complete independently.

\noindent\textbf{What Counts as a New Observation.}
DrawEduMath contains 2,030 images of student work on 188 problems and 11,661 teacher-written question--answer pairs~\cite{baral2025drawedumath}. Two language models decomposed teachers' descriptions into individual observations and recast them as 44,362 additional pairs. These pairs probe the same solutions and can inherit omissions in the descriptions. Retaining each question's source and the original image makes those omissions traceable. Splitting by question can expose a model to the same solution during training and testing. Holding out entire solutions tests generalization to unseen work, and holding out problems tests generalization to unseen problems.

Paired responses that differ in presentation or in one rewarded step can support the tests in Section~\ref{sec:cross_functional_synthesis}. Datasets should record which feature each pair changes and keep both responses in the same split, since they are not independent observations.

TeachObs divided 30 public lesson videos into 5,158 scenes of 15 seconds each and annotated them with 39 binary codes~\cite{jeong2026teachobs}. The test set comprised 1,312 scenes from 7 lessons. The middle frames for lesson S4 could not be supplied consistently to all 5 models. The comparison of transcripts alone with transcripts plus a frame therefore used 1,099 matched scenes from the other 6 lessons, controlling for scene selection while limiting the evidence about variation across lessons. Similarly, a held-out camera view in Ego-Exo4D or Assembly101 can show an execution visible from other cameras in training~\cite{grauman2024egoexo4d,sener2022assembly101}. Testing on new executions requires holding out all views of each execution.

Uncertainty estimates should account for dependence within learners, classrooms, or tasks. Reports should also count opportunities to observe each error. Few incorrect attempts in Greek Sign Language practice left little scope to detect false acceptance~\cite{papadimitriou2025greek}. Some disengagement test sets included only 1 or 2 learners with glasses~\cite{bodonhelyi2026safeguarding}. More frames from those learners cannot resolve uncertainty about new learners.

\noindent\textbf{Linking Observations to Outcomes.}
Selecting observations can change whose experience a result represents. Estimates of teachers' nonverbal immediacy correlated significantly with students' interest in mathematics, cognitive activation, perceived teacher enthusiasm, and observed socio-emotional support~\cite{petkovic2024nonverbal}. Restricting the analysis to 220 additional 30-second clips excluded teachers with too little footage. Only the correlations with interest ($r=0.45$) and cognitive activation ($r=0.32$) remained significant. Since both the clips and the teachers changed, the difference in significance alone cannot establish that the correlations changed.

In adaptive instruction, guidance can change the behavior observed next. Learners assigned to the same gaze-triggered tutoring condition received different numbers of interventions~\cite{hutt2021breaking}. Linking detector outputs to the timing and content of delivered prompts distinguishes assignment from exposure. Linking revisions to later attempts without the hint lets evaluators check whether learners can now complete the step it supplied.

\subsection{Consequences, Equity, and Governance}
\label{sec:governance}

\noindent\textbf{From Observation to Institutional Decision.}
In online proctoring, an event flag, a suspicion score, and a finding of misconduct require different evidence. Bergmans \etal~\cite{bergmans2021efficacy} assigned 6 students to cheat and 24 to take an examination honestly. The system combined webcam, audio, and computer activity. Under default settings, the system flagged individual events and placed no student in the highest suspicion category. Even after investigators tuned the settings with knowledge of the assignments, 3 of the 6 assigned to cheat fell outside the top fifth of suspicion scores.

When staff reviewed the footage without knowing the assignments, they suspected 1 of the 6 assigned to cheat and 1 of the 24 assigned to act honestly~\cite{bergmans2021efficacy}. The default score influenced how much footage staff inspected, and markers directed their attention. Testing the effect of markers in this process would require comparing reviews of the same cases with and without markers under a common review budget. An audit should link each trigger to the escalation rule, evidence inspected, decision, and outcome of any appeal.

\noindent\textbf{Equity in Observation, Judgment, and Review.}
Learners need comparable opportunities to demonstrate the skill being assessed. When a science task permits a written explanation or a labeled diagram, evaluators should check whether the system captures the relevant reasoning in each format and language the task permits. Differences can arise before scoring if the system obtains usable observations more often for some groups than for others. Yoder-Himes \etal~\cite{yoderhimes2022racial} reported face detection for 78\%, 87\%, and 92\% of examination time in the darker, medium, and lighter skin-tone groups, respectively. Mean counts across all flag types were 6.07, 1.91, and 1.19 per assessment. These measures document differences in detection and flagging that precede any human review. Estimating false-positive rates also requires independent evidence of which assessments contained no violation, while assessing disciplinary disparities requires the decisions made after review.

Kiyasseh \etal~\cite{kiyasseh2023human} also studied needle driving, a suturing activity distinct from the needle handling discussed in Section~\ref{sec:assessment}. For each prostate-volume group, they measured the proportion of low-skill predictions that experts confirmed. Training with human visual explanations raised the lowest proportion by 19\% at the University of Southern California and by 1\% at St.~Antonius Hospital. A higher minimum alone does not establish that the gap between groups narrowed.

Automated coverage in grading depends on the unit of review. In calculus grading, coverage was reported for individual student--item decisions (Table~\ref{tab:within_study})~\cite{kortemeyer2025artificial}. Under a unanimity rule, 2,195 of 3,346 rubric decisions (65.6\%) qualified for automatic acceptance, and 1,141 of 1,875 responses (60.9\%) qualified on every criterion~\cite{rukkanchanunt2026grading}. In discrete mathematics, 138 of 186 homework parts (74.2\%) qualified individually. Only 9 of 31 six-part assignments (29.0\%) qualified in full.

These rates establish neither how many learners received an automatic grade nor how much time instructors saved. They can also conceal differences in waiting time, since groups with more referrals may wait longer even when error rates on automatically graded work are equal. Evaluations should follow all submissions through review and compare coverage, errors before and after review, and time to feedback across groups under a fixed review budget.

\noindent\textbf{Data Protection and Permitted Uses.}
Face blurring changes what a laboratory video reveals~\cite{cui2025face}. Evaluators should check whether the edited video preserves evidence of instrument handling. Federated training of disengagement detectors keeps recordings local and aggregates model updates~\cite{bodonhelyi2026safeguarding}. Neither choice determines which inferences the institution permits. A new prompt can turn footage collected for guidance into the basis for an unrelated judgment.

The EU AI Act prohibits the use of AI systems to infer emotions from biometric data in educational institutions, with exceptions for medical or safety reasons~\cite{euaiact2024}. European Commission guidance distinguishes tracking where a student looks during an exam from using emotion recognition to infer a student's interest or attention~\cite{ec2025prohibited}. A deployment policy should specify permitted inferences, access and retention limits for recordings and derived outputs, who reviews contested decisions, and how learners can appeal.

\subsection{Educational Validity and Learning Outcomes}
\label{sec:evidence_landscape}

A score may accurately reflect a student's work even when feedback based on that score does little to help the student improve. We first examine which educational judgments the evaluations support and how the findings vary across validation questions and model families. We then ask what learners could do after instruction, whether the comparisons are designed to isolate the contribution of vision, and whether any study examines validity and learning for the same educational function.

Table~\ref{tab:context_function} assigns each study one primary function. Table~\ref{tab:evidence_map} counts educational validity (V) and learning outcome (L) records by the function evaluated. A study can contribute several records across functions. In \CVFiveCount{v-function-shift} of \CVFiveCount{v-total-total} mapped V records, this function differs from the study's primary function (Section~\ref{sec:research_landscape}). Dividing each cell in the evidence map by the corresponding study count in Table~\ref{tab:context_function} would therefore misstate the proportion of studies reporting evidence. The map covers the five contexts selected in Section~\ref{sec:coding}. Search coverage is incomplete, extraction prioritized studies likely to report V or L evidence, and later screening relied largely on titles and abstracts (Section~\ref{sec:corpus}). A zero cell indicates that we identified no qualifying record.

\begin{table}[t]
    \centering
    \caption{\textbf{Map of Educational Validity and Learning Outcomes.}
    Each cell counts evaluation records by educational context and evaluated function (Section~\ref{sec:coding}). In panel~(a), parentheses give the subset with mixed or challenging findings. In panel~(b), a plus sign introduces additional records for which the availability of system assistance during assessment was unclear. Darker shading indicates more records, including these additional records in panel~(b). Zero indicates that we identified no qualifying record. CU and CG denote content understanding and content generation.}
    \label{tab:evidence_map}
    \begingroup
    \small
    \ifdim\baselineskip>11.5pt\relax\fontsize{9}{11}\selectfont\fi
    \setlength{\tabcolsep}{3.5pt}
    \renewcommand{\arraystretch}{1.13}
    \renewcommand{\tabularxcolumn}[1]{m{#1}}

    \definecolor{CVMapBlue}{HTML}{B4CBDD}
    \definecolor{CVMapAmber}{HTML}{87501F}
    \definecolor{CVMapGroup}{HTML}{E7EDF2}
    \definecolor{CVMapSummary}{HTML}{F1F4F6}
    \definecolor{CVMapRuleColor}{gray}{0.85}

    \setlength{\arrayrulewidth}{0.25pt}
    \newcommand{\CVMapRule}{%
        \arrayrulecolor{CVMapRuleColor}\hline
        \arrayrulecolor{black}%
    }

    \newcommand{\CVMapHead}[1]{%
        {\footnotesize\bfseries
        \begin{tabular}[c]{@{}c@{}}
            #1
        \end{tabular}}%
    }

    \newcommand{\CVMapShade}[1]{%
        \ifnum#1>0\relax
            \ifnum#1>6\relax\cellcolor{CVMapBlue!65}%
            \else\ifnum#1>3\relax\cellcolor{CVMapBlue!50}%
            \else\ifnum#1>1\relax\cellcolor{CVMapBlue!33}%
            \else\cellcolor{CVMapBlue!20}%
            \fi\fi\fi
        \fi
    }

    \newcommand{\CVMapVPair}[2]{%
        \CVFiveCount{v-#1-#2}%
        \ifnum\CVFiveCount{v-#1-#2}>0\relax
            \,\textcolor{CVMapAmber}{(\CVFiveCount{vk-#1-#2})}%
        \fi
    }
    \newcommand{\CVMapVCell}[2]{%
        \CVMapShade{\CVFiveCount{v-#1-#2}}%
        \CVMapVPair{#1}{#2}%
    }

    \newcommand{\CVMapLPair}[2]{%
        \CVFiveCount{lp-#1-#2}%
        \ifnum\CVFiveCount{lu-#1-#2}>0\relax
            \textcolor{CVMapAmber}{\,+\,\CVFiveCount{lu-#1-#2}}%
        \fi
    }
    \newcommand{\CVMapLCell}[2]{%
        \CVMapShade{%
            \numexpr
            \CVFiveCount{lp-#1-#2}+
            \CVFiveCount{lu-#1-#2}\relax
        }%
        \CVMapLPair{#1}{#2}%
    }

    \begin{tabularx}{\linewidth}{
        @{}
        >{\raggedright\arraybackslash}X
        >{\centering\arraybackslash}m{0.105\linewidth}
        >{\centering\arraybackslash}m{0.126\linewidth}
        >{\centering\arraybackslash}m{0.105\linewidth}
        >{\centering\arraybackslash}m{0.122\linewidth}
        *{2}{>{\centering\arraybackslash}m{0.060\linewidth}}
        >{\centering\arraybackslash}m{0.085\linewidth}
        @{}
    }
        \toprule
        \centering\arraybackslash\CVMapHead{Educational Context} &
        \CVMapHead{Perception} &
        \CVMapHead{Interpretation} &
        \CVMapHead{Assessment} &
        \CVMapHead{Feedback and\\Interaction} &
        \CVMapHead{CU} &
        \CVMapHead{CG} &
        \CVMapHead{Total} \\
        \midrule

        \rowcolor{CVMapGroup}
        \multicolumn{8}{@{}l}{%
            \textbf{\textit{(a) Educational Validity (V) \quad All Records (Mixed or Challenging Subset)}}
        } \\

        Classroom learning and teaching &
        \CVMapVCell{classroom}{P} &
        \CVMapVCell{classroom}{I} &
        \CVMapVCell{classroom}{A} &
        \CVMapVCell{classroom}{F} &
        \CVMapVCell{classroom}{CU} &
        \CVMapVCell{classroom}{CG} &
        \CVMapVCell{classroom}{total} \\
        \CVMapRule

        Student work &
        \CVMapVCell{student}{P} &
        \CVMapVCell{student}{I} &
        \CVMapVCell{student}{A} &
        \CVMapVCell{student}{F} &
        \CVMapVCell{student}{CU} &
        \CVMapVCell{student}{CG} &
        \CVMapVCell{student}{total} \\
        \CVMapRule

        Embodied and procedural skills &
        \CVMapVCell{skills}{P} &
        \CVMapVCell{skills}{I} &
        \CVMapVCell{skills}{A} &
        \CVMapVCell{skills}{F} &
        \CVMapVCell{skills}{CU} &
        \CVMapVCell{skills}{CG} &
        \CVMapVCell{skills}{total} \\
        \CVMapRule

        Accessibility and inclusive learning &
        \CVMapVCell{access}{P} &
        \CVMapVCell{access}{I} &
        \CVMapVCell{access}{A} &
        \CVMapVCell{access}{F} &
        \CVMapVCell{access}{CU} &
        \CVMapVCell{access}{CG} &
        \CVMapVCell{access}{total} \\
        \CVMapRule

        Educational content &
        \CVMapVCell{content}{P} &
        \CVMapVCell{content}{I} &
        \CVMapVCell{content}{A} &
        \CVMapVCell{content}{F} &
        \CVMapVCell{content}{CU} &
        \CVMapVCell{content}{CG} &
        \CVMapVCell{content}{total} \\
        \midrule

        \rowcolor{CVMapSummary}
        \textbf{Total} &
        \textbf{\CVMapVPair{total}{P}} &
        \textbf{\CVMapVPair{total}{I}} &
        \textbf{\CVMapVPair{total}{A}} &
        \textbf{\CVMapVPair{total}{F}} &
        \textbf{\CVMapVPair{total}{CU}} &
        \textbf{\CVMapVPair{total}{CG}} &
        \textbf{\CVMapVPair{total}{total}} \\

        \addlinespace[4pt]
        \midrule

        \rowcolor{CVMapGroup}
        \multicolumn{8}{@{}l}{%
            \textbf{\textit{(b) Learning Outcomes (L) \quad Primary Records + Additional Records With Unclear Assistance}}
        } \\

        Classroom learning and teaching &
        \CVMapLCell{classroom}{P} &
        \CVMapLCell{classroom}{I} &
        \CVMapLCell{classroom}{A} &
        \CVMapLCell{classroom}{F} &
        \CVMapLCell{classroom}{CU} &
        \CVMapLCell{classroom}{CG} &
        \CVMapLCell{classroom}{total} \\
        \CVMapRule

        Student work &
        \CVMapLCell{student}{P} &
        \CVMapLCell{student}{I} &
        \CVMapLCell{student}{A} &
        \CVMapLCell{student}{F} &
        \CVMapLCell{student}{CU} &
        \CVMapLCell{student}{CG} &
        \CVMapLCell{student}{total} \\
        \CVMapRule

        Embodied and procedural skills &
        \CVMapLCell{skills}{P} &
        \CVMapLCell{skills}{I} &
        \CVMapLCell{skills}{A} &
        \CVMapLCell{skills}{F} &
        \CVMapLCell{skills}{CU} &
        \CVMapLCell{skills}{CG} &
        \CVMapLCell{skills}{total} \\
        \CVMapRule

        Accessibility and inclusive learning &
        \CVMapLCell{access}{P} &
        \CVMapLCell{access}{I} &
        \CVMapLCell{access}{A} &
        \CVMapLCell{access}{F} &
        \CVMapLCell{access}{CU} &
        \CVMapLCell{access}{CG} &
        \CVMapLCell{access}{total} \\
        \CVMapRule

        Educational content &
        \CVMapLCell{content}{P} &
        \CVMapLCell{content}{I} &
        \CVMapLCell{content}{A} &
        \CVMapLCell{content}{F} &
        \CVMapLCell{content}{CU} &
        \CVMapLCell{content}{CG} &
        \CVMapLCell{content}{total} \\
        \midrule

        \rowcolor{CVMapSummary}
        \textbf{Total} &
        \textbf{\CVMapLPair{total}{P}} &
        \textbf{\CVMapLPair{total}{I}} &
        \textbf{\CVMapLPair{total}{A}} &
        \textbf{\CVMapLPair{total}{F}} &
        \textbf{\CVMapLPair{total}{CU}} &
        \textbf{\CVMapLPair{total}{CG}} &
        \textbf{\CVMapLPair{total}{total}} \\
        \bottomrule
    \end{tabularx}

    \endgroup
\end{table}

\noindent\textbf{Where the Evidence Is Concentrated.}
Of \CVFiveCount{v-all} extracted V records, \CVFiveCount{v-total-total} from \CVFiveCount{v-studies} studies enter the map. Of the \CVFiveCount{v-out-total} outside it, \CVFiveCount{v-out-reference} evaluated reference indicators alone, \CVFiveCount{v-out-duplicate} repeated a comparison already coded as evidence of technical capability (C), and \CVFiveCount{v-out-context} concerned governance or informal learning (Appendix~\ref{app:evidence_records}). Assessment accounts for \CVFiveCount{v-total-A} mapped records and interpretation for \CVFiveCount{v-total-I}. Even within student work, \CVFiveCount{student-non-assessment} of \CVFiveCount{v-student-total} records concern perception, feedback, or content generation. Content understanding illustrates why the two counting units matter. Table~\ref{tab:context_function} lists 22 studies of content understanding, including 14 enabling technical resources (Section~\ref{sec:research_landscape}). We identified no qualifying V or L record for that function. Solving a textbook problem on a benchmark leaves open whether a student can learn from the solution, and a test of that learning could be recorded under a different function, such as feedback.

Student work and classroom learning each contribute \CVFiveCount{v-student-total} V records. Mixed or challenging findings account for \CVFiveCount{vk-student-total} in student work and \CVFiveCount{vk-classroom-total} in classroom learning. The corresponding counts are \CVFiveCount{vk-access-total} of \CVFiveCount{v-access-total} in accessibility and inclusive learning, \CVFiveCount{vk-skills-total} of \CVFiveCount{v-skills-total} in embodied and procedural skills, and \CVFiveCount{vk-content-total} of \CVFiveCount{v-content-total} in educational content. The combined counts include mixed findings, in which some results supported the claim tested. Interpreting differences across contexts also requires knowing which risks each evaluation examined.

\begin{table}[t]
    \centering
    \caption{\textbf{Direction of Validity Findings by Validation Question, Evidence Basis, and Scope.}
    Each panel groups the same \CVFiveCount{v-total-total} V records and has the same column totals. Read the panels separately. Form numbers follow Appendix~\ref{app:evidence_coding}. Form~3 includes one structural analysis. Narrow scope denotes a targeted design (Section~\ref{sec:coding}).}
    \label{tab:validity_direction_basis}
    \begingroup
    \small
    \ifdim\baselineskip>11.5pt\relax\fontsize{9}{11}\selectfont\fi
    \setlength{\tabcolsep}{2.5pt}
    \renewcommand{\arraystretch}{1.12}
    \definecolor{CVBand}{HTML}{E7EDF2}
    \definecolor{CVSubtotal}{HTML}{F1F4F6}
    \definecolor{CVHair}{gray}{0.85}
    \setlength{\arrayrulewidth}{0.25pt}
    \newcommand{\CVThinRule}{\arrayrulecolor{CVHair}\hline\arrayrulecolor{black}}
    \begin{tabularx}{\linewidth}{@{}>{\raggedright\arraybackslash}p{0.401\linewidth}*{5}{>{\centering\arraybackslash}X}@{}}
        \toprule
        \multicolumn{1}{c}{\textbf{Classification}} & \textbf{Supporting} & \textbf{Mixed} & \textbf{Challenging} & \textbf{Inconclusive} & \textbf{Total} \\
        \midrule
        \rowcolor{CVBand}
        \multicolumn{6}{@{}l}{\textbf{\textit{(a) Validation Question}}} \\
        1. Relations to independent measures & \CVFiveCount{form-1-supporting} & \CVFiveCount{form-1-mixed} & \CVFiveCount{form-1-challenging} & \CVFiveCount{form-1-inconclusive} & \CVFiveCount{form-1} \\
        \CVThinRule
        2. Group differences in error & \CVFiveCount{form-2-supporting} & \CVFiveCount{form-2-mixed} & \CVFiveCount{form-2-challenging} & \CVFiveCount{form-2-inconclusive} & \CVFiveCount{form-2} \\
        \CVThinRule
        3. Construct-irrelevant influences & \CVFiveCount{form-3-supporting} & \CVFiveCount{form-3-mixed} & \CVFiveCount{form-3-challenging} & \CVFiveCount{form-3-inconclusive} & \CVFiveCount{form-3} \\
        \CVThinRule
        4. Judgments of instructional outputs & \CVFiveCount{form-4-supporting} & \CVFiveCount{form-4-mixed} & \CVFiveCount{form-4-challenging} & \CVFiveCount{form-4-inconclusive} & \CVFiveCount{form-4} \\
        \CVThinRule
        5. Known-groups comparisons & \CVFiveCount{form-5-supporting} & \CVFiveCount{form-5-mixed} & \CVFiveCount{form-5-challenging} & \CVFiveCount{form-5-inconclusive} & \CVFiveCount{form-5} \\
        \midrule
        \rowcolor{CVBand}
        \multicolumn{6}{@{}l}{\textbf{\textit{(b) Evidence Basis}}} \\
        Inferential & \CVFiveCount{basis-supporting-inf} & \CVFiveCount{basis-mixed-inf} & \CVFiveCount{basis-challenging-inf} & \CVFiveCount{basis-inconclusive-inf} & \CVFiveCount{basis-total-inf} \\
        \CVThinRule
        Descriptive with dispersion & \CVFiveCount{basis-supporting-disp} & \CVFiveCount{basis-mixed-disp} & \CVFiveCount{basis-challenging-disp} & \CVFiveCount{basis-inconclusive-disp} & \CVFiveCount{basis-total-disp} \\
        \CVThinRule
        Descriptive & \CVFiveCount{basis-supporting-desc} & \CVFiveCount{basis-mixed-desc} & \CVFiveCount{basis-challenging-desc} & \CVFiveCount{basis-inconclusive-desc} & \CVFiveCount{basis-total-desc} \\
        \CVThinRule
        Qualitative & \CVFiveCount{basis-supporting-qual} & \CVFiveCount{basis-mixed-qual} & \CVFiveCount{basis-challenging-qual} & \CVFiveCount{basis-inconclusive-qual} & \CVFiveCount{basis-total-qual} \\
        \midrule
        \rowcolor{CVBand}
        \multicolumn{6}{@{}l}{\textbf{\textit{(c) Validation Scope}}} \\
        Narrow & \CVFiveCount{scope-supporting-narrow} & \CVFiveCount{scope-mixed-narrow} & \CVFiveCount{scope-challenging-narrow} & \CVFiveCount{scope-inconclusive-narrow} & \CVFiveCount{scope-total-narrow} \\
        \CVThinRule
        Non-narrow & \CVFiveCount{scope-supporting-non-narrow} & \CVFiveCount{scope-mixed-non-narrow} & \CVFiveCount{scope-challenging-non-narrow} & \CVFiveCount{scope-inconclusive-non-narrow} & \CVFiveCount{scope-total-non-narrow} \\
        \midrule
        \rowcolor{CVSubtotal}
        \textbf{Total per Panel} & \textbf{\CVFiveCount{vdir-supporting}} & \textbf{\CVFiveCount{vdir-mixed}} & \textbf{\CVFiveCount{vdir-challenging}} & \textbf{\CVFiveCount{vdir-inconclusive}} & \textbf{\CVFiveCount{vdir-total}} \\
        \bottomrule
    \end{tabularx}
    \endgroup
\end{table}

\noindent\textbf{Which Tests Revealed Limitations?}
All \CVFiveCount{challenging-threat} challenging findings arose from analyses addressing two validation questions (Table~\ref{tab:validity_direction_basis}). Comparisons of errors across learner or response groups (Form~2) yielded \CVFiveCount{form-2-challenging}, and analyses of construct-irrelevant influences (Form~3) yielded \CVFiveCount{form-3-challenging}. These analyses accounted for \CVFiveCount{student-threat} of \CVFiveCount{v-student-total} student-work records and only \CVFiveCount{classroom-threat} of \CVFiveCount{v-classroom-total} classroom records. Among the records addressing these questions, mixed or challenging findings predominated in both contexts (\CVFiveCount{student-threat-mc} of \CVFiveCount{student-threat} and \CVFiveCount{classroom-threat-mc} of \CVFiveCount{classroom-threat}, respectively). In educational content, both records concerned expert judgments of instructional outputs (Form~4). Neither examined group differences in error or construct-irrelevant influences. The lower shares of mixed or challenging findings in classroom learning and educational content therefore provide little evidence that these risks are less common there. The counts reflect which studies we found and which risks their authors chose to test.

Across contexts, \CVFiveCount{threat-mc} of \CVFiveCount{threat-total} records in Forms~2 and~3 are mixed or challenging. Excluding a boundary case on whether predicted dimensions of collaboration remain distinct~\cite{stewart2021multimodal} leaves \CVFiveCount{threat-strict-mc} of \CVFiveCount{threat-strict-total}, including all \CVFiveCount{challenging-threat} challenging findings (Appendix~\ref{app:evidence_coding}). The other forms yield \CVFiveCount{nonthreat-mc} mixed findings in \CVFiveCount{nonthreat-total} records and no challenging findings. The coding rules contribute to this contrast, since a Form~2 comparison can challenge a claim more readily than support it (Section~\ref{sec:coding}). Recoding only the 5 challenging Form~2 records without statistical inference as inconclusive would leave 4 challenging findings, still confined to Forms~2 and~3. Applying the same standard to the 3 mixed Form~2 records, which also lack statistical inference, could reduce the combined count of mixed or challenging findings from \CVFiveCount{vk-total-total} to as few as 13 of \CVFiveCount{v-total-total}.

\Needspace{5\baselineskip}
\noindent\textbf{What Changes the Judgment.}
Within student work, \CVFiveCount{vk-student-A} of \CVFiveCount{v-student-A} assessment records are mixed or challenging. All \CVFiveCount{presentation-sw} analyses of construct-irrelevant influences in student work (Form~3) associated scoring problems with the presentation or processing of responses. A qualitative comparison linked scoring errors to differences between drawings expressing the same scientific idea~\cite{zhai2022applying}. Scores agreed less closely with human ratings after handwriting recognition~\cite{gold2020exploring}. Answers containing images incurred larger errors even with image-capable models~\cite{baral2023autoscoring}. A grader also treated quotation marks as evidence of source use without checking whether the student used the source correctly~\cite{nguyen2025providing}. Correcting a transcription can address an input error, whereas rewarding an irrelevant cue calls for a change in how the grader applies the rubric.

In accessibility and inclusive learning, all \CVFiveCount{v-access-CG} content generation records are mixed. TactileNet's authors selected the best of 8 candidates per prompt type~\cite{khan2025tactilenet}. Of the selected graphics, 92.86\% met tactile guidelines and 28.57\% required major edits. A graphic can meet the guidelines and still require editing. Since the authors selected among candidates, neither rate establishes first-attempt quality.

Judgments of accessibility also depend on the task and the information available to evaluators. In Sightation, sighted educators rated the untuned 72B model higher overall than the tuned 7B model with guided generation (3.21 versus 3.01). Blind or low-vision educators reversed that ranking (3.69 versus 4.33)~\cite{kang2025sightation}. The reversal persisted on a shared criterion, diversity (3.13 versus 2.68 and 3.60 versus 3.90, respectively). Both groups rated the 7B descriptions as more succinct. Differences in the criteria alone cannot explain the reversal on diversity. Sighted educators could consult the diagrams, whereas blind or low-vision educators were asked to judge the text alone. This difference precludes attributing the reversal solely to visual status.

\noindent\textbf{How Much a Single Test Establishes.}
To interpret a finding, we distinguish its direction from the analysis supporting it and the scope of the claim tested. Of the \CVFiveCount{v-total-total} V records, \CVFiveCount{vdir-supporting} are supporting, \CVFiveCount{vdir-mixed} mixed, \CVFiveCount{vdir-challenging} challenging, and \CVFiveCount{vdir-inconclusive} inconclusive. The \CVFiveCount{basis-total-inf} inferential records span all four directions. Only \CVFiveCount{basis-challenging-inf} of the \CVFiveCount{vdir-challenging} challenging records includes statistical inference. In a test of \emph{perception}, Lucy \etal~\cite{lucy2026aftermath} found that models described erroneous solutions less accurately than correct solutions to the same problem. The other challenging findings rest on descriptive or qualitative analyses, and the prevalence and consequences of the problems they identified remain uncertain in practice.

Narrow tests examine one specified aspect of an educational claim (Section~\ref{sec:coding}). Of the \CVFiveCount{scope-total-narrow} narrow records, \CVFiveCount{scope-supporting-narrow} are supporting, compared with \CVFiveCount{scope-supporting-non-narrow} of the \CVFiveCount{scope-total-non-narrow} records classified as non-narrow. Only analyses of construct-irrelevant influences appear in both groups. Scope and validation question are confounded. A supporting result from a narrow test warrants a conclusion only about the aspect examined. Reversing the make-or-miss input changed a basketball technique score by an average of 0.63 points on a 100-point scale~\cite{sun2026basketball}. A companion test would check whether the score responds to changes in technique.

\noindent\textbf{Model Families and Educational Functions.}
The validation questions differ across model families. Task-specific systems account for \CVFiveCount{family-task} V records, MFM-based systems for \CVFiveCount{family-mfm}, a vision-only foundation model for \CVFiveCount{family-vision}, and hybrid or other approaches for \CVFiveCount{family-other}. None of the \CVFiveCount{family-mfm} mapped MFM records relates outputs to an independent educational measure. All \CVFiveCount{independent-task} records that test this relationship concern task-specific classroom systems, \CVFiveCount{independent-P} for perception and \CVFiveCount{independent-I} for interpretation. They include \CVFiveCount{independent-supporting} of the \CVFiveCount{vdir-supporting} supporting findings. Such a measure can itself reflect several processes, as the comprehension results for predicted task-unrelated thought illustrate (Section~\ref{sec:interpretation}).

All 10 V records on feedback or content generation
use criterion-based judgments of instructional outputs.
Of the 8 involving MFMs, 5 are mixed. The evaluations
of ClassMind~\cite{qu2025classmind},
ExpertAF~\cite{ashutosh2025expertaf}, and
PIVOT~\cite{ma2026pivot} account for all 3 supporting
MFM findings. The 3 MFM records examining errors in
reading or scoring student work are all mixed or
challenging~\cite{lucy2026aftermath,aisyah2025handwriting,nguyen2025providing}.
Since model family, function, and validation question vary
together, these counts describe what researchers have tested and provide no ranking of reliability across families. To make that comparison,
evaluators would need common observations, a shared
target construct, and the same independent measure
(Section~\ref{sec:evidence_grounded_reasoning}).

\noindent\textbf{Expert Panels and Criteria.}
Expert ratings indicate how well a panel judged an output to meet a specified instructional criterion. Their interpretation depends on who rated the output and what the raters were asked to judge. We excluded preference ratings of communication options for visual scene displays~\cite{zastudil2024exploring}, since the scale specified no criterion for judging them (Appendix~\ref{app:evidence_coding}). By contrast, 3 instructors judged the usability of 922 generated rubric criteria and the completeness of rubrics for 143 problems~\cite{rukkanchanunt2026grading}. Completeness supplied a criterion for judging whether the rubric covered the task. The evaluations of ClassMind~\cite{qu2025classmind} and feedback on handwritten work in Indonesia~\cite{aisyah2025handwriting} each used 2 raters, and SketchMind used 4 educators~\cite{latif2025sketchmind}. Each of these four panels had fewer than ten raters (Section~\ref{sec:coding}). More ratings per instructor expand coverage of outputs without broadening the panel.

ExpertAF used 5 raters per sport across 3 sports without reporting the number of distinct raters~\cite{ashutosh2025expertaf}. TactileNet did not specify panel size~\cite{khan2025tactilenet}. Sightation included 8 educators who were themselves blind or had low vision~\cite{kang2025sightation}. PIVOT involved 32 instructors, with 3 in physics, 5 in chemistry, and 12 each in mathematics and computer science~\cite{ma2026pivot}. A pooled rating can conceal how much evidence represents a particular discipline or group of intended users.

\begin{table}[t]
    \centering
    \caption{\textbf{Learning Outcomes by Assistance During Assessment and Comparison Design.}
    Explicit-only requires a statement that testing was unassisted. Primary also accepts procedural evidence. Inclusive adds assessments with unclear assistance. Indented rows distinguish whole-system comparisons from tests designed to isolate the contribution of vision. Timing and direction count records. A study can contribute multiple records.}
    \label{tab:learning_sensitivity}
    \begingroup
    \small
    \ifdim\baselineskip>11.5pt\relax\fontsize{9}{11}\selectfont\fi
    \setlength{\tabcolsep}{2.5pt}
    \renewcommand{\arraystretch}{1.12}
    \definecolor{CVBand}{HTML}{E7EDF2}
    \definecolor{CVSubtotal}{HTML}{F1F4F6}
    \definecolor{CVHair}{gray}{0.85}
    \setlength{\arrayrulewidth}{0.25pt}
    \newcommand{\CVThinRule}{\arrayrulecolor{CVHair}\hline\arrayrulecolor{black}}
    \setlength{\tabcolsep}{1.55pt}
    \begin{tabular*}{\linewidth}{@{\extracolsep{\fill}}l*{9}{c}@{}}
        \toprule
        \multicolumn{1}{@{}c}{\multirow{2}{*}{\textbf{Analysis / Comparison}}} &
        \multicolumn{2}{c}{\cellcolor{CVBand}\textbf{\textit{Coverage}}} &
        \multicolumn{3}{c}{\cellcolor{CVBand}\textbf{\textit{Timing}}} &
        \multicolumn{4}{c}{\cellcolor{CVBand}\textbf{\textit{Direction}}} \\
        \cmidrule(lr){2-3}\cmidrule(lr){4-6}\cmidrule(lr){7-10}
        & \textbf{Studies} & \textbf{Records} & \textbf{Immediate} & \textbf{Delayed} & \textbf{Transfer} &
        \textbf{Supporting} & \textbf{Mixed} & \textbf{Challenging} & \textbf{Inconclusive} \\
        \midrule
        \rowcolor{CVSubtotal}
        \textbf{Explicit-only} & \textbf{\CVFiveCount{l-explicit-studies}} & \textbf{\CVFiveCount{l-explicit-n}} & \textbf{\CVFiveCount{l-explicit-immediate}} & \textbf{\CVFiveCount{l-explicit-delayed}} & \textbf{\CVFiveCount{l-explicit-transfer}} & \textbf{\CVFiveCount{l-explicit-supporting}} & \textbf{\CVFiveCount{l-explicit-mixed}} & \textbf{\CVFiveCount{l-explicit-challenging}} & \textbf{\CVFiveCount{l-explicit-inconclusive}} \\
        \rowcolor{CVSubtotal}
        \textbf{Primary} & \textbf{\CVFiveCount{l-primary-studies}} & \textbf{\CVFiveCount{l-primary-n}} & \textbf{\CVFiveCount{l-primary-immediate}} & \textbf{\CVFiveCount{l-primary-delayed}} & \textbf{\CVFiveCount{l-primary-transfer}} & \textbf{\CVFiveCount{l-primary-supporting}} & \textbf{\CVFiveCount{l-primary-mixed}} & \textbf{\CVFiveCount{l-primary-challenging}} & \textbf{\CVFiveCount{l-primary-inconclusive}} \\
        \quad Complete system & \CVFiveCount{l-primary-sys-studies} & \CVFiveCount{l-primary-sys-n} & \CVFiveCount{l-primary-sys-immediate} & \CVFiveCount{l-primary-sys-delayed} & \CVFiveCount{l-primary-sys-transfer} & \CVFiveCount{l-primary-sys-supporting} & \CVFiveCount{l-primary-sys-mixed} & \CVFiveCount{l-primary-sys-challenging} & \CVFiveCount{l-primary-sys-inconclusive} \\
        \CVThinRule
        \quad Test of vision's role & \CVFiveCount{l-primary-iso-studies} & \CVFiveCount{l-primary-iso-n} & \CVFiveCount{l-primary-iso-immediate} & \CVFiveCount{l-primary-iso-delayed} & \CVFiveCount{l-primary-iso-transfer} & \CVFiveCount{l-primary-iso-supporting} & \CVFiveCount{l-primary-iso-mixed} & \CVFiveCount{l-primary-iso-challenging} & \CVFiveCount{l-primary-iso-inconclusive} \\
        \midrule
        \rowcolor{CVSubtotal}
        \textbf{Inclusive} & \textbf{\CVFiveCount{l-inclusive-studies}} & \textbf{\CVFiveCount{l-inclusive-n}} & \textbf{\CVFiveCount{l-inclusive-immediate}} & \textbf{\CVFiveCount{l-inclusive-delayed}} & \textbf{\CVFiveCount{l-inclusive-transfer}} & \textbf{\CVFiveCount{l-inclusive-supporting}} & \textbf{\CVFiveCount{l-inclusive-mixed}} & \textbf{\CVFiveCount{l-inclusive-challenging}} & \textbf{\CVFiveCount{l-inclusive-inconclusive}} \\
        \quad Complete system & \CVFiveCount{l-inclusive-sys-studies} & \CVFiveCount{l-inclusive-sys-n} & \CVFiveCount{l-inclusive-sys-immediate} & \CVFiveCount{l-inclusive-sys-delayed} & \CVFiveCount{l-inclusive-sys-transfer} & \CVFiveCount{l-inclusive-sys-supporting} & \CVFiveCount{l-inclusive-sys-mixed} & \CVFiveCount{l-inclusive-sys-challenging} & \CVFiveCount{l-inclusive-sys-inconclusive} \\
        \CVThinRule
        \quad Test of vision's role & \CVFiveCount{l-inclusive-iso-studies} & \CVFiveCount{l-inclusive-iso-n} & \CVFiveCount{l-inclusive-iso-immediate} & \CVFiveCount{l-inclusive-iso-delayed} & \CVFiveCount{l-inclusive-iso-transfer} & \CVFiveCount{l-inclusive-iso-supporting} & \CVFiveCount{l-inclusive-iso-mixed} & \CVFiveCount{l-inclusive-iso-challenging} & \CVFiveCount{l-inclusive-iso-inconclusive} \\
        \bottomrule
    \end{tabular*}
    \endgroup
\end{table}

\noindent\textbf{Assistance During Assessment.}
Interpreting a learning outcome requires knowing what help was available during the test. Here, unassisted assessment means that learners completed the test without help from the system under evaluation. The code alone does not indicate which accessibility accommodations remained available. Consider a task that asks learners to infer a causal relation from a diagram. A tactile version can make the same information accessible, whereas a hint that states the relation supplies the inference being assessed.

Of \CVFiveCount{l-all} candidate L records, \CVFiveCount{l-map-candidates} concern included studies in the mapped contexts. Of these, \CVFiveCount{l-other} varied another component and retained vision in both conditions, \CVFiveCount{l-no-comp} lacked a comparison group, and \CVFiveCount{l-assisted} measured performance with the system available~\cite{xu2023semantic}. The \CVFiveCount{l-inclusive-n} comparison-eligible records all concern \emph{feedback and interaction} or \emph{content generation}. None of the reports for these comparisons explicitly stated that learners completed the test without system assistance, and no record qualified under the \emph{explicit-only} rule. The \emph{primary} analysis also accepts procedures indicating that system assistance was absent. Test order, elapsed time, or blinded scoring alone does not meet this requirement (Appendix~\ref{app:evidence_coding}). On this basis, \CVFiveCount{l-primary-n} records from \CVFiveCount{l-primary-studies} studies qualified.

For \CVFiveCount{lu-total-total} records, the procedures leave the availability of system assistance unclear. The \emph{inclusive} analysis adds these \CVFiveCount{lu-total-total} records, and supporting findings rise from \CVFiveCount{l-primary-supporting} of \CVFiveCount{l-primary-n} to \CVFiveCount{l-inclusive-supporting} of \CVFiveCount{l-inclusive-n} (Table~\ref{tab:learning_sensitivity}). Under both rules, every supporting finding comes from a comparison of a complete system. The additional evaluations measured only immediate performance. The \CVFiveCount{l-primary-supporting} supporting records in the primary analysis come from 2 studies. Two are descriptive comparisons, and the third is the 14-day test in the basketball trial. The number of supporting records does not estimate how effective the interventions are.

\noindent\textbf{Attribution and Retention.}
Even with unassisted testing, attributing a learning gain to vision depends on which features of the intervention differed between conditions. The \CVFiveCount{l-primary-isolated} primary records from comparisons designed to isolate the visual function come from one gaze-triggered tutoring experiment~\cite{hutt2021breaking}. The immediate multiple-choice test showed no significant condition effect. At three weeks, the study found an interaction between condition and prior knowledge. The reported benefit for learners with low prior knowledge appeared only in sessions with exactly one intervention. The interaction alone does not establish an advantage over the active control, and grouping sessions by exposure after randomization risks selection bias (Section~\ref{sec:feedback}). The inclusive analysis adds a squat-coaching experiment with unclear assistance during app-based scoring and no significant group-by-session interaction~\cite{chae2023coaching}.

The other \CVFiveCount{primary-system} primary records compare complete interventions with conditions lacking the system, and their estimates apply to the intervention as a whole. In the wearable socialization study, only the end-of-intervention comparison qualified, since the six-week follow-up tracked the group treated first without a concurrent control~\cite{voss2019effect}. In basketball, blinded coaches gave higher ratings after automated feedback than after standard coaching, both within 48 hours of training (71.6 versus 66.4) and after 14 days (adjusted difference 5.90 points, 95\% confidence interval 2.17--9.63)~\cite{sun2026basketball}. Learners using an interactive Auslan system scored higher on a supervised final exam, a comparison reported without a statistical test~\cite{sheng2026mobile}.

A badminton study qualified only for the inclusive analysis. Learners who practiced with a video-comparison app improved more than those taught without it~\cite{hsu2025badminton}. The app recorded the field test, and the report does not state whether its feedback was disabled.

Basketball coaching~\cite{sun2026basketball} and
gaze-triggered tutoring~\cite{hutt2021breaking}
supply the only delayed records in either analysis.
Neither study tested transfer. The physical education meta-analysis discussed in Section~\ref{sec:prior_surveys} likewise included no measure of transfer or delayed retention in its pooled post-intervention outcomes~\cite{he2026realtimefeedback}. Withdrawing feedback during a test of a practiced skill leaves open whether learners can apply that skill in a new setting. In suturing, the investigators used the same visual measures to select expert demonstrations and score subsequent performance~\cite{gomez2025explainable}. Both conditions retained the visual function, placing the comparison outside the map. A claim about broader skill requires an outcome sensitive to more than the movements selected for practice.

\noindent\textbf{Evidence Outside the Five Contexts.}
In informal learning, which the map does not cover, an interactive science exhibit study explicitly reported that students received no guidance during post-assessment~\cite[p.~361]{yannier2022intelligent}. The zero count under the explicit-only rule applies only to the mapped comparisons in Table~\ref{tab:learning_sensitivity}. RetAssist compared vocabulary practice with and without generated images in the same system~\cite{chen2025retassist}. Immediate and one-week tests contribute two records from one experiment. Across assessment times, the system effect was significant for fluency and nonsignificant for vocabulary quiz scores (Table~\ref{tab:within_study}). The comparison is designed to isolate the visual component, although the result pooled across assessment times leaves the one-week effect unresolved.

\noindent\textbf{Connecting Validity to Learning.}
In the three cells of Table~\ref{tab:evidence_map} with records in both panels, the V and L records come from different studies. For classroom feedback, one study evaluated suggestions for teachers~\cite{qu2025classmind}, whereas another tested learning after gaze-triggered prompts~\cite{hutt2021breaking}. Only \CVFiveCount{vl-overlap} studies contributed both mapped V records and eligible L records~\cite{hutt2021breaking,sun2026basketball}. They account for \CVFiveCount{vl-overlap} of the \CVFiveCount{l-primary-studies} studies in the primary analysis and \CVFiveCount{vl-overlap} of the \CVFiveCount{l-inclusive-studies} in the inclusive analysis. The tutoring study evaluated the interpretation of mind wandering, and the basketball study evaluated the assessment of technique. Both measured learning after feedback. Coding the initial judgment and the subsequent feedback as separate functions partly explains the absence of overlap within a single function.

Neither study shows how the quality of the judgment affects what learners receive and what they learn. The tutoring experiment comes closest, since its active control replaced detector outputs with simulated probabilities under the same delivery rule. The basketball trial compared complete coaching packages without varying the quality of the technique scores. The validity evidence was inconclusive for the mind-wandering detector and limited to a single cue for basketball scoring. A learning gain in either study cannot confirm the judgment that guided the feedback. The other 30 of the \CVFiveCount{v-studies} studies with mapped V records contributed no eligible learning comparison.

The studies behind the \CVFiveCount{form-4} mapped Form~4 records on instructional outputs contributed no comparison-eligible L records. Whether higher expert ratings predict greater learning is untested in the map. Consider two hints for the same error. One supplies a missing inference, while the other asks the learner to make it. After educators rate both hints against the same criterion, researchers could randomly assign learners to one hint or the other and record which they received. On a similar problem, learners would retain the access supports they need while receiving neither hint. Comparing their performance would test whether the higher-rated hint better prepares them to make the inference independently. Establishing whether expert ratings predict learning more generally would require many such pairs across tasks.

\noindent\textbf{Implications for Design and Evaluation.}
Most mapped MFM validity records concern expert judgments of generated outputs, while most learning comparisons evaluate complete interventions. Few designs connect the properties of a visual judgment or an output to what learners gain. These findings motivate four research directions (Section~\ref{sec:research_agenda}). The first preserves the observations needed to test interpretations of learner behavior, and the second evaluates grading decisions together with referrals and delays. The third tests whether visual feedback improves performance after instructional prompts end. The fourth gives learners and educators control over generated material and a way to contest institutional judgments.

\FloatBarrier

%% file: sec/06_agenda.tex
\section{Research Agenda}
\label{sec:research_agenda}

A student asked to show energy flow in a food chain draws an arrow from a rabbit to a plant, the reverse of the correct direction. A faithful description must preserve the error, while the rubric determines whether it costs the student a point. A hint might ask the student to reconsider the direction, and a worked example should show the correct relation. An MFM can produce all four outputs in one exchange. A single rating of answer quality could reward it for silently correcting the mistake a tutor needs to see.

An MFM that aligns continuous video, speech, gestures, and digital ink could detect discrepancies that no single modality reveals. Suppose the student draws a causal arrow from $B$ to $A$, then says ``this causes that,'' pointing to $A$ on ``this'' and to $B$ on ``that.'' Reversing the pointing sequence should reverse the model's account of the spoken claim and leave its description of the drawing unchanged. With access to earlier attempts and feedback, an MFM could also predict whether the discrepancy will recur on a new task without a corrective prompt. A separate randomized comparison could test whether asking learners to explain the discrepancy improves transfer more than demonstrating the correction.

The four directions in Table~\ref{tab:research_agenda} respond, in order, to gaps identified in Section~\ref{sec:evidence_landscape}. One approach to connecting validity with learning is to examine whether feedback that better addresses a learner's observed error also improves subsequent independent performance. Another is to correct a specific misreading, hold the feedback policy fixed, and test how the correction changes both the feedback and subsequent learning. The first three directions trace the path from observation to assessment and feedback in Figure~\ref{fig:taxonomy}. The fourth concerns control over generated materials and institutional decisions.

\begin{table}[t]
    \centering
    \caption{\textbf{Research Directions, Motivating Evidence, and Proposed Evaluations.}
    The findings come from Sections~\ref{sec:capability_validity} and~\ref{sec:cross_domain_synthesis}. The last two columns present open questions and proposed tests. L denotes learning outcome records.}
    \label{tab:research_agenda}
    \begingroup
    \small
    \ifdim\baselineskip>11.5pt\relax\fontsize{9}{11}\selectfont\fi
    \setlength{\tabcolsep}{4pt}
    \renewcommand{\arraystretch}{1.13}
    \renewcommand{\tabularxcolumn}[1]{m{#1}}
    \definecolor{CVAgendaGroup}{HTML}{E7EDF2}
    \definecolor{CVAgendaRuleColor}{gray}{0.85}
    \setlength{\arrayrulewidth}{0.25pt}
    \newcommand{\CVAgendaRowRule}{%
        \arrayrulecolor{CVAgendaRuleColor}\hline
        \arrayrulecolor{black}%
    }
    \begin{tabularx}{\linewidth}{
        >{\raggedright\arraybackslash}m{0.158\linewidth}
        >{\raggedright\arraybackslash}m{0.318\linewidth}
        >{\raggedright\arraybackslash}m{0.177\linewidth}
        >{\raggedright\arraybackslash}X
        @{}
    }
        \toprule
        \centering\arraybackslash\textbf{Direction} &
        \centering\arraybackslash\textbf{Motivating Evidence} &
        \centering\arraybackslash\textbf{Open Question} &
        \centering\arraybackslash\textbf{Proposed Tests and Measures} \\
        \midrule

        \cellcolor{CVAgendaGroup}
        \textbf{\textit{Evidence-Grounded Reasoning}}\par
        (\S\ref{sec:evidence_grounded_reasoning}) &
        Across 4 VLMs, 29--35\% of incorrect answers to selected content-description questions about erroneous work matched the majority reference answer for correct work on the same problem~\cite{lucy2026aftermath}. Adding a frame to a transcript yielded a mean of 2.62 more true positives and 1.23 more false positives per scene~\cite{jeong2026teachobs}. &
        Which observations resolve competing explanations of the same visible error? &
        Withhold and restore observations, then correct predicted relations on the same cases. Measure recognition error, agreement with an independent criterion, and the cost of further observations. \\
        \CVAgendaRowRule

        \cellcolor{CVAgendaGroup}
        \textbf{\textit{Valid, Calibrated, and Selective Assessment}}\par
        (\S\ref{sec:valid_calibrated_assessment}) &
        Scores varied with presentation and processing~\cite{zhai2022applying,baral2023autoscoring,gold2020exploring,nguyen2025providing}. In calculus, the unfiltered regression compared AI and teaching-assistant total scores ($R^2\approx 0.85$). Stricter thresholds yielded $R^2\approx 0.95$ at roughly 30\% coverage of student--item decisions~\cite{kortemeyer2025artificial}. &
        Does the grader apply the rubric? Which errors can review prevent? &
        Cross rubric changes with edits to the work. Test score sensitivity, invariance, and error calibration. Compare final errors and delays at a fixed review budget. \\
        \CVAgendaRowRule

        \cellcolor{CVAgendaGroup}
        \textbf{\textit{Closed-Loop and Longitudinal Agents}}\par
        (\S\ref{sec:closed_loop_agents}) &
        Of \CVFiveCount{l-primary-n} primary L records, \CVFiveCount{primary-system} concern complete systems and \CVFiveCount{l-primary-isolated} come from a single experiment designed to isolate gaze-based timing~\cite{hutt2021breaking}. Of \CVFiveCount{l-inclusive-n} records in the inclusive analysis, \CVFiveCount{l-inclusive-delayed} assess delayed retention and none assesses transfer (Table~\ref{tab:learning_sensitivity}). &
        When should a tutor offer help, and who decides whether to use it? &
        Vary visual input for timing and hint selection. Record offers, requests, and uptake. Test retention and transfer without hints, preserving access. \\
        \CVAgendaRowRule

        \cellcolor{CVAgendaGroup}
        \textbf{\textit{Controllable and Equitable Systems}}\par
        (\S\ref{sec:controllable_equitable_systems}) &
        Code reproduced more labels, and image generators scored higher on visual appeal~\cite{kukreja2026cage}. Educator groups ranked descriptions differently on diversity~\cite{kang2025sightation}. Reviewers suspected 1 of 6 students assigned to cheat and 1 of 24 assigned to act honestly~\cite{bergmans2021efficacy}. &
        Whose criteria does the system satisfy, and how does its output affect decisions? &
        Verify rendered relations and cumulative hint disclosure. Compare ratings by criterion and audience. Test for unintended inferences and randomize whether reviewers see markers. \\
        \bottomrule
    \end{tabularx}
    \endgroup
\end{table}

\subsection{Evidence-Grounded Educational Reasoning}
\label{sec:evidence_grounded_reasoning}

\noindent\textbf{What the Observation Can Establish.}
A reversed arrow may reflect a misconception, a different convention, or a slip. A clearer image can resolve which way the arrow points, while the task instructions can establish which convention applies. Even with both, the model may have insufficient evidence to infer what the student believes. A teacher could ask the student to explain the relation and predict what would happen if the cause were removed. The explanation and prediction can help distinguish a misconception from a drawing slip. Similarly, a video of a completed assembly may show that two parts fit together while leaving their order of insertion unknown. A benchmark should specify, for each claim, which competing explanations remain consistent with the evidence available to the model.

To test whether a model substitutes the expected solution for the work shown (Table~\ref{tab:research_agenda}), an evaluation could extend the paired comparison in Table~\ref{tab:cv_diagnostics}. With the drawing and question fixed, the evaluation could vary the task context to favor opposite answers. A shift in the description toward the expected answer would show sensitivity to context. This comparison alone cannot locate the error in perception or in subsequent interpretation. Holding out whole solutions tests generalization to unseen work, and holding out whole problems tests generalization to unseen problems (Section~\ref{sec:educational_data}). For classroom observations, a comparison could use a transcript alone, the transcript with a single frame, and the transcript with a short sequence from the same interval. A frame can show a raised hand, whereas a sequence can show how long it stayed raised. Reporting both the events recovered and those introduced in error shows what each additional visual input contributes and costs.

\noindent\textbf{Testing Intermediate Representations.}
An intermediate representation can improve scoring by preserving a relevant relation or by making the rubric easier to apply. In SketchMind, adding a reasoning graph raised GPT-4.1's mean accuracy against expert proficiency labels from 62.9\% to 82.8\% in the single-agent setting~\cite{latif2025sketchmind}. In surgical feedback, predicted instrument, action, and tissue triplets replaced video in GPT-4o's input~\cite{nasriddinov2025generating}. A language-model judge rated fidelity to trainer comments at 2.17 out of 5 with video and 2.33 with triplets. The samples differed (reported as 1,405 and 1,364 examples, respectively), and confidence filtering yielded 2.44 on a smaller subset. Evaluating both inputs on every retained case at each confidence threshold would show whether the difference persists when case selection is held fixed.

To trace a judgment back to the observation, a detector or pretrained encoder could link relations in a drawing, the order of actions in a procedure, or interactions among participants to source regions or intervals. If a hand disappears behind an object, the representation should distinguish unobserved motion from a stationary hand. It could retain several plausible trajectories until the hand reappears. To test whether a model uses the region it cites, an evaluation could compare the effects of editing a relevant feature and making a visually similar edit elsewhere. Similar effects would suggest that the citation does not explain the judgment.

A comparison on the same cases could set end-to-end predictions against those of a fixed reasoning model given predicted relations, corrected relations, or an expert description. The corrections first fix misread relations and then add relevant relations that the original representation could not express. Presenting identical verified relations as a graph and as text tests whether structure itself aids rubric use, since both formats convey the same facts. EDU-CIRCUIT-HW~\cite{sun2026educircuithw} illustrates what can remain unresolved. Given expert transcriptions, GPT-5.1 agreed with experts on whether the student made any mistake in 89.47\% of solutions. Agreement was 74.46\% when error types and point deductions also had to match.

\noindent\textbf{Choosing the Next Observation.}
A second view may help when the arrowhead is obscured, whereas a learner's explanation may be more informative when the direction is clear and the intent is uncertain. An agent could answer, request the observation expected to reduce decision error most, or defer. A benchmark could reveal observations progressively and compare this policy with a fixed request sequence under the same budget and a baseline that makes no requests. Error, deferral, interruption time, and acquisition cost should be reported together. A question that suggests the missing relation may itself teach it. The evaluation should record what the question disclosed and assess the learner's subsequent reasoning on a separate task.

Learners' own explanations can supply the independent educational measure that mapped MFM evaluations lack (Section~\ref{sec:evidence_landscape}). To compare model families on a common construct, a task-specific system and an MFM could receive the same instructions to describe each drawing as a set of directed relations in a common format. The outcome is whether the learner correctly explains a specified relation on a parallel task completed before any feedback. Neither system receives information about that task, and educators score the explanations independently. A single predictor is trained on separate learners with parts of the descriptions randomly masked and then frozen. On held-out learners, it receives the problem alone, the problem with each system's description, or a version in which educators corrected only observation errors without seeing the explanations. For each system, comparing predictions with and without its description tests what the description adds. Comparing the original and corrected descriptions tests whether correcting observation errors improves prediction.

\FloatBarrier

\subsection{Valid, Calibrated, and Selective Assessment}
\label{sec:valid_calibrated_assessment}

\noindent\textbf{Changing the Criterion on the Same Work.}
A test of rubric use asks whether a grader responds to the same feature differently under different criteria. Larger scoring errors on responses containing images~\cite{baral2023autoscoring} and credit awarded for quotation marks without checking source use~\cite{nguyen2025providing} motivate a controlled version of the tests in Section~\ref{sec:cross_functional_synthesis}. For example, a grader could score a diagram separately for scientific accuracy and label legibility. One copy reverses an arrow, and another reduces label legibility by altering letter spacing, with the words still identifiable and all other features fixed. Before the grader is tested, educators screen each edit for unintended effects under both criteria, with exclusions reported. Only the arrow edit should affect scientific accuracy and only the spacing edit should affect legibility. The outcomes are how often scores move in the expected direction and how often they change when the criterion calls for stability.

When several cues reveal the same outcome, editing only one may underestimate the grader's reliance on that outcome. The basketball test (Section~\ref{sec:assessment}) could be extended by independently varying the explicit make-or-miss cue and the visibility of the outcome-revealing ball trajectory while preserving the movement being scored~\cite{sun2026basketball}. Executions matched on outcome could then test sensitivity to that movement. For graders that take an explicit evidence record as input, correcting only the misread feature and rescoring would show whether that error affected the score. Transferring a scorer to a new curriculum or learner population requires checking its scores against an independent measure of the intended skill.

\noindent\textbf{Calibrating Decisions and Referrals.}
Blur may call for recapture, occlusion for another view, and rubric ambiguity for adjudication. A high probability of error need not imply a large benefit from review, since reviewers may lack the same evidence. Reasonable disagreement among raters may justify a range of scores. A system could weigh each action's expected reduction in error against the cost of delay. The definition of error depends on the intended use. For a formative decision, a tutor might direct practice to a step the learner already understands. For a summative decision, a grader might incorrectly pass or fail the learner. For each use, predicted error probabilities should be compared, within risk bands, with independently adjudicated error frequencies on learners, tasks, and institutions held out of training and calibration.

In selective classification, automatic coverage is the fraction of decisions accepted without review. Selective risk is their mean loss~\cite{geifman2017selective}. Under exchangeability, a conformal prediction set can provide marginal coverage of the reference score~\cite{angelopoulos2023conformal}. That guarantee need not hold within a learner group or among automatically accepted cases. For example, suppose 90 of 100 sets contain the reference score. If the system accepts only the 20 singleton sets and all 10 misses occur among them, half of its automatic decisions are wrong.

Since reviewing referrals alone leaves errors on accepted work unobserved, a random sample of accepted submissions should also be audited, with enough cases from each learner group to compare errors and with weights that reflect unequal sampling. Across all reviewed cases, comparing original and human scores with an independent reference shows how many errors review corrects and how many it introduces. Selective risk can then be plotted against automatic coverage as the referral threshold varies. The unit of review should be chosen before the threshold. On a six-part discrete mathematics assignment, 138 of 186 part responses (74.2\%) met the unanimity rule on every criterion. Only 9 of 31 group submissions (29.0\%) qualified in full~\cite{rukkanchanunt2026grading}. Since a single referral can delay the entire grade, an evaluation could compare policies that prioritize individual decisions with policies that prioritize completing submissions. With reviewer time held fixed, including audits, the outcomes are final errors and delays by group across all submissions (Section~\ref{sec:governance}).

\subsection{Closed-Loop and Longitudinal Educational Agents}
\label{sec:closed_loop_agents}

\noindent\textbf{Predicting Performance After Help Ends.}
Two learners may submit identical diagrams after correcting an arrow, although one noticed the error independently and the other needed the tutor to name the destination. Choosing when to help and when to leave room for independent practice is the assistance dilemma~\cite{koedinger2007assistance}. Video can capture a hesitation, an abandoned movement, or a spontaneous correction that a log of submitted answers omits. To test whether these observations predict independent performance, each revision could be linked to a later attempt without a hint (Section~\ref{sec:educational_data}). Four variants of the same model are trained on that outcome, all with the task and response log. A $2\times2$ design varies access to visual observations and to the timing and content of earlier help. At a common observation cutoff, error and calibration are compared on held-out learners, especially after assisted success and spontaneous recovery. The gain from vision can then be estimated with and without the help history. A larger gain without that history is consistent with visual cues partly revealing prior assistance. Across lessons, a further test is whether the model distinguishes prompted correction, independent explanation, and application to a new problem. Whether acting on a visual cue helps is a separate question, which the experiments below address.

\noindent\textbf{Separating Timing from Content.}
A tutor can use visual information to decide when to intervene, which hint to give, or what material to show. The \CVFiveCount{l-primary-isolated} primary L records from comparisons designed to isolate vision come from one gaze-triggered tutoring experiment whose active control applied the same delivery rule to simulated mind-wandering probabilities~\cite{hutt2021breaking}. The authors' discussion reported a three-week advantage over both controls for learners with low prior knowledge in sessions with exactly one gaze-triggered intervention (Section~\ref{sec:feedback}). This pattern establishes neither pairwise contrasts nor an optimal dose.

To test timing, a trial could randomly assign learners to three schedules for the same prompts. The first adapts to the learner's response log and visual behavior. The second uses the schedule of an earlier learner at the same task stages. This \emph{yoked} comparison tests the value of adapting timing to the individual. The third uses the same timing policy as the first with the visual input withheld. Comparing the first and third conditions tests what vision adds beyond the response log. The trial should match the planned number of prompts and specify how to handle missed opportunities. To test hint selection, the schedule and menu of hints could be fixed while randomizing whether the selection policy can see images of the learner's work. In both proposed experiments, effects should be estimated by assignment across all randomized learners, with exposure reported separately, including learners who received no prompts. Varying the material itself addresses a separate question. Outside the mapped contexts, RetAssist compared vocabulary practice with and without generated images~\cite{chen2025retassist}.

\noindent\textbf{Supporting Teachers' Decisions.}
A proposed interpretation may help teachers beyond showing them where to look. To test this, teachers could be randomly assigned to review the same diagrams without annotations, with the relevant region highlighted, or with both the highlight and a proposed interpretation. Some interpretations should be wrong, to test whether teachers detect them. For reversed arrows, independently collected student explanations show how accurately teachers distinguish a misconception from a drawing slip. Decision time is also compared, and educators blind to condition rate the follow-up questions using a common rubric. A classroom trial could then compare how well students in each condition explain a new diagram without a corrective prompt.

A separate experiment could test how teacher and learner agency interact. Teachers set the goal, decide whether to offer each suggested hint, and are randomly assigned to receive editable or fixed hints. A second factor, randomized independently within each class, determines whether learners can request hints before an offer. All learners may decline. Logs of requests, edits, offers, acceptance, and sharing across conditions are examined alongside revisions for evidence of uptake. Later independent explanations are compared by assignment, accounting for clustering by teacher. The interaction would show whether the effect of letting learners request help depends on whether teachers can adapt it, although detecting it may require many teachers.

\noindent\textbf{From Individual Actions to Instructional Policies.}
In a micro-randomized trial, the tutor could randomly offer a hint or wait at eligible moments when the learner has not requested help and both actions are appropriate~\cite{klasnja2015microrandomized}. The immediate outcome could be correction within a fixed interval before further help. The primary estimate is the effect of offering a hint regardless of acceptance. Investigators could estimate how this effect varies with visual cues recorded before randomization, accounting for repeated decisions within a learner. The record for each opportunity should include eligibility, observed history, available actions, assignment probabilities, the assigned action, delivery, acceptance, and subsequent outcomes.

Each hint can change both the learner's next action and the visual cues that trigger subsequent help. Such logs can support off-policy evaluation of alternative rules~\cite{jiang2016doubly}. Actions and outcomes must be defined consistently across policies. At each decision, assignment must be randomized or free of unmeasured confounding given the recorded history. For every history the proposed policy can reach, the logging policy must give positive probability to each action the proposed policy might take. Rare actions can make estimates unstable. If a tutor always intervenes after a particular error, its logs alone cannot reveal what would have happened had it waited. To test when support can fade, a trial could compare a rule that gradually reduces proactive offers after independent success with a fixed offer schedule, keeping help available on request in both conditions.

\begin{figure}[t]
    \centering
    \includegraphics[width=\textwidth]{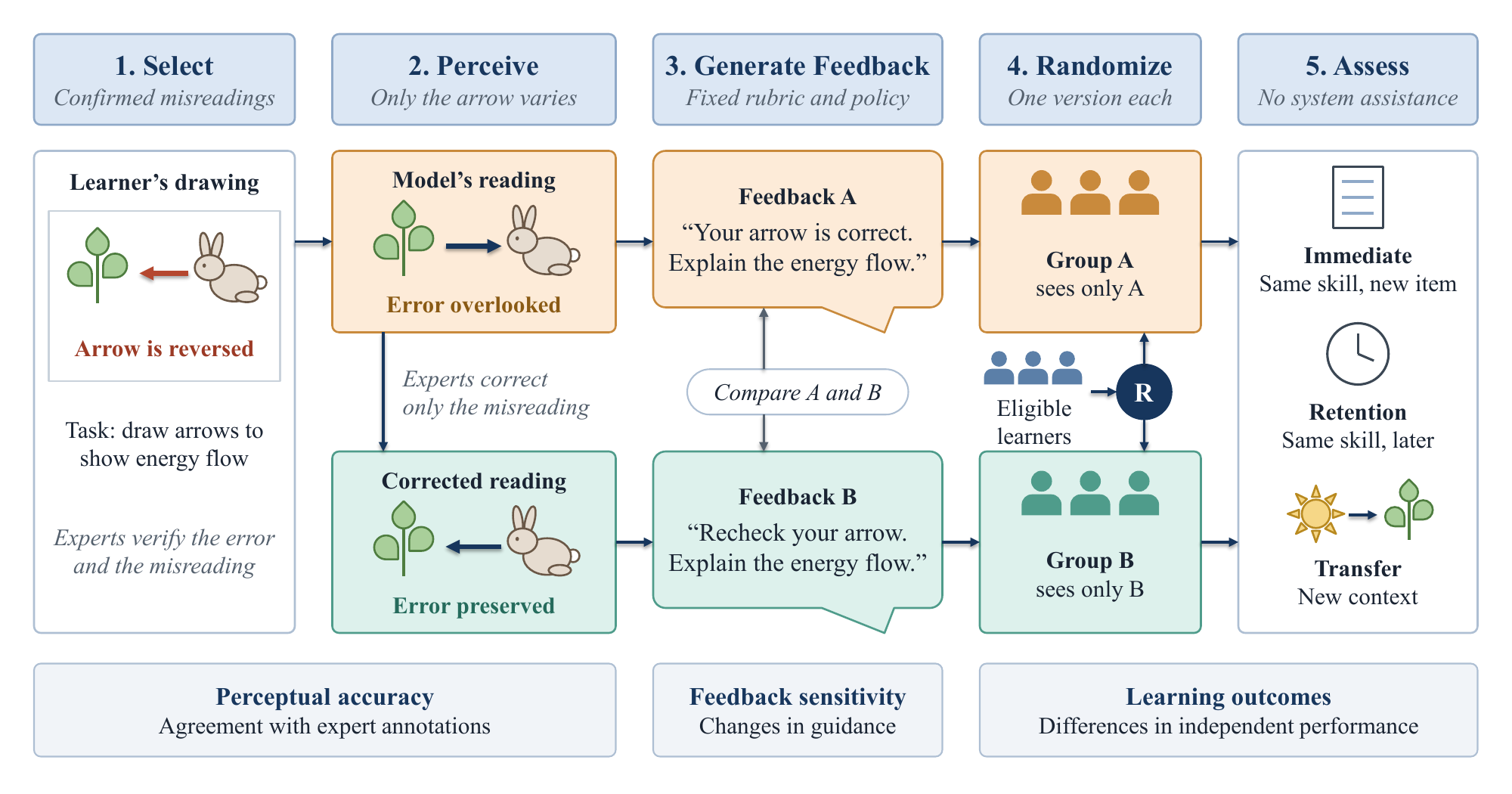}
    \caption{\textbf{Testing How a Visual Misreading Affects Feedback and Learning.}
    In a task that asks for the direction of energy flow, a learner draws the arrow from the rabbit to the plant. The model reports the opposite direction, giving a scientifically correct description that is inaccurate for the learner's work. For drawings with expert-confirmed errors and misreadings, feedback is generated from the original and corrected readings under a fixed rubric and policy, with repeated generations to measure variation unrelated to the correction. Eligible learners are randomly assigned (R) to one version, and the primary analysis includes all of them, whether or not the two versions differ. Assessments without system assistance measure immediate performance, retention, and transfer. The drawing, readings, feedback, and tasks are illustrative.}
    \label{fig:misreading_design}
\end{figure}

\noindent\textbf{Tracing a Misreading Through to Learning.}
Figure~\ref{fig:misreading_design} develops the comparison introduced at the start of this section. In the food-chain example, the model reports that the arrow points to the rabbit, a scientifically correct relation that misdescribes the student's work. Experts correct the misread arrow and leave the student's error in place. Both readings then pass through the same rubric and feedback policy. Repeated generations estimate how much feedback varies for each reading. Comparing the two distributions tests whether correcting the reading systematically changes the feedback.

For each eligible learner, the investigators would select one response per reading using a prespecified sampling rule and randomly assign the learner to receive one of the two responses. The difference in mean test scores by assignment estimates the effect of correcting the reading before generating feedback for learners whose work was misread. The analysis includes all randomized learners, even if their two responses were identical or they did not act on the feedback. A null result alone cannot establish equivalence. The value of correction across all learners also depends on how often misreadings occur. Since one group receives feedback based on a known misreading, the task should be low stakes, the protocol should undergo ethical review, and all participants should receive accurate feedback after the final test.

\noindent\textbf{Testing Retention and Transfer.}
The uncertainty about test conditions in Table~\ref{tab:learning_sensitivity} has a practical remedy. Trials should document access to the system during testing, withdraw prompts that supply the steps being assessed, and specify which tools and accommodations remain available in each condition. A concurrent comparison group and independent scoring help distinguish an intervention effect from changes in the scoring procedure. A delayed test of the practiced skill measures retention. Applying the same principle in an unfamiliar setting tests transfer, even if the task is administered immediately.

\subsection{Controllable and Equitable Educational Vision Systems}
\label{sec:controllable_equitable_systems}

\noindent\textbf{Verifying the Output Learners Receive.}
A diagram generator can reproduce every required label and attach one to the wrong structure. CAGE masks text in a programmatically rendered diagram during diffusion and then renders the labels again~\cite{kukreja2026cage}. Neither its 92.4\% label match rate nor its visual appeal score of 3.9 out of 5 measures attachment accuracy (Table~\ref{tab:within_study}). An educator could independently specify the entities, directed relations, and label attachments. A visual verifier could recover those relations from the rendered image before seeing the specification and then compare the two. Swapping arrow endpoints without changing the labels tests whether the verifier detects a consequential error that text matching misses. The same verifier could guide generation by rejecting inconsistent layouts or requesting a local repair. An evaluation could compare unconstrained generation, generation constrained by the specification, and correction after rendering on the same prompts, with educators blind to condition checking for missing and spurious relations and incorrect label attachments and recording the edits needed before use.

The intended use determines which relations a verifier should preserve. DrawSim-PD, a system outside the counted corpus, uses capability profiles to generate student-like science drawings with controlled imperfections for teacher professional development~\cite{chakma2026drawsim}. A reversed arrow that warrants correction in a worked example may be precisely the feature a teacher needs to identify in a simulated student response. Given a specification that marks the intended misconception, an evaluation should report separately how often the generator preserves it and how often it introduces unintended errors elsewhere.

\noindent\textbf{Controlling What a Sequence of Hints Reveals.}
If a learner is practicing how to orient the arrow, a hint should leave that decision open. On MMTutorBench, 11 of 12 models scored 0.12--0.44 on solution scope control without a student query~\cite{yang2025mmtutorbench}. In simulated follow-ups, GPT-5 scored higher on identifying the key insight at turn~3 than at turn~2 (0.91 versus 0.87) and lower on scope control (0.09 versus 0.18). The averages cover 82 and 168 cases, respectively, and cannot establish how individual dialogues evolved. Tracing each dialogue across turns can reveal whether, and when, individually permissible hints jointly supply the solution.

To control cumulative disclosure, a tutor could track which steps the learner has completed and what its earlier hints have revealed. The evaluation should cover both the usefulness of each hint and whether the full dialogue leaves the target step for the learner. The comparison proposed in Section~\ref{sec:evidence_landscape} could be extended by randomly assigning learners to tutors that limit disclosure per hint or across the dialogue. With the same hint menu, the study measures disclosure in each dialogue and compares, by assignment, immediate corrections and later performance on the target step without hints. Fewer immediate corrections with better later performance would favor limiting cumulative disclosure.

\noindent\textbf{Agreement Between Model and Human Judges.}
Agreement on overall quality can conceal disagreement about which details a description should include. In Experiment~3a of Sightation, the VLM judge and sighted educators gave higher overall mean ratings to the untuned 72B model than to the tuned 7B model with guided generation. Blind or low-vision educators ranked the models in the opposite order~\cite{kang2025sightation}. On diversity, the judge agreed with the sighted group alone. On succinctness, the judge favored the 72B model and both educator groups favored the 7B model. Sighted educators were asked to consult the diagrams and blind or low-vision educators to judge the text alone. To estimate how seeing the diagram affects ratings, a study could randomly vary diagram access within the sighted group. The groups could then be compared under the shared text-only condition, with agreement with model judges measured by item and criterion. The group comparison remains observational.

A test of whether expert judgments predict learning could build on the evaluations in the \CVFiveCount{form-4} mapped records on criterion-based judgments of instructional outputs (Section~\ref{sec:evidence_landscape}). For each of many diagrams, researchers select two descriptions that meet the same accessibility requirements and that a prespecified educator group and a model judge rank in opposite orders. Learners who rely on such descriptions are randomly assigned to one and asked to locate a specified relation using it. For transfer, each learner receives a new problem in an accessible format, such as a tactile diagram or a screen-reader-compatible description. The information available for solving it should be equivalent across conditions, and no format should supply the inference being tested. Differences between conditions are estimated separately for immediate access and transfer. The results would show whose ranking better predicts learning when the two disagree.

\noindent\textbf{Permitted Uses and Equitable Review.}
A representation of classroom activity can support judgments beyond the purpose agreed with participants. A study could use data collected with consent and specify in advance which inferences fall inside and outside the agreed purpose. It could compare encodings, removal of unnecessary information, and output restrictions by measuring what an evaluator can recover from both the representation and the released output. Failure to recover information in one test offers no general privacy guarantee. The authorized task should be tested on the same examples. After face blurring in a laboratory video~\cite{cui2025face}, for example, the test would be whether an observer can still judge how the student handled an instrument.

In the proctoring experiment in Section~\ref{sec:governance}, markers directed staff attention and the suspicion score influenced how much footage they reviewed~\cite{bergmans2021efficacy}. To test the effect of markers, reviewers could be randomly assigned to three conditions with the same recordings, viewing budget, and access to any other scores. One group sees no markers, a second sees markers alone, and a third sees markers linked to the source evidence and an uncertainty estimate. The materials should include false markers and missed violations, drawn from simulated or consented cases with independent reference decisions. Each reviewer should see each case once, with the same cases represented in all conditions.

On cases independently classified as false alarms before assignment, the difference in suspicion rates between the first two groups estimates the effect of displaying an erroneous marker. The contrast between the third and second groups estimates the joint effect of evidence and uncertainty information. In a second round, participants could contest decisions, with both corrections of errors and reversals of correct decisions recorded. All experimental judgments should remain separate from actual disciplinary proceedings.

Group differences can arise before review begins.
Face detection varied across skin-tone groups in
online examinations~\cite{yoderhimes2022racial}.
In surgical skill assessment, an improvement in the
lowest-performing group alone does not establish that
differences between groups narrowed~\cite{kiyasseh2023human}. Skill assessments should report errors for every group before and after review. In proctoring, evaluations should follow each group from observation through appeal and report observation coverage, false accusations, missed violations, and corrections. To estimate missed violations, independent auditors could examine random samples of both unreviewed cases and cases dismissed after review.

The reversed arrow illustrates the \emph{capability--validity gap}. A model can describe and score the error correctly and still reveal the answer in its first hint. A stronger test follows the teacher's choice of prompt through to the learner's unaided explanation of a new, accessible diagram.

%% file: sec/07_conclusion.tex
\section{Conclusion}
\label{sec:conclusion}

MFMs expand the range of educational functions that a single
vision system can perform. The same model can interpret a
student's diagram, assign credit, and offer a hint that changes
what the student does next. Each decision depends on what the
model observed, and each intervention can change the evidence
available for evaluating earlier predictions and later decisions. Seven lessons
emerge from this survey of 308 studies.

\begin{itemize}[leftmargin=1.5em, labelsep=0.5em, itemsep=2pt, parsep=0pt, topsep=2pt]

    \item[$\diamond$] \textbf{A learner's error can be the evidence a tutor needs.}
    Across 4 VLMs, 29--35\% of incorrect answers to selected
    content-description questions about erroneous work matched
    the majority reference answer for correct work on the same
    problem~\cite{lucy2026aftermath}. Although the mechanism
    remains unclear, describing the expected solution in place
    of the learner's work can erase the distinction a tutor needs. Descriptions
    should therefore be judged by whether they preserve the
    details that separate different paths to the same wrong answer.

    \item[$\diamond$] \textbf{Higher accuracy need not reflect finer observation.}
    With GPT-4.1 held fixed, adding a reasoning graph in
    SketchMind increased single-agent accuracy against expert
    proficiency labels by 19.9 percentage
    points~\cite{latif2025sketchmind}. The gain could reflect
    better preservation of visual details, more consistent
    application of the rubric, or both. Presenting the same verified facts
    as a graph and as text would test whether the format helps the
    scorer apply the rubric. Comparing the graph with the drawing
    would reveal which details the graph preserves.

    \item[$\diamond$] \textbf{Validity findings depend on which risks researchers test.}
    Under our coding rules, all \CVFiveCount{challenging-threat} challenging validity
    findings in the map concerned group differences in error
    or construct-irrelevant influences. Expert judgments of
    instructional outputs accounted for \CVFiveCount{mfm-expert}
    of \CVFiveCount{family-mfm} MFM validity records and all
    \CVFiveCount{mfm-supporting} supporting MFM findings.
    No MFM record on feedback or content generation tested
    group differences in error or construct-irrelevant
    influences. The tests that exposed weaknesses in scoring
    can be extended to the feedback and materials that
    MFMs generate.

    \item[$\diamond$] \textbf{Agreement alone cannot validate a rating criterion.}
    In Sightation, the model judge and sighted educators ranked
    descriptions alike on diversity, while blind or low-vision
    educators, who judged the text without the diagrams, reversed
    the ranking~\cite{kang2025sightation}. A judge can thus agree
    with one panel and still miss what another group values.
    Ratings become more informative when they are checked against
    whether learners can recover a diagram's key relation from
    its description.

    \item[$\diamond$] \textbf{A coherent hint can reveal too much.}
    On MMTutorBench, which supplies frames from instructional
    videos without a student query, a model judge gave coherence
    scores of 0.68--0.97 across 12 models, yet 11 scored at most 0.44
    on solution scope control~\cite{yang2025mmtutorbench}.
    Even when each hint leaves part of the solution open,
    successive hints may collectively reveal the step a
    learner needs to practice. Disclosure is a property of the
    whole dialogue and should be evaluated together with learners'
    later performance on that step.

    \item[$\diamond$] \textbf{A tutoring benefit can leave vision's contribution unclear.}
    None of the \CVFiveCount{l-inclusive-n} mapped learning
    outcome records tested transfer. Of the
    \CVFiveCount{l-primary-n} with procedures indicating
    unassisted assessment, \CVFiveCount{primary-system} concerned
    complete systems and \CVFiveCount{l-primary-isolated}
    came from one experiment designed to isolate the
    contribution of gaze-based timing~\cite{hutt2021breaking}.
    A cue that predicts difficulty may have little value for
    deciding when to intervene. Evaluating that decision requires
    comparing intervention policies on subsequent independent
    performance.

    \item[$\diamond$] \textbf{Automation rates can hide the burden of review.}
    In discrete mathematics, 74.2\% of individual homework
    parts qualified for automatic acceptance, yet only 9 of
    31 complete six-part submissions qualified in
    full~\cite{rukkanchanunt2026grading}. In online proctoring,
    face detection covered
    78\%, 87\%, and 92\% of exam time in darker, medium, and
    lighter skin-tone groups,
    respectively~\cite{yoderhimes2022racial}, a disparity that
    arises before any human review. Errors and delays should be
    reported by learner group before and after review.

\end{itemize}

The visual information needed to recognize an error, the
information needed to explain it, and the information a
learner should receive to overcome it can differ even for
the same piece of work. The intended learning goal helps
determine which distinctions matter and which forms of
support preserve the learner's opportunity to reason
independently. Teachers and learners should also be able
to contest the judgments that guide that support.

Our search was nonexhaustive, and we prioritized studies
likely to report validity or learning outcomes. We examined the source text
for 156 studies, with some examinations limited to selected
sections or incomplete extracts. The resulting counts
describe the evidence we identified and depend on our
coding rules (Section~\ref{sec:evidence_landscape}).
They do not estimate how common particular findings are
in the wider literature.

The \emph{capability--validity gap} is claim-specific.
A well-supported interpretation of a learner's difficulty
can still lead to ineffective feedback, and a helpful hint
can follow a mistaken interpretation. The experiments in
Section~\ref{sec:research_agenda} examine when additional
visual information changes instructional decisions and
helps teachers and learners choose appropriate support.
The educational value of a vision system ultimately depends
on which decisions its observations improve and what
learners can subsequently accomplish on their own.

\paragraph*{Use of Generative AI.}
ChatGPT (OpenAI) and Claude (Anthropic) assisted with
literature screening, study classification, evidence
extraction, source checks, and consistency checks. We used Claude through the
web application (\texttt{claude.ai}) and Claude Code.
The authors take responsibility for the review methods,
interpretation of the evidence, and the final manuscript.

%% file: sec/08_appendix.tex
\clearpage
\appendix

\expandafter\def\csname CVFiveCount:active-entries\endcsname{200}
\expandafter\def\csname CVFiveCount:active-study-ids\endcsname{139}
\expandafter\def\csname CVFiveCount:active-c\endcsname{118}
\expandafter\def\csname CVFiveCount:active-other\endcsname{8}
\expandafter\def\csname CVFiveCount:app-frame\endcsname{371}
\expandafter\def\csname CVFiveCount:app-audit-uncertain\endcsname{4}
\expandafter\def\csname CVFiveCount:app-audit-cases\endcsname{6}
\expandafter\def\csname CVFiveCount:app-out-frame-l\endcsname{7}
\expandafter\def\csname CVFiveCount:app-out-frame-studies\endcsname{3}
\expandafter\def\csname CVFiveCount:app-informal-l\endcsname{4}
\expandafter\def\csname CVFiveCount:app-held-in-frame\endcsname{19}

\counterwithin{table}{section}
\renewcommand{\thetable}{\thesection\arabic{table}}

\counterwithin{figure}{section}
\renewcommand{\thefigure}{\thesection\arabic{figure}}

\section{Literature Retrieval and Screening}
\label{app:search_coverage}

\subsection{Sources and Construction of the Candidate Frame}

The narrative baseline comprised 347 primary references collected in June and July 2026 from sources including Google Scholar. The original queries, result rankings, and individual screening decisions are unavailable, and the baseline search and selection cannot be reproduced. A targeted update in December 2026 added 24 candidates, giving a frame of 371 candidate studies. We count multiple reports of a study once and keep review articles in a separate corpus.

Four supplementary lists provided 109 entries before deduplication and
eligibility assessment, comprising 20 from Wang and
Wu~\cite{wang2026physicaleducation}, 18 from He
\etal~\cite{he2026realtimefeedback}, 42 from Tian~\cite{tian2026vision},
and 29 from the CV4Edu workshop at CVPR 2026. We did not screen these lists
in full or add them to the candidate count. On 12 December 2026, five pilot web queries restricted to \texttt{eric.ed.gov} helped identify candidates. They covered publicly indexed pages without systematically recording search depth and did not constitute a search of the ERIC database. The overall search did not systematically cover validity and learning outcomes across all combinations of the five mapped contexts and six functions. The corpus cannot establish how common such evidence is in the field.

\subsection{Evidence-Oriented Screening and Omission Audit}

\noindent\textbf{Sampling Frame.}
The initial extraction prioritized studies likely to report educational validity (V) or learning outcomes (L) and yielded 79 entries for 61 studies. A later eligibility decision moved one of the 61 outside the frame (NC02). Of the 240 other studies included at the time, 219 fell within the five mapped contexts. The audit drew a simple random sample of 30 of these 219 studies without replacement, using the Python call \texttt{random.Random(2026121203).sample(ids, 30)}, where \texttt{ids} contains the 219 identifiers in ascending numerical order of the nonempty \texttt{sampling\_position} values in \texttt{screening.tsv}.

\noindent\textbf{Examination and Revision.}
For 22 reports from arXiv or PubMed Central, the audit used 15 groups of evaluation terms to locate relevant passages and examined the surrounding sections. It covered the other 8 reports in full using publisher PDFs. Targeted examination can miss evaluations described in supplementary material or under unfamiliar terms, and preprints can differ from published reports.

The initial examination identified 4 studies with potential V or L evidence. Follow-up on one report (B480) and the supplementary screening pass (B239) raised the count to 6 (4 V and 2 L). The revised audit therefore incorporates information from screening and cannot serve as an independent test of screening accuracy.

Table~\ref{tab:appendix_audit} preserves the definitions used at the time of the audit. Three V cases (B367, B480, and B239) were then classified as narrow. One of them, a comparison of errors across small learner groups (B367), now falls under Form~2 (Appendix~\ref{app:evidence_coding}). The intervals describe uncertainty under a binomial model conditional on the recorded assessments. They do not account for classification errors or omissions during examination and cannot bound the omission rate in the current corpus.

\begin{table}[!htbp]
    \centering
    \caption{\textbf{Sensitivity of the Historical Omission Audit to the Evidence Definition.}
    Each row applies a different rule to the same 30 studies sampled from the 219 in mapped contexts outside the initial extraction. We report exact two-sided 95\% binomial confidence intervals (CIs) using the Clopper--Pearson method.}
    \label{tab:appendix_audit}
    \begingroup
    \small
    \setlength{\tabcolsep}{4pt}
    \renewcommand{\arraystretch}{1.13}
    \renewcommand{\tabularxcolumn}[1]{m{#1}}
    \definecolor{CVAuditSummary}{HTML}{F1F4F6}
    \definecolor{CVAuditRule}{gray}{0.85}
    \setlength{\arrayrulewidth}{0.25pt}
    \newcommand{\CVAuditRowRule}{%
        \arrayrulecolor{CVAuditRule}\hline
        \arrayrulecolor{black}%
    }
    \begin{tabularx}{\linewidth}{
        @{}
        >{\raggedright\arraybackslash}X
        >{\centering\arraybackslash}m{0.13\linewidth}
        >{\centering\arraybackslash}m{0.13\linewidth}
        >{\centering\arraybackslash}m{0.21\linewidth}
        @{}
    }
        \toprule
        \centering\arraybackslash\textbf{Audit Criterion} &
        \textbf{Studies} &
        \textbf{Percent} &
        \textbf{95\% CI (\%)} \\
        \midrule

        \rowcolor{CVAuditSummary}
        \textbf{Any candidate V or L evidence} &
        6/30 &
        20.0 &
        7.7--38.6 \\
        \CVAuditRowRule

        Excluding the response format analysis (B239) &
        5/30 &
        16.7 &
        5.6--34.7 \\
        \CVAuditRowRule

        Excluding all 3 V cases then coded as narrow &
        3/30 &
        10.0 &
        2.1--26.5 \\
        \CVAuditRowRule

        L only &
        2/30 &
        6.7 &
        0.8--22.1 \\

        \bottomrule
    \end{tabularx}
    \endgroup
\end{table}

\noindent\textbf{Evidence Screening.}
Screening covered all 240 studies outside the initial extraction in two passes. The first pass used titles, venues, and abstracts for 167 studies without access to audit results or prior evidence labels. The supplementary pass covered the 73 studies with no abstract on file. It drew on substitute descriptions and had access to the audit results. These differences preclude a direct comparison of accuracy across passes.

Both passes sought indications of independent educational measures, analyses of constructs or group differences, criterion-based judgments of instructional outputs, and assessments of learning after system use. The combined labels were 15 V candidates, 6 L candidates, 47 studies with uncertain V or L evidence, 171 technical-only studies, and 1 eligibility review. A \emph{technical-only} label means that the available description indicated only technical evaluations. The full report may contain evaluations that the abstract omits.

\noindent\textbf{What the Audit Can Establish.}
Of the \CVFiveCount{app-audit-cases} audited studies with candidate evidence, \CVFiveCount{app-audit-uncertain} had received an uncertain screening label. These included both studies with learning outcomes (B366 in the primary analysis and B429 in the inclusive analysis). Follow-up restricted to studies explicitly flagged as V or L candidates would have missed both.

The audit found no V or L evidence in any of the 20 sampled studies labeled technical-only. The first pass assigned 17 of these labels without access to the audit results, and the exact two-sided 95\% binomial confidence interval for this subset (0/17) was 0--19.5\%. Of the 151 unaudited studies labeled technical-only, 108 were in the audit frame with first-pass labels, 29 were in the frame with supplementary labels, and 14 lay outside it. The interval pertains only to first-pass labels in the mapped contexts and cannot be extended to all 151.

\subsection{Corpus Disposition and Examination Coverage}

Table~\ref{tab:appendix_coverage} separates study eligibility from examination of source text. Documented examinations ranged from complete reports to selected sections and incomplete extracts. Among the 308 included studies, 156 had documented source examinations. The remaining 152 comprise the 151 unaudited studies labeled technical-only and 1 study classified from its bibliographic record (N019). We also examined four candidates outside the frame. Three contributed candidate L records (NC02--NC04, Table~\ref{tab:appendix_out_register}), and one evaluated gaze detection in collaborative learning videos (NC05~\cite{zhou2023automated}). None contributes to the corpus or the evidence map.

\begin{table}[!htbp]
    \centering
    \caption{\textbf{Study Eligibility and Coverage of Source Examination.}
    The last column counts studies with any documented examination of source text, including partial examinations. The dash marks studies transferred to the separate review corpus.}
    \label{tab:appendix_coverage}
    \begingroup
    \small
    \setlength{\tabcolsep}{4pt}
    \renewcommand{\arraystretch}{1.13}
    \renewcommand{\tabularxcolumn}[1]{m{#1}}
    \definecolor{CVCoverageSummary}{HTML}{F1F4F6}
    \definecolor{CVCoverageRule}{gray}{0.85}
    \setlength{\arrayrulewidth}{0.25pt}
    \newcommand{\CVCoverageRowRule}{%
        \arrayrulecolor{CVCoverageRule}\hline
        \arrayrulecolor{black}%
    }
    \begin{tabularx}{\linewidth}{
        @{}
        >{\raggedright\arraybackslash}m{0.45\linewidth}
        >{\centering\arraybackslash}m{0.18\linewidth}
        >{\centering\arraybackslash}X
        @{}
    }
        \toprule
        \centering\arraybackslash\textbf{Disposition} &
        \textbf{Studies} &
        \textbf{Source Text Examined} \\
        \midrule
        Included & 308 & 156 \\
        \CVCoverageRowRule
        Excluded & 55 & 40 \\
        \CVCoverageRowRule
        Eligibility not established & 5 & 3 \\
        \CVCoverageRowRule
        Transferred to review corpus & 3 & -- \\
        \midrule
        \rowcolor{CVCoverageSummary}
        \textbf{Candidate frame} & \textbf{371} & \textbf{199} \\
        \CVCoverageRowRule
        Additional candidates outside frame & 4 & 4 \\
        \bottomrule
    \end{tabularx}
    \endgroup
\end{table}

\section{Corpus Classification and Coding Protocol}
\label{app:corpus_coding}

\subsection{Eligibility and Source Type}

A primary study must meet all three eligibility criteria. An educational aim alone cannot establish that vision contributed to the task. A visual method alone cannot establish its educational relevance.

\begin{enumerate}
\item \textbf{Educational Relevance.} The study specifies an educational use or documents how a method or resource supports a specific educational task. Without this connection, clinical screening or diagnosis, generic human-state prediction, general-purpose assistive technology, and generic sign recognition fall outside the scope of the survey.

\item \textbf{Visual Relevance.} Analyzing or generating visual representations must contribute substantively to the task. These representations include image-derived signals and three-dimensional geometry. Studies may use existing visual detectors or measurements derived from images, even when the research contribution lies elsewhere. Studies based solely on audio, text, nonvisual sensors, or interaction logs are ineligible. Display alone is insufficient. We exclude systems that use vision solely for localization, anchoring, or marker recognition in augmented reality and systems limited to fixed-rule rendering of human-authored specifications. Recognizing educational content, learners' actions, or their work can qualify when the recognition contributes to the educational task.

\item \textbf{Research Contribution.} The study contributes a method, system, dataset, benchmark, or empirical investigation. Surveys, meta-analyses, and perspectives belong to the separate review corpus. We exclude studies supported only by retracted or withdrawn reports and studies whose authors identify the relevant results as irreproducible, unless a documented correction resolves the concern.
\end{enumerate}

\noindent\textbf{Publication Status.}
The register dated 13 December 2026 recorded a DOI or an arXiv identifier for 286 of the 308 included studies. It recorded no notices of retraction, withdrawal, correction, or expression of concern for the 201 DOIs checked through Crossref. A subsequent check found one withdrawal among the 89 arXiv records, that of AutoOEP (B469, \href{https://arxiv.org/abs/2509.10887}{2509.10887}). We exclude that report and retain the study on the basis of a separate, non-archival workshop abstract~\cite{naveen2025autooep}. Removing the study would lower the corpus total to 307 and leave the evidence map unchanged. Six studies appeared in both sources, giving 284 distinct studies with a status check. Of the remaining 24 studies, 2 had DataCite DOIs for which retraction status was not checked (B201 and B239), and 22 had neither a DOI nor an arXiv identifier in the register.

\noindent\textbf{Source Type.}
An \emph{education-directed study} specifies an intended educational use through its data, task design, or evaluation criteria. This use may concern learning, instruction, assessment, or an institutional decision. An \emph{enabling technical resource} supports a specific educational task without operationalizing that use. The connection may rest on educational materials, annotations of skills or procedures aligned with the task, or documented use of the resource as a dataset or benchmark in an eligible educational study. For example, a study that demonstrates a dance tutorial interface and evaluates only generic dance-form classification contributes an enabling technical resource. Neither designation establishes educational validity.

\subsection{Study-Level Taxonomy}
\label{app:taxonomy_coding}

When several categories apply, the principal educational claim determines the study's primary context and primary function. A study may receive multiple labels for the visual information it uses or generates. Table~\ref{tab:appendix_taxonomy} gives the assignment rules for the categories in Figure~\ref{fig:taxonomy}. Within a study, each evidence record takes the function evaluated in that analysis, which may differ from the study's primary function.

\begingroup
\small
\setlength{\tabcolsep}{4pt}
\renewcommand{\arraystretch}{1.13}

\setlength{\LTleft}{0pt}
\setlength{\LTright}{0pt}
\setlength{\LTcapwidth}{\linewidth}

\definecolor{CVTaxDefGroup}{HTML}{E7EDF2}
\definecolor{CVTaxDefRule}{gray}{0.85}

\setlength{\arrayrulewidth}{0.25pt}
\newcommand{\CVAppTaxDefRowRule}{%
    \arrayrulecolor{CVTaxDefRule}\hline
    \arrayrulecolor{black}%
}

\begin{longtable}{
    @{}
    >{\raggedright\arraybackslash}m{0.31\linewidth}
    >{\raggedright\arraybackslash}m{\dimexpr\linewidth-0.31\linewidth-2\tabcolsep\relax}
    @{}
}
    \caption{\textbf{Operational Definitions of the Three-Axis Taxonomy for Computer Vision in Education.}
    Each study receives one primary context and one primary function. Multiple labels may apply to the visual information used or generated. Each record is coded by the function evaluated. Examples illustrate the categories without defining additional subcategories.}
    \label{tab:appendix_taxonomy}\\

    \toprule
    \centering\arraybackslash\textbf{Category} &
    \centering\arraybackslash\textbf{Assignment Criterion} \\
    \midrule
    \endfirsthead

    \toprule
    \centering\arraybackslash\textbf{Category} &
    \centering\arraybackslash\textbf{Assignment Criterion} \\
    \midrule
    \endhead

    \bottomrule
    \endfoot

    \rowcolor{CVTaxDefGroup}[0pt][0pt]
    \multicolumn{2}{@{}l}{%
        \textbf{\textit{Axis I. Educational Context (One Primary Label)}}
    } \\*

    Classroom learning and teaching &
    Organized instruction, participation, learner interactions, or teaching practice in face-to-face, online, or hybrid settings. \\
    \CVAppTaxDefRowRule

    Student work &
    Learner-produced artifacts, including drawings, written responses, and computer-aided design (CAD) models, from instruction, training, or assessment. \\
    \CVAppTaxDefRowRule

    Embodied and procedural skills &
    Execution of physical or procedural tasks in clinical practice, laboratories, sports, vocational training, or the arts. \\
    \CVAppTaxDefRowRule

    Accessibility and inclusive learning &
    Access to materials, participation, or instruction for learners with specific access or communication needs. Diagnosis alone is insufficient. \\
    \CVAppTaxDefRowRule

    Educational content &
    Analysis, reasoning, production, or transformation focused on educational materials, with no principal claim about a particular learner's performance. \\
    \CVAppTaxDefRowRule

    Informal learning &
    Self-directed, everyday, or other informally organized learning. Neither the location nor the device determines this assignment. \\
    \CVAppTaxDefRowRule

    Educational administration, safety, and governance &
    Institutional uses of vision for attendance, examination integrity, safety, or related governance decisions. \\

    \midrule

    \rowcolor{CVTaxDefGroup}[0pt][0pt]
    \multicolumn{2}{@{}l}{%
        \textbf{\textit{Axis II. Visual Information (Multiple Labels Permitted)}}
    } \\*

    Human and behavioral signals &
    An individual's appearance, facial behavior, gaze, posture, or gestures. \\
    \CVAppTaxDefRowRule

    Social and interaction signals &
    Relations between people, including gaze exchanges, interpersonal spatial relations, and coordinated behavior. \\
    \CVAppTaxDefRowRule

    Student-produced visual artifacts &
    Learners' handwriting, diagrams, sketches, and three-dimensional designs. \\
    \CVAppTaxDefRowRule

    Embodied and procedural action signals &
    Movement trajectories, object manipulation, and sequences of steps in task execution. \\
    \CVAppTaxDefRowRule

    Environmental and instructional context signals &
    Scene information, materials, objects, and equipment that provide context for educational activity, including instructional materials analyzed in their own right. \\
    \CVAppTaxDefRowRule

    Generated and transformed visual content &
    Visual material that the system produces or transforms, including diagrams, animations, and adapted instructional representations. \\

    \midrule

    \rowcolor{CVTaxDefGroup}[0pt][0pt]
    \multicolumn{2}{@{}l}{%
        \textbf{\textit{Axis III. Educational Function (One Primary Label per Study)}}
    } \\*

    Perception &
    Detection, localization, tracking, or estimation of observable entities, actions, and events, including gaze direction, posture, and procedural steps. \\
    \CVAppTaxDefRowRule

    Interpretation &
    Inference about an educationally meaningful state or relation, such as engagement, attention, confusion, collaboration, or the pedagogical meaning of an action. \\
    \CVAppTaxDefRowRule

    Assessment &
    Application of specified criteria to judge student work, skill execution, or teaching practice for an educational purpose. \\
    \CVAppTaxDefRowRule

    Feedback and interaction &
    Selection or delivery of instructional guidance, including support for learners or educators in choosing that guidance. \\
    \CVAppTaxDefRowRule

    Content understanding &
    Analysis of educational materials by a model, including answering questions, solving problems, or interpreting diagrams and lectures. \\
    \CVAppTaxDefRowRule

    Content generation &
    Generation or transformation of instructional material when the material itself is the principal contribution. \\
    \CVAppTaxDefRowRule

    Institutional decisions and governance &
    Support for institutional decisions about attendance, proctoring, safety, or other aspects of governance. \\

\end{longtable}
\endgroup

\noindent\textbf{Context and Visual Information.}
Online tutoring within a formal course belongs to \emph{classroom learning and teaching}. Independent, self-directed study on the same platform may qualify as \emph{informal learning}. Converting a diagram to a tactile graphic to meet a blind learner's access needs places the study in \emph{accessibility and inclusive learning}. The tactile graphic also qualifies as \emph{generated and transformed visual content} on Axis~II. Tutoring studies belong to \emph{educational content} when the central visual input is instructional material or a presented problem and to \emph{student work} when it is a learner's own attempt.

\noindent\textbf{Educational Function.}
Recognizing a procedural step is \emph{perception}. Detecting a violation of a procedural requirement or judging whether a learner performed the step correctly is \emph{assessment}. A classroom observation code can describe visible behavior (\emph{perception}), infer its pedagogical meaning (\emph{interpretation}), or rate teaching quality (\emph{assessment}). A benchmark that tests a model's solution to a textbook problem evaluates \emph{content understanding}. Evaluating a learner's solution falls under \emph{assessment}. Judging a learner's drawing remains \emph{assessment} whether the judgment informs a grade or a follow-up question. An evaluation of the choice of follow-up question concerns \emph{feedback and interaction}. A study of the quality of a generated diagram concerns \emph{content generation}. A study of how that diagram guides a learner in correcting an error concerns \emph{feedback and interaction}.

\subsection{Provenance, Reconciliation, and Unassigned Labels}

\noindent\textbf{Classification Passes.}
We conducted two model-based classification passes
separately from the evidence screening described in
Appendix~\ref{app:search_coverage}. The records do not document a uniform set of inputs for the first pass. The second used the title, venue, and year, supplemented where available by the manuscript's description of the study and an abstract from arXiv or Crossref. It used neither full texts nor the first-pass labels. The companion archive retains the context, function, and visual information labels from both passes where available, together with the primary context and function assigned after applying the rules for boundary cases. Neither the study classifications nor the evidence
records underwent independent double coding.

\noindent\textbf{Source Type and Eligibility.}
We assign a source type when the two passes agree on a designation or an explicit rule resolves the case. Of the 308 included studies, 128 are education-directed studies and 50 are enabling technical resources. The other 130 have no assigned source type. Another 5 candidates outside the 308 lacked sufficient information to establish eligibility. They comprise 2 studies of play-therapy data, 1 sign-language dataset without a specified educational use, and 2 studies assessed from bibliographic records alone.

\noindent\textbf{Agreement on Taxonomy Labels.}
The two passes agreed on the primary context for 295 of the 308 studies and on the primary function for 276. For the 305 studies with labels for visual information from both passes, the sets of labels matched for 218 and differed for 87, irrespective of label order. The remaining 3 studies (B450, B451, and B476) lacked second-pass labels. These comparisons measure consistency across passes.
Given the discrepancies in visual information labels,
we do not report frequencies for this axis.


\paragraph{Source Checks.}
Source examinations varied in depth. For a subset of
71 complete reports, we examined 49 arXiv versions and
22 publisher PDFs. A separate check of the 49 arXiv
versions located all 113 tested phrases on the reported
pages and matched 1,827 of 1,829 distinct extracted
numerical values to the PDF text. The remaining two
values appear only in a figure. We checked all 74 records
(42 V and 32 candidate L) against their original sources,
including the reported results, experimental conditions,
and associated qualifications.

\Needspace{7\baselineskip}
\section{Evidence Extraction and Evaluation Criteria}
\label{app:evidence_coding}

\subsection{Evidence Categories and Units of Analysis}

The taxonomy describes the study, while the claim tested in each evaluation determines its evidence category (Table~\ref{tab:appendix_evidence_units}). For example, a scoring study can ask how often a model reproduces teachers' scores (C), whether its errors vary with handwriting after accounting for the quality of the answer (V), and whether students who receive its feedback do better on a subsequent test (L). These categories are non-hierarchical. Records from the same study can be statistically dependent. The evidence map covers V and L. We extracted C selectively for the technical synthesis in Section~\ref{sec:capability_validity}. Counts of C evaluations therefore provide no denominator for estimating how often studies examined educational validity or learning.

\begin{table}[!htbp]
    \centering
    \caption{\textbf{Evidence Categories and Their Recording Units.}
    A single record can summarize several related results, and one experiment can contribute several records.}
    \label{tab:appendix_evidence_units}
    \begingroup
    \small
    \setlength{\tabcolsep}{4pt}
    \renewcommand{\arraystretch}{1.13}
    \renewcommand{\tabularxcolumn}[1]{m{#1}}
    \definecolor{CVEvidenceGroup}{HTML}{E7EDF2}
    \definecolor{CVEvidenceRule}{gray}{0.85}
    \setlength{\arrayrulewidth}{0.25pt}
    \newcommand{\CVEvidenceRowRule}{%
        \arrayrulecolor{CVEvidenceRule}\hline
        \arrayrulecolor{black}%
    }
    \begin{tabularx}{\linewidth}{
        @{}
        >{\raggedright\arraybackslash}m{0.23\linewidth}
        >{\raggedright\arraybackslash}X
        >{\raggedright\arraybackslash}m{0.31\linewidth}
        @{}
    }
        \toprule
        \centering\arraybackslash\textbf{Category} &
        \centering\arraybackslash\textbf{Qualifying Evaluation} &
        \centering\arraybackslash\textbf{Recording Unit} \\
        \midrule

        \cellcolor{CVEvidenceGroup}
        \textbf{\textit{C. Technical capability}} &
        An evaluation measures performance on a specified computational task against reference labels or a task-specific criterion. &
        Study $\times$ principal computational evaluation. \\
        \CVEvidenceRowRule

        \cellcolor{CVEvidenceGroup}
        \textbf{\textit{V. Educational validity}} &
        An evaluation tests whether an output supports an educational interpretation or judgment, including whether generated feedback or materials meet identifiable instructional criteria. Evidence must extend beyond overall agreement with reference labels on the same material. &
        Study $\times$ validation question $\times$ validation target. \\
        \CVEvidenceRowRule

        \cellcolor{CVEvidenceGroup}
        \textbf{\textit{L. Learning outcomes}} &
        An evaluation assesses knowledge, skill, or instructional competence after system use. We code the availability of system assistance during assessment separately. &
        Independent experiment $\times$ comparison category $\times$ outcome timing. \\
        \bottomrule
    \end{tabularx}
    \endgroup
\end{table}

\noindent\textbf{When to Split a Record.}
For C, we combine metrics and technical breakdowns of the same principal task. A record can identify a second function. Distinct principal tasks receive separate records. For V, we combine repeated analyses of the same validation question and target within a study, retaining the designs and results. A change in either the question or the target creates a new record. For L, we combine outcomes and pairwise contrasts from the same experiment if they share a comparison category and assessment timing. For example, two subscores on one immediate test can share a record. A retention test three weeks later adds a record without adding an independent experiment.

\noindent\textbf{What Qualifies as Evidence.}
Overall agreement with expert scores on the same material can contribute to a validity argument. We code that comparison alone as C. Classification against engagement labels, generalization across datasets, and technical robustness also usually qualify as C. We record usability, satisfaction, preference, perceived learning, and demonstrations without an empirical reference separately. Qualitative V evidence requires a stated procedure for examining an educational interpretation or judgment, including the suitability of an instructional output against an identifiable criterion. We do not credit a system with an evaluation cited from an earlier report.

\subsection{Coding Educational Validity}

We distinguish five forms of validity evidence by the validation question each analysis addresses (Table~\ref{tab:appendix_v_forms}). The forms reflect the evaluations encountered in this review. In the terminology of the \emph{Standards for Educational and Psychological Testing}~\cite{aera2014standards}, the independent-measure and known-groups analyses examine relations to other variables. Comparisons of errors across groups address comparability, while tests of irrelevant influences probe potential sources of construct-irrelevant variance. We extend the review to expert judgments of instructional outputs. These judgments address whether feedback or materials meet an identifiable instructional criterion. A favorable rating alone establishes neither the validity of an interpretation of learner performance nor an effect on learning. Several sources of evidence can bear on a single interpretation or use~\cite{messick1995validity,kane2013validating}.

\begin{table}[!htbp]
    \centering
    \caption{\textbf{Five Validation Questions and Their Coding Rules.}
    An analysis may reuse the reference labels from a technical evaluation if it tests a distinct educational claim.}
    \label{tab:appendix_v_forms}
    \begingroup
    \small
    \setlength{\tabcolsep}{4pt}
    \renewcommand{\arraystretch}{1.13}
    \renewcommand{\tabularxcolumn}[1]{m{#1}}
    \definecolor{CVValidFormGroup}{HTML}{E7EDF2}
    \definecolor{CVValidFormRule}{gray}{0.85}
    \setlength{\arrayrulewidth}{0.25pt}
    \newcommand{\CVValidFormRowRule}{%
        \arrayrulecolor{CVValidFormRule}\hline
        \arrayrulecolor{black}%
    }
    \begin{tabularx}{\linewidth}{
        @{}
        >{\raggedright\arraybackslash}m{0.28\linewidth}
        >{\raggedright\arraybackslash}X
        @{}
    }
        \toprule
        \centering\arraybackslash\textbf{Form} &
        \centering\arraybackslash\textbf{Decision Rule} \\
        \midrule

        \cellcolor{CVValidFormGroup}
        \textbf{\textit{1. Relations to independent measures}} &
        Relates an output to a separately collected educational measure, such as comprehension or classroom practice. An association alone establishes neither causality nor the identity of the construct measured. \\
        \CVValidFormRowRule

        \cellcolor{CVValidFormGroup}
        \textbf{\textit{2. Group differences in error}} &
        Compares measurement or scoring errors across learner or response groups. Breakdowns by object size, resolution, or camera distance remain C unless they address an educational measurement question. \\
        \CVValidFormRowRule

        \cellcolor{CVValidFormGroup}
        \textbf{\textit{3. Construct-irrelevant influences}} &
        Tests whether a feature outside the intended criterion influences the output, as when handwriting affects a science score. A structural analysis assigned to this form is discussed in Appendix~\ref{app:map_construction}. \\
        \CVValidFormRowRule

        \cellcolor{CVValidFormGroup}
        \textbf{\textit{4. Judgments of instructional outputs}} &
        Teachers or other domain experts judge generated materials or feedback against an identifiable instructional criterion. A model's score, a preference rating without a stated criterion, or usability alone does not qualify. We flag partly specified criteria and overlap with usability (Appendix~\ref{app:map_construction}). \\
        \CVValidFormRowRule

        \cellcolor{CVValidFormGroup}
        \textbf{\textit{5. Known-groups comparisons}} &
        Compares outputs across educationally relevant groups defined independently of the output. Group membership can serve as neither training target nor reference label. Predicting group membership is C. Comparing errors across skill levels is Form~2. \\

        \bottomrule
    \end{tabularx}
    \endgroup
\end{table}

\noindent\textbf{Validation Target.}
Only analyses of \emph{model outputs} qualify for the validity portion of the evidence map. A subgroup error analysis can qualify even when it reuses the reference labels from C. Repeating the overall comparison without examining a distinct educational claim yields no additional V record. We also retain analyses of \emph{reference indicators} outside the map. For example, a relation between hand-coded engagement and comprehension can support an interpretation of the human codes. Whether an automated detector preserves that relation requires a separate test.

\noindent\textbf{Direction.}
A \emph{supporting} finding is consistent with the claim. A \emph{challenging} finding runs counter to it. A \emph{mixed} finding requires both a supporting and a nonsupporting result for the same claim and target. Differences in magnitude, a tie with a baseline, or an isolated secondary indicator do not suffice. A finding is \emph{inconclusive} when the results leave the claim unresolved. For C and L, the relevant claim concerns the computational or intervention comparison. We assess the direction of a finding separately from the strength of its evidence. A consistent adverse disparity in the observed sample can challenge a claim of comparable performance even when the study reports only descriptive results. The rules set no common numerical tolerance for such disparities. That code alone establishes neither a persistent disadvantage for one group nor systematic bias. Conversely, similar point estimates or a nonsignificant difference cannot establish equivalence without an appropriate design and analysis.

\noindent\textbf{Evidence Basis.}
An \emph{inferential} result includes a test or interval for the validation question itself. A test of another outcome does not qualify. \emph{Descriptive evidence with dispersion} includes a measure such as a standard deviation or standard error. \emph{Descriptive evidence} reports point estimates, differences, or trends alone. \emph{Qualitative evidence} requires a stated analytical procedure. These codes describe the analysis and carry no ranking of study quality. When a record combines analyses, we retain their findings and the rationale for the assigned basis.

\noindent\textbf{Validation Scope.}
We code targeted tests of construct-irrelevant features, criterion-based judgments of instructional outputs, and known-groups comparisons as \emph{narrow}, since each examines a specified aspect of the claim. Other designs are \emph{non-narrow}. This residual category makes no claim of comprehensive validation. We flag uncertain assignments when an analysis spans several threats to validity. Sample size does not determine scope.

\noindent\textbf{Participant Denominator.}
We flag evaluations with fewer than ten independent participants in a relevant comparison group or, for ungrouped evaluations, in the full sample. We count learners or expert raters according to whose responses provide the evidence. Frames, questions, repeated ratings, and annotators who only supplied reference labels do not increase that count. We record missing denominators as \emph{not reported}. The threshold flags small samples and carries no assurance of statistical power. In some pooled assessments, the number of independent experts for each discipline or sport remains unclear. Section~\ref{sec:evidence_landscape} therefore reports panel sizes and omits a cross-tabulation of direction by sample size.

\noindent\textbf{Model Family.}
We code the family of the system evaluated in each record. Systems that use pretrained networks only as feature extractors are generally coded as \emph{task-specific}. Of the \CVFiveCount{v-total-total} mapped V records, \CVFiveCount{family-mfm} concern MFM-based systems (B1-E003, B2-E015, B3-E009, B4-E004, B4-E006, B4-E008, B4-E009, B5-E023, B7-E025, B8-E002, and B8-E003), \CVFiveCount{family-vision} concerns a vision-only foundation model (B2-E031), and \CVFiveCount{family-other} concern hybrid or other approaches (B3-E011, B5-E010, and B7-E012). The other \CVFiveCount{family-task} concern task-specific systems.

\subsection{Coding Learning Outcomes}

A learning outcome concerns what a learner knows or can do after system use, including what an educator can do after professional learning. Learning outcomes address one aspect of educational utility. We exclude perceived learning, satisfaction, and judgments of generated material from L. When the system supplies its own outcome measure, we flag the dependence. A change in that measure after feedback cannot by itself validate the measure.

The assistance code concerns help from the system under evaluation during testing. We exclude confirmed assisted performance from all three learning analyses. Among otherwise eligible comparisons, assessments with unclear assistance enter only the inclusive sensitivity analysis. The code alone does not establish which accessibility accommodations or tools intrinsic to the task remained available. For example, when the target is causal reasoning, a tactile diagram may give access to the problem, while a prompt that states the causal relation supplies the inference being assessed. Interpreting independent performance requires knowing both the target skill and the support available.

Table~\ref{tab:appendix_l_rules} separates three questions, namely whether the participant could use the system's assistance during assessment, what differed between the conditions, and when and on what task performance was assessed.

\begin{table}[!htbp]
    \centering
    \caption{\textbf{Learning Outcome Coding Fields and Decision Rules.}
    Each record receives one code for assistance, one for the comparison, and one for timing. A transfer task takes precedence over the elapsed time.}
    \label{tab:appendix_l_rules}
    \begingroup
    \small
    \setlength{\tabcolsep}{4pt}
    \renewcommand{\arraystretch}{1.13}
    \renewcommand{\tabularxcolumn}[1]{m{#1}}
    \definecolor{CVLearnRuleGroup}{HTML}{E7EDF2}
    \definecolor{CVLearnRuleColor}{gray}{0.85}
    \setlength{\arrayrulewidth}{0.25pt}
    \newcommand{\CVLearnCodingRowRule}{%
        \arrayrulecolor{CVLearnRuleColor}\hline
        \arrayrulecolor{black}%
    }
    \begin{tabularx}{\linewidth}{
        @{}
        >{\raggedright\arraybackslash}m{0.25\linewidth}
        >{\raggedright\arraybackslash}X
        @{}
    }
        \toprule
        \centering\arraybackslash\textbf{Field or Category} &
        \centering\arraybackslash\textbf{Rule} \\
        \midrule

        \rowcolor{CVLearnRuleGroup}
        \multicolumn{2}{@{}l}{%
            \textbf{\textit{Assessment Assistance}}
        } \\

        Stated &
        The report explicitly states that assessment occurred without system assistance or with its feedback disabled. \\
        \CVLearnCodingRowRule

        By procedure &
        The reported procedure placed system assistance outside the assessment, as in a separate examiner-administered written, oral, or standardized test or a test outside the only phase in which the system could intervene. For a performance test, the report indicated that feedback was confined to training or that the system served only to record performance during testing. \\
        \CVLearnCodingRowRule

        Unclear &
        The report provides neither an explicit statement nor a procedure that places system assistance outside the assessment. A post-test label, app-based measurement, or human scoring alone is insufficient. \\
        \CVLearnCodingRowRule

        Assisted &
        Learners performed the assessed task with the evaluated system available as support. We record this performance separately and exclude it from all three learning analyses. \\
        \midrule

        \rowcolor{CVLearnRuleGroup}
        \multicolumn{2}{@{}l}{%
            \textbf{\textit{Comparison Category}}
        } \\

        Test of vision's role &
        The comparison aims to isolate the contribution of vision. A matched system omits the visual function or its role in triggering assistance, for example by delivering the same prompts on a preset schedule. We document remaining differences. \\
        \CVLearnCodingRowRule

        Complete system &
        The comparator uses no such system, as in usual instruction or conventional materials. The contrast evaluates the whole intervention. \\
        \CVLearnCodingRowRule

        Other component &
        Both groups use the visual function and differ in another component. \\
        \CVLearnCodingRowRule

        No comparison group &
        The assessed outcome has no distinct comparator at that time point. \\
        \midrule

        \rowcolor{CVLearnRuleGroup}
        \multicolumn{2}{@{}l}{%
            \textbf{\textit{Outcome Timing}}
        } \\

        Immediate &
        The study assessed performance at or shortly after the end of the intervention. \\
        \CVLearnCodingRowRule

        Delayed &
        A later assessment examined retention or follow-up performance. We record the interval and whether the comparator remained available. \\
        \CVLearnCodingRowRule

        Transfer &
        The assessment tested transfer to a different task or setting, even if administered immediately. \\
        \CVLearnCodingRowRule

        Not stated &
        The timing cannot be established from the report. The assistance code remains separate. \\

        \bottomrule
    \end{tabularx}
    \endgroup
\end{table}

\noindent\textbf{Evidence of Unassisted Assessment.}
We applied one standard to every comparison-eligible record. \emph{By procedure} requires a reported procedure that places system assistance outside the assessment. The code can rest on inference from that procedure, and its basis differs across studies. In gaze-triggered tutoring, interventions operated only in an instructional phase of the tutoring session, and both tests took place outside that phase~\cite{hutt2021breaking}. In basketball, the 5,616 feedback episodes scheduled in each condition matched the number of training blocks completed, suggesting that scheduled feedback was confined to training~\cite{sun2026basketball}. Two sign language experts supervised the final Auslan exam, which followed the learning phase and included live dialogue~\cite{sheng2026mobile}. In the wearable trial, families used the system at home, while a coordinator blinded to group assignment collected outcomes at a medical school~\cite{voss2019effect}. None of these reports states outright that assistance was absent.

Test order, elapsed time, use of the system as a recorder, and blinded or expert scoring do not meet this standard on their own. Two studies reported tests after viewing without stating whether the system or videos remained available~\cite{jo2025generative,arkun2024video}. In badminton, the app recorded the field test in both groups, and the report does not state whether its feedback was disabled~\cite{hsu2025badminton}. The animation study did not establish whether students could consult the instructional materials during testing~\cite{joshi2026llm2manim}, and the squat-coaching app scored the post-test without specifying whether feedback remained available~\cite{chae2023coaching}. These records and the other comparison-eligible records with undocumented test conditions are coded \emph{Unclear}. In the evaluation of AutoNote, participants performed timed summarization on each interface, and the study reported no separate assessment after the interface was withdrawn~\cite{xu2023semantic}. We code this result as \emph{Assisted} and exclude it from the learning analyses.

\subsection{Construction of the Evidence Map}
\label{app:map_construction}

We chose the five contexts on the basis of the initial study distribution before examining the evidence map. These contexts were classroom learning and teaching, student work, embodied and procedural skills, accessibility and inclusive learning, and educational content. Sections~\ref{sec:governance} and~\ref{sec:evidence_landscape} discuss governance and informal learning, respectively. The map covers perception, interpretation, assessment, feedback and interaction, content understanding, and content generation. A record inherits its study's context and takes the function evaluated in that analysis.

\noindent\textbf{From Studies to Records.}
The extraction register contains \CVFiveCount{active-entries} active entries from \CVFiveCount{active-study-ids} study identifiers. The entries comprise \CVFiveCount{active-c} C evaluations, \CVFiveCount{v-all} V records, \CVFiveCount{l-all} candidate L records, and \CVFiveCount{active-other} entries documenting other outcomes or the absence of a qualifying evaluation. Table~\ref{tab:appendix_coverage} counts studies with documented source examinations, including 199 in the candidate frame and 4 outside it. A study can contribute several entries, and a source examination need not yield an active entry.

Eligibility for the map requires inclusion in one of the five contexts. For V, the analysis must evaluate a model output. Table~\ref{tab:appendix_selection} traces the \CVFiveCount{active-vl} V and candidate L records through the filters. We count each omission once. For example, the reference indicators include \CVFiveCount{v-out-reference-excluded} analysis from an excluded study. Counting that analysis again under study eligibility would overstate the number omitted.

\begin{table}[!htbp]
    \centering
    \caption{\textbf{Selection of Validity and Learning Outcome Records.}
    Counts refer to records. The three L analyses are nested subsets of the same \CVFiveCount{l-inclusive-n} comparison-eligible records. Their counts cannot be added.}
    \label{tab:appendix_selection}
    \begingroup
    \small
    \setlength{\tabcolsep}{4pt}
    \renewcommand{\arraystretch}{1.14}
    \renewcommand{\tabularxcolumn}[1]{m{#1}}
    \begin{tabularx}{\linewidth}{@{}>{\raggedright\arraybackslash}m{.245\linewidth}>{\centering\arraybackslash}m{.105\linewidth}>{\raggedright\arraybackslash}X@{}}
        \toprule
        \textbf{Selection Step} & \textbf{Records} & \textbf{Selection Rule and Study Counts} \\
        \midrule
        \rowcolor[HTML]{E7EDF2}
        \multicolumn{3}{@{}l@{}}{\textbf{\textit{Educational Validity}}} \\
        Extracted & \CVFiveCount{v-all} & All active V records, including analyses of reference indicators. \\
        Mapped & \CVFiveCount{v-total-total} & Model outputs from \CVFiveCount{v-studies} studies. We set aside \CVFiveCount{v-out-reference} analyses of reference indicators, \CVFiveCount{v-out-duplicate} comparison already counted as C, and \CVFiveCount{v-out-context} records from other contexts. \\
        \midrule
        \rowcolor[HTML]{E7EDF2}
        \multicolumn{3}{@{}l@{}}{\textbf{\textit{Learning Outcomes}}} \\
        Candidates & \CVFiveCount{l-all} & All candidate L records, including those outside the study frame. \\
        In mapped contexts & \CVFiveCount{l-map-candidates} & We set aside \CVFiveCount{app-out-frame-l} records from studies outside the frame and \CVFiveCount{app-informal-l} from informal learning within the frame. \\
        Comparison-eligible & \CVFiveCount{l-inclusive-n} & We set aside \CVFiveCount{l-other} comparisons of other components, \CVFiveCount{l-no-comp} assessments without a comparator, and \CVFiveCount{l-assisted} assessment of assisted performance. \\
        \midrule
        \rowcolor[HTML]{E7EDF2}
        \multicolumn{3}{@{}l@{}}{\textbf{\textit{Learning Outcome Analyses by Assessment Assistance}}} \\
        Explicit-only & \CVFiveCount{l-explicit-n} & No eligible report explicitly stated that system assistance was absent. \\
        \rowcolor[HTML]{F1F4F6}
        \textbf{Primary} & \textbf{\CVFiveCount{l-primary-n}} & \emph{Stated} or \emph{By procedure}. All qualifying records relied on procedures and came from \CVFiveCount{l-primary-studies} studies. \\
        Inclusive & \CVFiveCount{l-inclusive-n} & Adding \CVFiveCount{lu-total-total} records coded \emph{Unclear} brings the total to \CVFiveCount{l-inclusive-studies} studies. \\
        \bottomrule
    \end{tabularx}
    \endgroup
\end{table}

\noindent\textbf{Interpreting the Learning Outcome Analyses.}
All three analyses retain the same two types of comparisons and differ only in how they handle reports of system assistance during testing (Section~\ref{sec:coding}). An empty explicit-only set identifies a reporting gap and provides no estimate of the effect on learning.

\noindent\textbf{Distinguishing Educational Validity from Accuracy and Preference.}
In a scoring study using the Trends in International Mathematics and Science Study (TIMSS) data~\cite{vondavier2023scoring}, expected scores from item response theory defined subsets in which expected and human scores agreed or differed. Predictions were evaluated against human scores in both subsets. We code this comparison as C (B5-E019). It measures prediction accuracy within subsets and tests no further educational claim. Sharing the human reference would not by itself rule out a Form~2 analysis.

Five experts rated generated communication options on a 5-point scale~\cite{zastudil2024exploring}. Since the scale specified no criterion for judging the options, these preferences fall outside C, V, and L (B7-E055). The same study's comparison of the distributions of communication functions qualifies as C (B7-E054). Two other evaluations illustrate how to identify the instructional criterion underlying a Form~4 judgment. Instructors who judged generated rubrics assessed completeness as well as usability~\cite{rukkanchanunt2026grading} (B2-E015). Completeness supplied the instructional criterion. In a qualitative study of vocabulary suggestions~\cite{fontanadevargas2022aac} (B5-E013), professionals described when the suggested words suited the communication task. This judgment of relevance qualifies, although the interviews covered app use more broadly and the participants evaluated no common set of outputs.

Predicting a test score would ordinarily provide C evidence. We retain the analysis by Yu \etal~\cite{yu2026semanticwindows} as Form~1 (B4-E013), since it tested whether observations from a lesson interval predicted performance on the content taught in that interval better than observations from an interval of equal length covering other content. The supporting code concerns this content-specific association. It does not extend to attention as a construct, causal mechanisms, or instructional effectiveness.

\noindent\textbf{A Boundary Case for Form~3.}
Stewart \etal~\cite{stewart2021multimodal} compared correlations among predicted facets of collaborative problem solving with correlations among human-coded facets (B5-E061). The question was whether the predictions preserved distinctions among facets. The study neither manipulated an irrelevant input nor used an independent educational measure. We assigned this structural analysis to Form~3 and coded its scope as non-narrow. Excluding it from Forms~2 and~3 leaves \CVFiveCount{threat-strict-mc} mixed or challenging findings among \CVFiveCount{threat-strict-total} records, including all \CVFiveCount{challenging-threat} challenging findings.

\noindent\textbf{Sensitivity to the Direction Rule for Form~2.}
Section~\ref{sec:evidence_landscape} reports how the counts change if descriptive disparities no longer suffice to challenge a claim. The first step recodes as inconclusive the 5 challenging Form~2 records without statistical inference (B1-E017, B2-E045, B3-E007, B5-E010, and B5-E040). The second applies the same standard to the 3 mixed Form~2 records (B2-E031, B5-E002, and B8-E003). Mixed or challenging findings fall from \CVFiveCount{vk-total-total} to 16 and then to as few as 13 of \CVFiveCount{v-total-total}. The lower bound of 13 assumes that all three mixed records also leave the combined category. We did not apply the standard to the other forms.

\noindent\textbf{Dependence on the By-Procedure Code.}
The basis for \emph{By procedure} is most direct for gaze-triggered tutoring, where the system could intervene only during instruction. The other \CVFiveCount{primary-system} primary records rest on inferences from scheduling or test administration (B2-E002, B2-E037, B2-E037-I, and B3-E003). Coding all 4 as \emph{Unclear} would leave the 2 records from the tutoring experiment, one mixed and one inconclusive, and no supporting finding. In the opposite direction, 3 records coded \emph{Unclear} provide partial procedural evidence through test order (B2-E026 and B3-E001) or video recording (B2-E044). Admitting them would raise the primary analysis from \CVFiveCount{l-primary-n} records in \CVFiveCount{l-primary-studies} studies to 9 records in 7. The inclusive analysis would remain at \CVFiveCount{l-inclusive-n} records. Under the original, stricter, and more permissive procedural rules, only the gaze-triggered tutoring experiment would qualify for the primary analysis as a test designed to isolate the contribution of vision.

\noindent\textbf{What a Detector Predicts and What an Intervention Delivers.}
Hutt \etal~\cite{hutt2021breaking} used a detector trained on reports elicited during the task~\cite{hutt2019automated}. In Study~1, they related each student's mean predicted probability of mind wandering to a separate post-session self-report ($\rho=0.28$, $p=0.13$). This later measure tests the interpretation of an aggregate prediction. We count that analysis once as inconclusive Form~1 evidence for \emph{interpretation} (B2-E021). We excluded B2-E020 from the active count. It repeated this comparison, and its only other performance metric came from an earlier study.

In a separate pilot with 24 undergraduates, the number of interventions correlated with self-reported inattention ($\rho=0.48$, $p<0.01$). The intervention count also measures exposure to the intervention, and the association cannot distinguish detection accuracy from an effect of the intervention on subsequent attention. We therefore kept it separate from B2-E021.

\section{Supplementary Evidence Records}
\label{app:evidence_records}

The electronic register contains all \CVFiveCount{active-vl} active V and candidate L records. Tables~\ref{tab:appendix_v_register} and~\ref{tab:appendix_l_register} report the \CVFiveCount{v-total-total} mapped V records and the \CVFiveCount{l-inclusive-n} comparison-eligible L records. Table~\ref{tab:appendix_out_register} summarizes why the other \CVFiveCount{app-held-in-frame} records within the candidate frame and \CVFiveCount{app-out-frame-l} candidate L records from \CVFiveCount{app-out-frame-studies} studies outside it do not enter the map. Their findings and codes appear in the electronic register.

\noindent\textbf{How to Read the Registers.}
The first identifier links a study across tables. The second identifies an evaluation record, and several rows can refer to the same study or experiment. For example, the study of gaze-triggered tutoring~\cite{hutt2021breaking} (B189) contributed a validity analysis of \emph{interpretation} (B2-E021) and two learning assessments of \emph{feedback and interaction}. The immediate and three-week tests (B2-E022-I and B2-E022) share a comparison in one randomized experiment, as do the two basketball tests (B2-E037-I and B2-E037). Only B189 and N015 contribute both mapped V and comparison-eligible L records. For N015, the V record concerns the \emph{assessment} of basketball technique and the L records concern \emph{feedback and interaction}. B363 also has records of both types, although its L record lacks a comparison group.

\noindent\textbf{Separating Timing from Comparison.}
An eligible comparison can cease to be available at follow-up. In the wearable intervention study~\cite{voss2019effect}, the controlled comparison at the end of treatment qualified (B2-E002). Six weeks later, the study lacked a concurrent comparator (B2-E002-D). Conversely, a concurrent comparator can leave the role of vision unresolved. In the suturing study~\cite{gomez2025explainable}, both groups used visual measures to select demonstrations. Only feedback format varied, giving an \emph{Other component} comparison (B1-E032).

\begingroup
\small
\setlength{\tabcolsep}{4pt}
\renewcommand{\arraystretch}{1.13}
\noindent\begin{tabularx}{\linewidth}{@{}>{\raggedright\arraybackslash}p{.19\linewidth}>{\raggedright\arraybackslash}X@{}}
\toprule
\textbf{Field} & \textbf{Codes Used in Tables~\ref{tab:appendix_v_register} and~\ref{tab:appendix_l_register}} \\
\midrule
Context & \textbf{CL} classroom learning and teaching, \textbf{SW} student work, \textbf{ES} embodied and procedural skills, \textbf{AL} accessibility and inclusive learning, \textbf{EC} educational content. \\
Function & \textbf{P} perception, \textbf{I} interpretation, \textbf{A} assessment, \textbf{F} feedback and interaction, \textbf{CU} content understanding, \textbf{CG} content generation. \\
\midrule
Direction & \textbf{S} supporting, \textbf{M} mixed, \textbf{Ch} challenging, \textbf{U} inconclusive. \\
V form & \textbf{1--5} as defined in Table~\ref{tab:appendix_v_forms}. \\
V basis & \textbf{Inf} inferential, \textbf{Descr. + disp.} descriptive with dispersion, \textbf{Descr.} descriptive, \textbf{Qual.} qualitative. \\
V scope & \textbf{N} narrow, \textbf{NN} non-narrow. \\
L comparison & \textbf{ISO} comparison designed to isolate the visual function, \textbf{SYS} complete system versus a condition without it. \\
L assessment & Timing and assistance follow Table~\ref{tab:appendix_l_rules}. \\
\bottomrule
\end{tabularx}\par
\endgroup

\subsection{Mapped Educational Validity Records}

\begingroup
\footnotesize
\setlength{\tabcolsep}{3pt}
\renewcommand{\arraystretch}{1.13}

\setlength{\LTleft}{0pt}
\setlength{\LTright}{0pt}
\setlength{\LTcapwidth}{\linewidth}

\definecolor{CVVRegisterGroup}{HTML}{E7EDF2}
\definecolor{CVVRegisterRule}{gray}{0.85}

\setlength{\arrayrulewidth}{0.25pt}
\newcommand{\CVVRegisterRowRule}{%
    \arrayrulecolor{CVVRegisterRule}\hline
    \arrayrulecolor{black}%
}

\begin{longtable}{
    @{}
    >{\raggedright\arraybackslash}m{0.11\linewidth}
    >{\centering\arraybackslash}m{0.09\linewidth}
    >{\centering\arraybackslash}m{0.18\linewidth}
    >{\raggedright\arraybackslash}m{
        \dimexpr\linewidth
        -0.11\linewidth
        -0.09\linewidth
        -0.18\linewidth
        -6\tabcolsep\relax
    }
    @{}
}
    \caption{\textbf{Mapped Educational Validity Records Across Five Contexts.}
    Each of the \CVFiveCount{v-total-total} records links a study and an evaluation to the function evaluated.
    The V codes give the direction, form, basis, and scope, in that order.}
    \label{tab:appendix_v_register}\\

    \toprule
    \centering\arraybackslash\textbf{Study / Record} &
    \textbf{Context / Function} &
    \textbf{V Codes} &
    \centering\arraybackslash\textbf{Reported Finding and Qualification} \\
    \midrule
    \endfirsthead

    \toprule
    \centering\arraybackslash\textbf{Study / Record} &
    \textbf{Context / Function} &
    \textbf{V Codes} &
    \centering\arraybackslash\textbf{Reported Finding and Qualification} \\
    \midrule
    \endhead

    \bottomrule
    \endfoot

    \rowcolor{CVVRegisterGroup}[0pt][0pt]
    \multicolumn{4}{@{}l@{}}{%
        \textbf{\textit{Classroom learning and teaching}}
    } \\*

    B187 \cite{hutt2019automated}\par B5-E063 &
    CL / I &
    U; 1; Inf; NN &
    Predicted mind wandering correlated negatively with post-test scores. The correlation was nonsignificant in Study~2. Study~5 reported no significance test (Secs.~4.3.3 and~7.3.2). Reporting of uncertainty and held-out evaluation was incomplete. \\
    \CVVRegisterRowRule

    B188 \cite{hutt2024webcam}\par B2-E019 &
    CL / I &
    S; 1; Inf; NN &
    Predicted task-unrelated thought (TUT) correlated with observed comprehension accuracy ($\rho=-0.272$, $p<0.05$, Table~4, p.~10). The text reports $-0.23$, and the abstract describes a positive correlation. The same table gives $\rho=-0.231$ for predicted TUT and \emph{predicted} correctness. The study tested no intervention. \\
    \CVVRegisterRowRule

    B188 \cite{hutt2024webcam}\par B2-E045 &
    CL / I &
    Ch; 2; Descr.; NN &
    Agreement on TUT was lower for Black participants ($\kappa=0.04$, $n=42$) than for White participants ($\kappa=0.17$, $n=125$, Table~6). The study reported no test of this difference, which does not establish systematic bias. Group sizes were limited and unequal. Agreement on response correctness was similar for these groups ($0.56$ and $0.59$). It concerns a separate target and does not enter the direction code. \\
    \CVVRegisterRowRule

    B189 \cite{hutt2021breaking}\par B2-E021 &
    CL / I &
    U; 1; Inf; NN &
    Mean predicted probability of mind wandering correlated weakly with a separate post-session self-report ($\rho=0.28$, $p=0.13$, Study~1, Sec.~5.2.1). The pilot examined intervention count and self-reported inattention separately (Appendix~\ref{app:map_construction}). \\
    \CVVRegisterRowRule

    B192 \cite{bodonhelyi2026safeguarding}\par B1-E017 &
    CL / I &
    Ch; 2; Descr. + disp.; NN &
    F1 differed between learners with and without glasses in all 5 datasets. The lower-performing group varied by dataset (Table~2), and the data identify no consistently disadvantaged group. Dispersion reflects variation across random seeds. Each test set included only 1 to 8 learners with glasses. \\
    \CVVRegisterRowRule

    B195 \cite{stewart2021multimodal}\par B5-E061 &
    CL / I &
    M; 3; Descr.; NN &
    At the threshold where precision equaled recall, one pair of collaboration facets had similar correlations for predictions and human codes (0.38 and 0.40). For the other two pairs, both predicted correlations were 0.57 and the human correlations were $-0.07$ and $-0.18$ (Table~8). The codes came from the same task. \\
    \CVVRegisterRowRule

    B203 \cite{buehler2023automated}\par B5-E005 &
    CL / P &
    S; 1; Inf; NN &
    Automated hand-raising counts correlated with cognitive engagement, situational interest, and involvement ($r=0.222$, $0.288$, and $0.201$, respectively, Sec.~4.3, Table~3). These associations cannot establish measurement accuracy for individual learners. \\
    \CVVRegisterRowRule

    B320 \cite{soomro2025capturing}\par B5-E007 &
    CL / P &
    U; 1; Descr.; NN &
    The authors compared creativity scores with the time students spent collaborating, working individually, and interacting with the instructor (Figs.~7--10). They reported no coefficient or inferential test. \\
    \CVVRegisterRowRule

    B478 \cite{petkovic2024nonverbal}\par B3-E005 &
    CL / I &
    M; 1; Inf; NN &
    Three teacher-level associations and one video-level association with observed socio-emotional support were significant in the full analysis. Restricting the analysis to 220 additional clips excluded some teachers. Only the associations with interest ($r=0.45$) and cognitive activation ($r=0.32$) remained significant (Secs.~5--6). These tests do not establish a change in the associations. \\
    \CVVRegisterRowRule

    B480 \cite{qu2025classmind}\par B3-E009 &
    CL / F &
    S; 4; Descr. + disp.; N &
    One teacher and one coach rated ClassMind feedback higher than both baselines on a 5-point scale for pedagogical significance (4.40) and feasibility (4.50) (Sec.~6.1, Table~3, App.~A.2). The evaluation did not measure learning. \\
    \CVVRegisterRowRule

    N007 \cite{yu2026semanticwindows}\par B4-E013 &
    CL / I &
    S; 1; Inf; NN &
    Mean absolute error on the target items was 2.60 points with observations from the relevant lesson interval, 5.05 at baseline, and 5.18 with an interval covering other content (Table~10, Fig.~5). Error on nontarget items did not improve. The result supports a content-specific predictive association. \\

    \midrule

    \rowcolor{CVVRegisterGroup}[0pt][0pt]
    \multicolumn{4}{@{}l@{}}{%
        \textbf{\textit{Student work}}
    } \\*

    B217 \cite{gold2020exploring}\par B5-E016 &
    SW / A &
    Ch; 3; Descr.; N &
    Agreement with human scores fell from a quadratically weighted kappa of 0.65 for digitized answers to 0.21--0.53 across handwriting recognition variants (Sec.~V-B, Table~IV). The comparison combines recognition and scoring effects. \\
    \CVVRegisterRowRule

    B220 \cite{vondavier2023scoring}\par B5-E018 &
    SW / A &
    U; 2; Descr.; NN &
    For the best convolutional neural network, classification accuracy ranged from 95.55\% to 98.91\% across countries (Stage~3, Table~A4). Similar observed accuracies do not establish equivalence. \\
    \CVVRegisterRowRule

    B228 \cite{zhai2022applying}\par B2-E011 &
    SW / A &
    Ch; 3; Qual.; N &
    A qualitative comparison of drawings expressing the same understanding linked scoring errors to differences in presentation (Sec.~5.4, Table~6). The exploratory analysis covered a single performance expectation. \\
    \CVVRegisterRowRule

    B230 \cite{latif2025sketchmind}\par B4-E006 &
    SW / F &
    M; 4; Descr.; N &
    Four educators rated clarity, conceptual accuracy, and instructional value. Mean ratings ranged from 2.3 with GPT-4o to 4.1 with GPT-4.1 (Sec.~5, Table~3). \\
    \CVVRegisterRowRule

    B237 \cite{lee2023automated}\par B5-E002 &
    SW / A &
    M; 2; Descr.; NN &
    Scoring agreement varied by school level, item, and rubric component. Weighted kappa was lowest for elementary students on all 4 scored components (Fig.~6). The authors reported descriptive differences without uncertainty estimates for the group comparisons. \\
    \CVVRegisterRowRule

    B239 \cite{baral2023autoscoring}\par B3-E011 &
    SW / A &
    M; 3; Inf; N &
    In an observational regression of absolute scoring error, the coefficient for image presence was 2.418 for text alone, 0.472 with image embeddings, and 0.560 with OCR (Sec.~6.1, Table~2). The association weakened and remained positive. Both image-processing methods discarded accompanying text in mixed responses. \\
    \CVVRegisterRowRule

    B248 \cite{aisyah2025handwriting}\par B8-E002 &
    SW / F &
    M; 4; Descr. + disp.; N &
    Two teachers rated DeepSeek-Chat mathematics feedback below the threshold of 3 for personalization (2.96) and helpfulness (2.92). All other reported ratings were at least 3.60 (Table~2). The evaluation did not examine learner use. \\
    \CVVRegisterRowRule

    B248 \cite{aisyah2025handwriting}\par B8-E003 &
    SW / P &
    M; 2; Descr.; NN &
    Transcription results differed by subject and response type. Exact match on short answers favored urban schools in English and rural schools in mathematics (Table~4). School and island varied with location. We excluded scores based on human transcriptions from the analysis of visual validity. \\
    \CVVRegisterRowRule

    B259 \cite{nguyen2025providing}\par B5-E023 &
    SW / A &
    Ch; 3; Qual.; NN &
    A systematic qualitative analysis identified several scoring threats, including awarding credit for quotation marks without checking whether the source was used correctly (Sec.~4.2, Fig.~4). The range of threats justified the non-narrow scope. \\
    \CVVRegisterRowRule

    N009 \cite{lucy2026aftermath}\par B4-E008 &
    SW / P &
    Ch; 2; Inf; NN &
    Controlling for the problem, all 11 VLMs described erroneous responses less accurately than correct ones (Sec.~4, Table~1). The gap persisted for all 4 models tested on redrawn images (Sec.~5, Table~2). Response correctness does not directly measure long-term proficiency. \\
    \CVVRegisterRowRule

    N010 \cite{rukkanchanunt2026grading}\par B2-E015 &
    SW / CG &
    M; 4; Descr.; N &
    Three instructors retrospectively evaluated generated rubric criteria. Usability was 0.782 and completeness was 0.708. Some criteria relied on incorrect answers or unduly restricted solution methods (Secs.~3.3--3.4, Table~4). \\

    \midrule

    \rowcolor{CVVRegisterGroup}[0pt][0pt]
    \multicolumn{4}{@{}l@{}}{%
        \textbf{\textit{Embodied and procedural skills}}
    } \\*

    B301 \cite{kiyasseh2023human}\par B2-E031 &
    ES / A &
    M; 2; Descr. + disp.; NN &
    In retrospective skill ratings, negative predictive values varied across subgroups. Mitigation improved the lowest group value in some settings, which alone does not establish a narrower gap. Gains were less consistent on external data (Figs.~2, 3, and~5, Table~1). \\
    \CVVRegisterRowRule

    B304 \cite{goldbraikh2022video}\par B4-E011 &
    ES / A &
    S; 5; Inf; N &
    Motion measures distinguished attending surgeons from medical students (Fig.~5). This known-groups comparison supports only the specified skill measures. Its findings do not establish validity for broader educational assessment. \\
    \CVVRegisterRowRule

    B325 \cite{xie2026vision}\par B5-E040 &
    ES / P &
    Ch; 2; Descr.; NN &
    Accuracy decreased with apprentice skill level for all 3 models. The proposed system achieved 93.8\%, 91.2\%, and 88.6\% in ascending order of skill (Results). The authors reported no group-specific uncertainty estimates or tests. \\
    \CVVRegisterRowRule

    B330 \cite{ashutosh2025expertaf}\par B7-E025 &
    ES / F &
    S; 4; Descr.; N &
    Five experienced raters per sport rated ExpertAF above the comparison methods for commentary and retrieval (Table~1, right panel, Supp.~G). The authors reported neither the unique total of raters across sports nor how they aggregated ratings. \\
    \CVVRegisterRowRule

    N015 \cite{sun2026basketball}\par B2-E036 &
    ES / A &
    S; 3; Descr.; N &
    Reversing the explicit make-or-miss input changed the technique score by an average of 0.63 points on a 100-point scale (Primary outcomes). The trajectory could still reveal shot success. The test addressed a single potential influence. \\

    \midrule

    \rowcolor{CVVRegisterGroup}[0pt][0pt]
    \multicolumn{4}{@{}l@{}}{%
        \textbf{\textit{Accessibility and inclusive learning}}
    } \\*

    B363 \cite{cai2026scalable}\par B5-E010 &
    AL / A &
    Ch; 2; Descr.; NN &
    All seven measures favored women. For men and women, respectively, mean absolute timing errors relative to instructor-marked boundaries were 0.61 and 0.52~s for movement and 0.63 and 0.55~s for handshape. Accuracy was 84.7\% and 91.2\% for orientation (within $20^\circ$) and 83.5\% and 90.6\% for location (within 10~cm). True positive rates were 58.6\% and 66.8\% for orientation and 59.2\% and 67.4\% for location, and alignment scores were 0.58 and 0.64 (Secs.~5.2 and~5.6). The authors described the differences as within 5--7\% and concluded that the system showed no strong systematic bias. The gaps in true positive rates were 8.2 percentage points. The exploratory comparison reports no group-specific denominators, inferential tests, or equivalence criterion and does not establish systematic bias. \\
    \CVVRegisterRowRule

    B367 \cite{papadimitriou2025greek}\par B3-E007 &
    AL / P &
    Ch; 2; Descr.; NN &
    Fingerspelled-word accuracy was 76.00\% for 7 less experienced learners and 93.75\% for 4 more experienced learners and 1 expert (Table~5). Recognition errors led to rejection of correct signs. The comparison was descriptive. \\
    \CVVRegisterRowRule

    B375 \cite{khan2025tactilenet}\par B4-E004 &
    AL / CG &
    M; 4; Descr.; N &
    From 8 generated graphics per prompt type, the authors selected the best match. Of the selected graphics, 92.86\% met tactile guidelines and 28.57\% required major edits (arXiv version, Secs.~IV-D.3 and V-A.1, Table~II). The study did not assess learning. \\
    \CVVRegisterRowRule

    B378 \cite{kang2025sightation}\par B1-E003 &
    AL / CG &
    M; 4; Descr.; N &
    On diversity, sighted educators favored the 72B model and blind or low-vision educators favored the tuned 7B model. Both groups favored the latter on succinctness (ACL Table~15). Sighted educators were asked to consult the diagrams, while blind or low-vision educators were asked to judge the text alone. Section~4.2.1 reports 9 sighted educators and 8 blind or low-vision educators. Table~18 lists 10 sighted educators. \\
    \CVVRegisterRowRule

    B381 \cite{fontanadevargas2022aac}\par B5-E013 &
    AL / CG &
    M; 4; Qual.; N &
    Professionals in augmentative and alternative communication recalled relevant vocabulary, inappropriate suggestions, and translation problems (Sec.~6.3.1). They evaluated their experience with the app without rating a fixed sample of outputs. The study did not measure learning. \\
    \midrule

    \rowcolor{CVVRegisterGroup}[0pt][0pt]
    \multicolumn{4}{@{}l@{}}{%
        \textbf{\textit{Educational content}}
    } \\*

    B413 \cite{yan2026beyond}\par B7-E012 &
    EC / CG &
    S; 4; Descr.; N &
    Under a rubric that counted flawed videos as usable if they remained suitable for instruction, experts judged 96\% usable in each subject. They rated 4\% perfect in Chinese and 58\% in mathematics (Table~1). These judgments did not measure learning. \\
    \CVVRegisterRowRule

    N024 \cite{ma2026pivot}\par B4-E009 &
    EC / CG &
    S; 4; Descr.; N &
    Mean instructor ratings of teaching effectiveness ranged from 3.33 to 4.70 on a 5-point scale across 4 disciplines, exceeding the baseline in 3 and matching it in chemistry (Sec.~4.3, Fig.~3). The 32 instructors were unevenly distributed across disciplines. The study did not measure learning outcomes. \\

\end{longtable}
\endgroup

\subsection{Comparison-Eligible Learning Outcome Records}

\begingroup
\footnotesize
\setlength{\tabcolsep}{3pt}
\renewcommand{\arraystretch}{1.13}

\setlength{\LTleft}{0pt}
\setlength{\LTright}{0pt}
\setlength{\LTcapwidth}{\linewidth}

\definecolor{CVLRegisterGroup}{HTML}{E7EDF2}
\definecolor{CVLRegisterRule}{gray}{0.85}

\setlength{\arrayrulewidth}{0.25pt}
\newcommand{\CVLRegisterRowRule}{%
    \arrayrulecolor{CVLRegisterRule}\hline
    \arrayrulecolor{black}%
}

\begin{longtable}{
    @{}
    >{\raggedright\arraybackslash}m{0.11\linewidth}
    >{\centering\arraybackslash}m{0.09\linewidth}
    >{\centering\arraybackslash}m{0.18\linewidth}
    >{\raggedright\arraybackslash}m{
        \dimexpr\linewidth
        -0.11\linewidth
        -0.09\linewidth
        -0.18\linewidth
        -6\tabcolsep\relax
    }
    @{}
}
    \caption{\textbf{Comparison-Eligible Learning Outcome Records.}
    The \CVFiveCount{l-inclusive-n} records include separate immediate and delayed assessments from one experiment on gaze-triggered tutoring and one on basketball coaching.
    The L codes give the direction, comparison, timing, and availability of system assistance during testing, in that order.
    The primary analysis includes the \CVFiveCount{l-primary-n} records coded \emph{By procedure}. The inclusive analysis adds the \CVFiveCount{lu-total-total} coded \emph{Unclear}.}
    \label{tab:appendix_l_register}\\

    \toprule
    \centering\arraybackslash\textbf{Study / Record} &
    \textbf{Context / Function} &
    \textbf{L Codes} &
    \centering\arraybackslash\textbf{Reported Finding and Qualification} \\
    \midrule
    \endfirsthead

    \toprule
    \centering\arraybackslash\textbf{Study / Record} &
    \textbf{Context / Function} &
    \textbf{L Codes} &
    \centering\arraybackslash\textbf{Reported Finding and Qualification} \\
    \midrule
    \endhead

    \bottomrule
    \endfoot

    \rowcolor{CVLRegisterGroup}[0pt][0pt]
    \multicolumn{4}{@{}l@{}}{%
        \textbf{\textit{Classroom learning and teaching}}
    } \\*

    B189 \cite{hutt2021breaking}\par B2-E022-I &
    CL / F &
    U; ISO\par immediate\par By procedure &
    Immediate multiple-choice post-test scores showed no significant condition effect or interaction with prior knowledge (all $p$ values $>0.45$, Sec.~7.2.2). The active control used simulated probabilities to trigger help. Interventions operated only during an instructional phase of the tutoring session. The analysis did not establish equivalence. \\
    \CVLRegisterRowRule

    B189 \cite{hutt2021breaking}\par B2-E022 &
    CL / F &
    M; ISO\par delayed\par By procedure &
    At three weeks, the condition-by-prior-knowledge interaction was significant for cloze scores ($p=0.009$, Sec.~7.2.2, Fig.~8). Among learners with low prior knowledge, the reported benefit appeared only in sessions with exactly one intervention. Exposure defined the subgroup after randomization. The interaction alone does not establish a pairwise advantage over the active control. \\

    \midrule

    \rowcolor{CVLRegisterGroup}[0pt][0pt]
    \multicolumn{4}{@{}l@{}}{%
        \textbf{\textit{Embodied and procedural skills}}
    } \\*

    N015 \cite{sun2026basketball}\par B2-E037-I &
    ES / F &
    S; SYS\par immediate\par By procedure &
    Within 48 hours of the final session, blinded coaches' mean ratings were 71.6 with the system and 66.4 with standard coaching (Fig.~2). The report gives no separate test of this difference. The comparison tested the entire system. \\
    \CVLRegisterRowRule

    N015 \cite{sun2026basketball}\par B2-E037 &
    ES / F &
    S; SYS\par delayed\par By procedure &
    At 14 days, mean ratings in the same experiment were 70.4 with the system and 64.1 with standard coaching (adjusted difference 5.90, $p=0.002$, Fig.~2). The number of scheduled feedback episodes matched the number of training blocks (Table~3). \\
    \CVLRegisterRowRule

    N017 \cite{hsia2025physical}\par B2-E039 &
    ES / F &
    S; SYS\par immediate\par Unclear &
    Adjusted mean yoga post-test scores were 2.93 with Auto-Yoga and 2.60 in the comparison group ($p<0.001$, Table~1). Teacher ratings leave assistance during testing unclear. Other instructional components also differed. \\
    \CVLRegisterRowRule

    N020 \cite{chae2023coaching}\par B2-E042 &
    ES / F &
    U; ISO\par immediate\par Unclear &
    Squat scores improved within the feedback group. The group-by-session interaction was nonsignificant (Tables~4--5). The app scored the test. The report did not specify whether feedback remained available. \\
    \CVLRegisterRowRule

    N021 \cite{hsu2025badminton}\par B2-E044 &
    ES / F &
    S; SYS\par immediate\par Unclear &
    Clear-distance scores rose from 8.68 to 13.68 with the app and from 9.22 to 10.47 without it ($p<0.0001$ between groups at post-test, text). Table~9 gives a mean change of 4.5 for the app group, compared with 5.00 implied by the text. Expert ratings changed by 5.00 and 1.25 (Table~10, PDF p.~13). Final groups numbered 67 and 71, while Tables~9 and~10 report 66 and 70. The app recorded the test in both groups, and feedback access was not stated. Classes were assigned to conditions, and the app group also received instructor feedback on recordings. \\

    \midrule

    \rowcolor{CVLRegisterGroup}[0pt][0pt]
    \multicolumn{4}{@{}l@{}}{%
        \textbf{\textit{Accessibility and inclusive learning}}
    } \\*

    B345 \cite{voss2019effect}\par B2-E002 &
    AL / F &
    M; SYS\par immediate\par By procedure &
    A blinded assessor collected the outcomes. At the end of treatment, the estimated effect on Vineland socialization scores was 4.58 points in the intention-to-treat analysis ($p=0.005$, Table~2). Between-group differences on the other 3 primary outcomes were nonsignificant. Table~\ref{tab:appendix_out_register} lists the follow-up. \\
    \CVLRegisterRowRule

    B366 \cite{sheng2026mobile}\par B3-E003 &
    AL / F &
    S; SYS\par immediate\par By procedure &
    On the supervised Auslan final exam, the system and control groups (20 and 10 learners) scored 36.25 and 31.00 on sentence translation and 38.55 and 24.20 on dialogue, respectively (Sec.~4.2, Table~3). The comparison was descriptive. System access during the exam was inferred to be absent. The report did not specify how learners were assigned. \\
    \CVLRegisterRowRule

    B452 \cite{ahmad2025effect}\par B2-E005 &
    AL / F &
    S; SYS\par immediate\par Unclear &
    Adjusted mean mathematics test scores were 69.9 with Photomath and 56.8 with usual instruction ($p<0.001$, Tables~1--3). The report did not describe test administration or specify whether students could use the app during testing. \\

    \midrule

    \rowcolor{CVLRegisterGroup}[0pt][0pt]
    \multicolumn{4}{@{}l@{}}{%
        \textbf{\textit{Educational content}}
    } \\*

    B419 \cite{joshi2026llm2manim}\par B1-E026 &
    EC / CG &
    S; SYS\par immediate\par Unclear &
    Mean gains were 13.91 with animation and 9.58 with slides ($p<0.001$, Tables~III--IV). The schedule alone does not establish a separate, supervised test. The report did not specify who administered the test or whether learners could consult the materials. \\
    \CVLRegisterRowRule

    B428 \cite{zhang2025transforming}\par B4-E002 &
    EC / CG &
    U; SYS\par immediate\par Unclear &
    None of the quiz comparisons across semesters was significant ($p$ values ranged from $0.07$ to $0.80$, Sec.~3.3, Tables~2--4). The study used a historical comparator and did not describe quiz administration. \\
    \CVLRegisterRowRule

    B429 \cite{jo2025generative}\par B3-E001 &
    EC / CG &
    U; SYS\par immediate\par Unclear &
    Mean lecture quiz gains on a 100-point scale were 48.33 with the system and 50.83 with the baseline ($p=0.78$, Sec.~5.3.2, Table~3). The 12 participants took separate tests in an experimenter-run session. The report did not state whether the system remained available. The study did not test equivalence. \\
    \CVLRegisterRowRule

    B438 \cite{arkun2024video}\par B2-E026 &
    EC / CG &
    U; SYS\par immediate\par Unclear &
    Adjusted post-test scores did not differ significantly between videos with AI and human instructors ($p=0.426$, Tables~3--4). Learners took a separate test after viewing the videos, although the sequence alone does not establish that the videos were unavailable. The study included neither an equivalence test nor a delayed assessment. \\

\end{longtable}
\endgroup

\noindent\textbf{Session Selection in Gaze-Triggered Tutoring.}
Hutt \etal~\cite{hutt2021breaking} randomized learners to conditions and then grouped tutoring sessions by the number of interventions delivered. Of the 327 reported gaze-condition sessions, 155 triggered no intervention and were set aside in the learning analyses (47.4\%, Sec.~7.2.1, Table~1). Sections~7.3 and~8.2 of the source report 48\% and 47\%, respectively. The count refers to sessions. A learner could contribute sessions with different levels of exposure. The subgroup result cannot establish the benefit of assigning a learner exactly one intervention.

\Needspace{31\baselineskip}
\subsection{Records Outside the Mapped Analyses}

Table~\ref{tab:appendix_out_register} groups these records by the reason for omission. Each record is counted once. The companion archive gives the codes, reported finding, and qualification for every record.

\begin{table}[!htbp]
    \centering
    \caption{\textbf{Records Outside the Mapped Analyses.}
    Counts refer to records. A study may still contribute other records to the map.}
    \label{tab:appendix_out_register}
    \begingroup
    \footnotesize
    \setlength{\tabcolsep}{4pt}
    \renewcommand{\arraystretch}{1.14}
    \renewcommand{\tabularxcolumn}[1]{m{#1}}
    \begin{tabularx}{\linewidth}{@{}>{\raggedright\arraybackslash}m{.30\linewidth}>{\centering\arraybackslash}m{.08\linewidth}>{\raggedright\arraybackslash}X@{}}
        \toprule
        \textbf{Reason for Omission} & \textbf{Records} & \textbf{Studies and Record Identifiers} \\
        \midrule
        \rowcolor[HTML]{E7EDF2}
        \multicolumn{3}{@{}l@{}}{\textbf{\textit{Educational Validity}}} \\
        Analysis of a reference indicator & \CVFiveCount{v-out-reference} & \cite{singh2023attention} (B1-E014), \cite{hutt2019automated} (B5-E064), \cite{zhou2024detecting} (B2-E023, excluded study), \cite{buehler2023automated} (B5-E004) \\
        Already counted as C & \CVFiveCount{v-out-duplicate} & \cite{becquet2026leveraging} (B1-E019) \\
        Context outside the map & \CVFiveCount{v-out-context} & Informal learning \cite{liu2024scaffolding} (B7-E072). Governance \cite{yoderhimes2022racial} (B4-E014), \cite{bergmans2021efficacy} (B7-E082) \\
        \midrule
        \rowcolor[HTML]{E7EDF2}
        \multicolumn{3}{@{}l@{}}{\textbf{\textit{Learning Outcomes}}} \\
        Another component varied, with vision in both conditions & \CVFiveCount{l-other} & \cite{gomez2025explainable} (B1-E032), \cite{ma2024avattar} (B5-E008), \cite{huang2026gamified} (B2-E040) \\
        No comparison group at that assessment & \CVFiveCount{l-no-comp} & \cite{cheng2026sense} (B2-E025), \cite{voss2019effect} (B2-E002-D), \cite{cai2026scalable} (B5-E011) \\
        Performance assessed with the system available & \CVFiveCount{l-assisted} & \cite{xu2023semantic} (B5-E027) \\
        Informal learning & \CVFiveCount{app-informal-l} & \cite{chen2025retassist} (B7-E069 and B7-E070), \cite{yannier2022intelligent} (B5-E052), \cite{caetano2023arlang} (B4-E001, excluded study) \\
        Studies outside the candidate frame & \CVFiveCount{app-out-frame-l} & NC02~\cite{xu2025recorded} (B5-E041 and B5-E042), NC03~\cite{pi2022influences} (B5-E043, B5-E044, B5-E045, and B5-E046), NC04~\cite{xu2025dance} (B5-E049) \\
        \bottomrule
    \end{tabularx}
    \endgroup
\end{table}

\noindent\textbf{How the Context Boundary Affects the Findings.}
Two omitted studies bear on the findings in Section~\ref{sec:evidence_landscape}. RetAssist~\cite{chen2025retassist} compared the same system with and without generated images in one informal learning experiment, a comparison designed to isolate the visual component. The reported main effect pools the immediate and one-week tests and does not establish an effect at either time point. Yannier \etal~\cite[p.~361]{yannier2022intelligent} explicitly reported that children received no guidance during the post-assessments at a science exhibit. The absence of \emph{Stated} records in Table~\ref{tab:appendix_l_register} therefore applies only to comparison-eligible assessments in the five mapped contexts.

\noindent\textbf{Linking the Registers.}
In the companion archive, study identifiers link the screening and evidence registers to the \CVFiveCount{app-frame} candidates in the corpus register or the four additional studies listed separately. Evaluation identifiers link the extraction index to the findings, qualifications, and available source locations in the electronic evidence register. The \CVFiveCount{app-out-frame-l} records outside the frame have separate bibliographic entries. The search and publication-status registers document the pilot queries and identifier checks. The accompanying data dictionary defines the fields and explains missing values. The archive also contains scripts that repeat the audit draw and recompute the screening and agreement counts, the audit intervals, and the counts in Tables~\ref{tab:context_function}, \ref{tab:evidence_map}, \ref{tab:validity_direction_basis}, and~\ref{tab:learning_sensitivity}. C evaluations appear in the extraction index without their findings. These checks test the consistency of the recorded codes and cannot validate individual coding decisions.